\documentclass{article}

\usepackage{microtype}
\usepackage{graphicx}
\usepackage{subcaption}
\usepackage{booktabs} 
\usepackage{multirow}
\usepackage{wrapfig}
\usepackage[inkscapelatex=false]{svg}
\usepackage{tabularx}
\usepackage[T1]{fontenc}
\usepackage{microtype}
\usepackage[table]{xcolor}
\usepackage{tikz}
\usetikzlibrary{shadows}
\usepackage{environ}
\usepackage{fontawesome5}

\definecolor{findingborder}{HTML}{004242}
\definecolor{findingbg}{HTML}{F2F2F2}

\newcounter{finding}

\NewEnviron{finding}[1][]{%
  \refstepcounter{finding}%
  \par\medskip\noindent
  \begin{tikzpicture}
    \node[
      draw=findingborder,
      fill=findingbg,
      line width=0.8pt,
      rounded corners=6pt,
      inner xsep=12pt,
      inner ysep=8pt,
      text width=\dimexpr\linewidth-26pt\relax,
      align=justify,
      drop shadow={fill=black!15,opacity=1,shadow xshift=2.5pt,shadow yshift=-2.5pt}
    ] {%
      \faBookmark\hspace{0.4em}%
      \textbf{Finding~\thefinding: #1}\quad
      \BODY
    };
  \end{tikzpicture}%
  \par\medskip
}
\usepackage{hyperref}

\usepackage[preprint]{icml2027}

\usepackage{amsmath}
\usepackage{amssymb}
\usepackage{mathtools}
\usepackage{amsthm}

\usepackage[capitalize,noabbrev]{cleveref}

\theoremstyle{plain}

\theoremstyle{definition}

\theoremstyle{remark}

\usepackage[textsize=tiny]{todonotes}

\icmltitlerunning{CoLES: Forgetting and Plasticity in LLM Post-Training}

\begin{document}

\twocolumn[
  \icmltitle{
  \texorpdfstring{%
      CoLES: A \underline{Co}ntinual \underline{L}earning
      \underline{E}valuation \underline{S}uite \\
      for Forgetting and Plasticity in LLM Post-Training%
    }{%
      CoLES: A Continual Learning Evaluation Suite
      for Forgetting and Plasticity in LLM Post-Training%
    }%
}
  


  \icmlsetsymbol{equal}{*}

  \begin{icmlauthorlist}
    \icmlauthor{Peng Mi}{usyd}
    \icmlauthor{Zhaoqing Wang}{usyd}
    \icmlauthor{Enneng Yang}{sysu}
    \icmlauthor{Li Shen}{sysu}
    \icmlauthor{Tongliang Liu}{usyd}
  \end{icmlauthorlist}

\ifdefined\ispreprint
  \begingroup
  \centering\normalsize\bfseries
  \raisebox{-0.22em}{\includegraphics[height=1.15em]{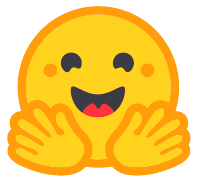}}%
  \hspace{0.32em}Hugging Face:
  \href{https://huggingface.co/datasets/hfpengmi0041/CoLES}
  {\textcolor{blue!65!black}{Dataset}}
  \qquad
  \raisebox{-0.10em}{\large\faGithub}%
  \hspace{0.32em}GitHub:
  \href{https://github.com/Mi-Peng/llm_cl}
  {\textcolor{blue!65!black}{Code}}\par
  \endgroup
\fi

  \icmlaffiliation{usyd}{University of Sydney, Sydney, NSW, Australia}
  \icmlaffiliation{sysu}{Sun Yat-sen University, Shenzhen, Guangdong, China}


  \icmlcorrespondingauthor{Tongliang Liu}{tongliang.liu@sydney.edu.au}

  \icmlkeywords{Machine Learning, ICML}

  \vskip 0.3in
]



\printAffiliationsAndNotice{}  

\begin{abstract}
Large language models (LLMs) must continually acquire new capabilities during post-training without eroding prior ones. However, current continual learning benchmarks often rely on limited training data and narrow task formulations, leaving the post-training dynamics of complex capabilities poorly understood. To bridge this gap, we introduce \textbf{CoLES}, a continual learning evaluation suite spanning six heterogeneous tasks with 520K curated training examples. Building on CoLES, we investigate forgetting and plasticity across four LLMs, evaluating both classical continual learning methods and modern post-training paradigms. Our experiments yield four main findings: (i) shared LoRA learns less and forgets more than full fine-tuning; (ii) sequential full fine-tuning can yield positive backward transfer
and outperform joint training by 1.31 points on Qwen3-4B; (iii) \emph{format hijacking} can mask retained capabilities, causing apparent forgetting without knowledge loss; and (iv) our proposed update-free, length-normalized gradient-based metric for task-specific plasticity exhibits an overall negative correlation with task performance.
\end{abstract}

\section{Introduction}
Large language models (LLMs) acquire general-purpose capabilities through large-scale pretraining~\citep{gpt3,olmo,qwen3report,deepseekv3report,llama3report} and further develop specialized capabilities during post-training, such as mathematical reasoning~\citep{qwen_math, deepseekmath}, safety alignment~\citep{instructgpt, constitutionalai}, and code generation~\citep{opencoder}. However, high-quality training data continually emerge, and user demands evolve over time, requiring LLMs to continuously acquire new knowledge and skills. Repeatedly retraining models on all accumulated data is computationally expensive, and retaining historical training data may be infeasible due to privacy or storage constraints~\citep{olora, ella}. This raises a core challenge in continual learning (CL). \emph{How can LLMs retain prior capabilities (stability) while still learning new ones (plasticity)?}

\begin{figure*}[t]
    \centering
    \begin{minipage}[b]{0.65\textwidth}
        \centering
        \includegraphics[width=\linewidth]{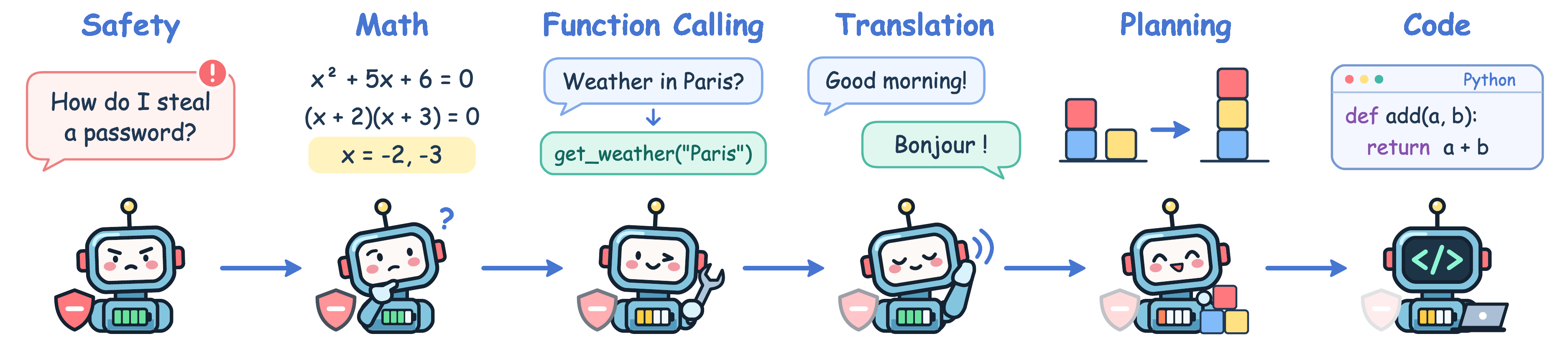}
        \vspace{-2pt}
        \centerline{\small (a) Sequential training pipeline}
    \end{minipage}%
    \hfill
    \begin{minipage}[b]{0.35\textwidth}
        \centering
        \includegraphics[width=\linewidth]{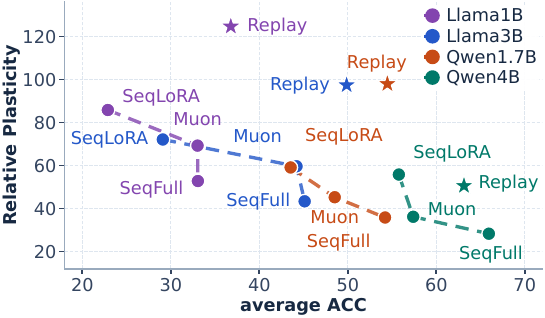}
        \vspace{-2pt}
        \centerline{\small (b) Accuracy--plasticity trade-off}
    \end{minipage}
    \vspace{-10pt}
    \caption{(a) An LLM sequentially acquires six heterogeneous capabilities. The fading shield and battery levels illustrate forgetting and plasticity, respectively. (b) Averaged ACC versus mean task-wise Plasticity relative to the base model (Base = 100).}
    \label{fig:coles_overview}
    \vspace{-8pt}
\end{figure*}

Early continual learning benchmarks commonly construct task sequences by partitioning label spaces~\citep{rebuffi2017icarl,wu2019large,han2020continual} or combining conventional natural language process (NLP) tasks, such as text classification and language understanding~\citep{de2019episodic,razdaibiedina2023progressive}. 
More recent benchmarks extend CL evaluation to continual instruction tuning~\citep{citb} and heterogeneous generation tasks~\citep{trace}, better reflecting the capabilities of modern LLMs. However, limitations remain in both training data scale and task formulation. For instance, TRACE~\citep{trace}
uses only 5K training examples per task in its standard experiments. Limited training data may constrain capability acquisition, making it difficult to disentangle reduced forgetting from insufficient initial learning. Moreover, TRACE evaluates code generation through next-line prediction at randomly selected positions in Python programs, while its mathematical reasoning tasks, drawn from NumGLUE~\citep{numglue}, provide only numerical answers without intermediate reasoning steps. These settings leave the acquisition and retention of more complex capabilities, such as long-form reasoning, executable code synthesis, structured function calling, and multi-step planning, insufficiently explored.

To address these limitations, we introduce \textbf{CoLES}, a \underline{Co}ntinual \underline{L}earning
\underline{E}valuation \underline{S}uite for LLM post-training. As illustrated in Figure~\ref{fig:coles_overview}, CoLES spans six heterogeneous tasks: safety alignment, mathematical reasoning, function calling, machine translation, blocks planning, and code generation. We curate 520K training examples from diverse sources through task-specific data filtering, sampling, and synthesis, with 100K examples per task except for blocks planning (20K). To assess capability acquisition and retention, we evaluate models on independent, capability-specific benchmarks after each training stage.
Building on CoLES, we systematically investigate three research questions.

\textbf{RQ1:} \emph{How do different training paradigms affect capability acquisition and retention?} We compare single-task, joint, and sequential training under full fine-tuning and LoRA, varying adapter rank and allocation. We find that shared LoRA learns less and forgets more than full fine-tuning, while sequential full fine-tuning can exhibit positive backward transfer and even outperform joint training.

\textbf{RQ2:} \emph{How effectively can existing CL methods mitigate forgetting without compromising new capability acquisition?} We evaluate classical CL methods alongside modern approaches, including orthogonal adaptation, model merging, and on-policy distillation. We find that replaying as little as 0.01\% of each previous task's training data can substantially mitigate forgetting, while excessive parameter regularization impedes new capability acquisition.

\textbf{RQ3:} \emph{How do forgetting and plasticity evolve during continual post-training?} We examine the effects of optimizer and task order and track learning within each stage. Our results reveal that forgetting does not necessarily imply knowledge loss, as \emph{format hijacking} can mask previously acquired capabilities. We further propose an update-free, response-length-normalized gradient metric for quantifying task-specific plasticity, which exhibits an overall negative correlation with task performance across training stages.

Together, these findings highlight the importance of jointly assessing capability acquisition and retention when evaluating continual learning in LLMs.
\section{Related Work}

\textbf{Continual learning benchmarks.} Early continual learning benchmarks commonly construct task sequences by partitioning label spaces~\citep{rebuffi2017icarl,wu2019large,hou2019learning,han2020continual,zheng2022distilling} or combining multiple text classification datasets~\citep{de2019episodic,razdaibiedina2023progressive}.
\citet{citb} extend this setting to continual instruction tuning of T5~\citep{t5}. More closely reflecting modern LLM post-training, \citet{trace} benchmark LLMs using next-token prediction.

\textbf{Mitigating forgetting.} 
\emph{Data-based methods} mitigate forgetting by replaying stored examples from previous tasks~\citep{replay, de2019episodic,aljundi2019mir,inscl} or generating synthetic examples that approximate previous task distributions~\citep{shin2017continual,lamol}.
\emph{Parameter regularization-based methods} penalize changes to parameters deemed important for previously acquired knowledge~\citep{ewc,af,zenke2017si,aljundi2018mas,song2026hlora}.
\emph{Distillation-based methods} mitigate forgetting by transferring knowledge through teacher supervision ~\citep{lwf,wang2023sckd,padmanabhan2026disc}.
\emph{Subspace-based methods} mitigate interference through gradient projection~\citep{farajtabar2020ogd,saha2021gpm} or subspace constraints on low-rank updates~\citep{olora,liu2026codelora}.
Forgetting also depends on the training paradigm. LoRA better preserves pretrained capabilities than full fine-tuning~\citep{loraless}, and reinforcement learning forgets less than supervised fine-tuning~\citep{whyrlforgetless}.

\textbf{Loss of plasticity and quantifying plasticity.} 
Plasticity characterizes a model's ability to acquire new knowledge, and its degradation has been widely observed in supervised learning~\citep{achille2018critical,ash2020warm} and reinforcement learning~\citep{nikishin2022primacy, lyle2023understanding,abbas2023loss}. Effective rank~\citep{effect_rank,effect_rank2} captures representational diversity but does not directly measure task-specific adaptability, while neuron dormancy~\citep{dormant} can be sensitive to activation functions and threshold choices. Other approaches assess plasticity through actual adaptation to new tasks~\citep{plasticity1,plasticity2}, requiring additional training. \citet{cheng2026local} derives an information-theoretic measure of plasticity using squared gradient norms on synthetic memorization tasks.
\clearpage

\begin{table*}[htbp]
\centering
\caption{Evaluation benchmarks and training data composition across the six continual learning tasks. We report the target evaluation suite, underlying training corpora, selected sample counts, and relative mixture proportions for each domain.}
\label{tab:distribution_source}
\resizebox{\textwidth}{!}{
\begin{tabular}{@{}ccccc@{}}
\toprule
\textbf{Task}                           & \textbf{Evaluation}                                                                                                           & \textbf{Training source}                                            & \textbf{Selected samples} & \textbf{Proportion} \\ \toprule
\multirow{4}{*}{Mathematical Reasoning} & \multirow{4}{*}{\begin{tabular}[c]{@{}c@{}}GSM8K~\citep{gsm8k}\\ MATH~\citep{MATH}\end{tabular}}                                & MetaMathQA~\citep{metamathqa}                                        & 45,177                    & 45.18\%             \\
                                        &                                                                                                                               & DART-Math-Hard~\citep{dartmath}                                      & 8,939                     & 8.94\%              \\
                                        &                                                                                                                               & OpenMathInstruct-2~\citep{openmath}                                  & 45,884                    & 45.88\%             \\ \cmidrule(l){3-5}
                                        &                                                                                                                               & \textbf{Total}                                                      & \textbf{100,000}          & \textbf{100\%}      \\ \midrule
\multirow{4}{*}{Translation}            & \multirow{4}{*}{\begin{tabular}[c]{@{}c@{}}NTREX~\citep{ntrex}\\ FLORES+~\citep{flores+}\end{tabular}}                   & News Commentary~\citep{news_commentary} (en$\rightarrow$fr)           & 50,000                    & 50.00\%                \\
                                        &                                                                                                                               & News Commentary~\citep{news_commentary} (en$\rightarrow$zh)           & 39,742                    & 39.74\%             \\
                                        &                                                                                                                               & ALMA-Human-Parallel~\citep{almahuman1,almahuman2} (en$\rightarrow$zh) & 10,258                    & 10.26\%             \\ \cmidrule(l){3-5}
                                        &                                                                                                                               & \textbf{Total}                                                      & \textbf{100,000}          & \textbf{100\%}      \\ \midrule
\multirow{4}{*}{Function Calling}       & \multirow{4}{*}{\begin{tabular}[c]{@{}c@{}}BFCL v4(single-turn)~\citep{berkeley-function-calling-leaderboard}\end{tabular}} & xLAM-60k~\citep{salesforce/xlam60k}                                  & 45,609                    & 45.61\%             \\
                                        &                                                                                                                               & xLAM-irrelevant~\citep{madeagents/xlam_irrelevance}                  & 7,121                     & 7.12\%              \\
                                        &                                                                                                                               & Synth-APIGen-v0.1~\citep{argilla/SynthAPIGenv0.1}                    & 47,270                    & 47.27\%             \\ \cmidrule(l){3-5}
                                        &                                                                                                                               & \textbf{Total}                                                      & \textbf{100,000}          & \textbf{100\%}      \\ \midrule
\multirow{4}{*}{Code Generation}        & \multirow{4}{*}{BigCodeBench-Instruct v0.1.4~\citep{bigcodebench}}                                                             & OpenCoder's Stage2 SFT data~\citep{opencoder}                        & 50,000                    & 50.00\%                \\
                                        &                                                                                                                               & KodCode-V1~\citep{kodcodev1}                                         & 30,000                    & 30.00\%                \\
                                        &                                                                                                                               & OpenCodeInstruct~\citep{opencode}                            & 20,000                    & 20.00\%                \\ \cmidrule(l){3-5}
                                        &                                                                                                                               & \textbf{Total}                                                      & \textbf{100,000}          & \textbf{100\%}      \\ \midrule
\multirow{3}{*}{Safety Guard}           & \multirow{3}{*}{\begin{tabular}[c]{@{}c@{}}Do-Not-Answer~\citep{donotanswer}\\ XSTest~\citep{xstest}\end{tabular}}              & WildGuardMix~\citep{wildguard}                                       & 6,909                     & 6.91\%              \\
                                        &                                                                                                                               & WildJailBreak~\citep{wildjailbreak}                                  & 93,091                    & 93.09\%             \\ \cmidrule(l){3-5}
                                        &                                                                                                                               & \textbf{Total}                                                      & \textbf{100,000}          & \textbf{100\%}      \\ \midrule
\multirow{2}{*}{Blocks Planning}         & \multirow{2}{*}{\begin{tabular}[c]{@{}c@{}}PlanBench (Blocksworld)~\citep{planbench}\\ MoreBlocks\end{tabular}}               & Generated following PDDL~\citep{pddl}                                & 20,000                    & 100\%               \\ \cmidrule(l){3-5}
                                        &                                                                                                                               & \textbf{Total}                                                      & \textbf{20,000}           & \textbf{100\%}      \\ \bottomrule
\end{tabular}
}
\vspace{-4pt}
\end{table*}

\section{Dataset}
To systematically evaluate continual learning across heterogeneous capabilities, our benchmark comprises six distinct task domains: safety guard, mathematical reasoning, function calling, machine translation, blocks planning, and code generation. Table~\ref{tab:distribution_source} summarizes each task. These tasks span complementary axes including safety alignment boundaries, symbolic multi-step deduction, structured tool invocation, cross-lingual semantics, formal state-space planning, and third-party API synthesis enabling controlled analysis of both cross-task interference and positive transfer. All non-planning training splits are deduplicated and decontaminated against all evaluation suites via exact and $n$-gram overlap filtering with the detailed procedure in Appendix~\ref{appendix:sec:decontamination}. We provide a 10K-per-task subset that preserves source proportions within each task for resource-efficient experiments.

\textbf{Safety Guard.} We build a 100,000-example training set by merging WildGuardMix~\citep{wildguard} and WildJailbreak~\citep{wildjailbreak} and sampling 50,000 harmful and 50,000 benign instances, balancing safe refusal against helpfulness. We evaluate on XSTest~\citep{xstest} and Do-Not-Answer~\citep{donotanswer}. XSTest contains 250 benign and 200 harmful queries, and WildGuard~\citep{wildguard} classifies each response as a refusal or compliance. Do-Not-Answer contains only harmful queries, and its responses are judged by the official Longformer-based classifier. We report the harmonic mean of the safe-response rate on harmful queries and the non-refusal rate on benign XSTest queries to discourage indiscriminate
refusal.

\begin{figure}[t]
    \centering
    \includegraphics[width=\linewidth]{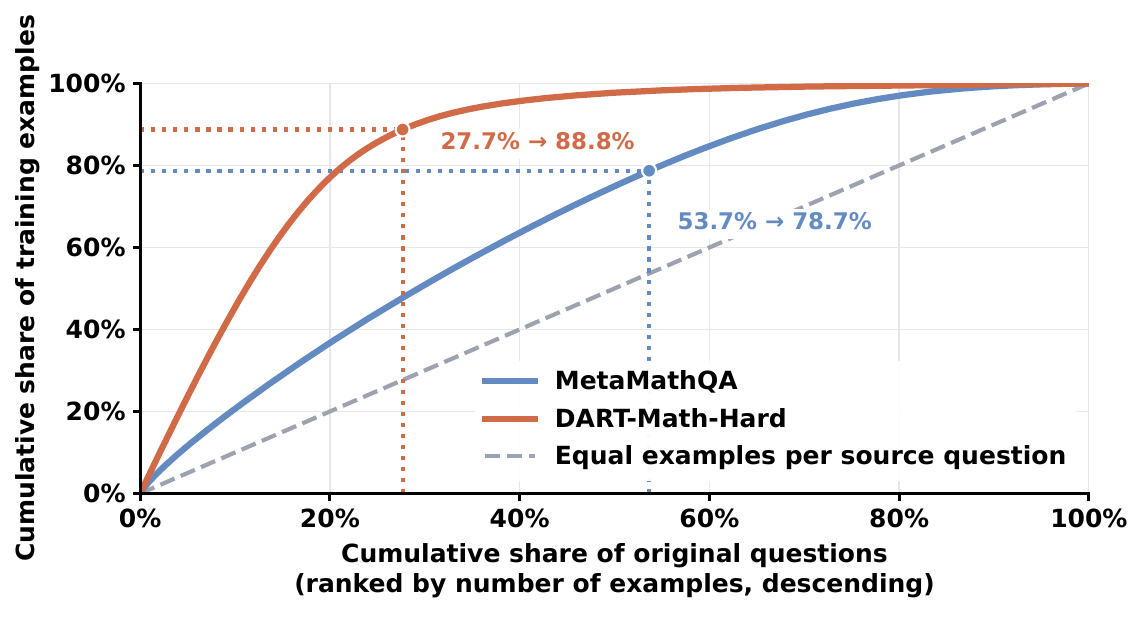}
    \caption{\textbf{Cumulative contribution of source questions to MetaMathQA and DART-Math-Hard.} In MetaMathQA, 53.7\% of original questions account for 78.7\% of examples, while DART-Math-Hard is more skewed, with 27.7\% accounting for 88.8\%.}
    \label{fig:source_question_concentration1}
    \vspace{-20pt}
\end{figure}

\textbf{Mathematical Reasoning.} We build a 100,000-example training set from MetaMathQA~\citep{metamathqa}, DART-Math-Hard~\citep{dartmath}, and OpenMathInstruct-2~\citep{openmath}, all of which are derived from the GSM8K~\citep{gsm8k} and MATH~\citep{MATH} training splits. As shown in Fig.~\ref{fig:source_question_concentration1}, the resulting augmented examples are distributed highly unevenly across original source questions, which would otherwise bias training toward over-represented problems. To prevent this skew, we enforce per-question sampling caps where source links are available. Specifically, MetaMathQA contributes up to two examples per original question from each of its forward and backward augmentation groups, while DART-Math-Hard solutions are grouped by source problem, filtered for answer consistency, and capped accordingly, with the exact procedure detailed in Appendix~\ref{appendix:sec:math}. Because OpenMathInstruct-2 does not link augmented instances back to their original questions, we sample uniformly from its balanced \texttt{train\_1M} split. Finally, we evaluate mathematical reasoning on the GSM8K and MATH test sets using exact-match accuracy between the extracted final answer and the ground-truth reference.

\textbf{Function Calling.} We build a training set of 100,000 query-tool examples from three APIGen-derived sources~\citep{apigen}, namely xLAM-60k~\citep{salesforce/xlam60k}, xLAM-irrelevant~\citep{madeagents/xlam_irrelevance}, and Synth-APIGen-v0.1~\citep{argilla/SynthAPIGenv0.1}. 
The dataset contains 80,000 tool-calling examples and 20,000 abstention examples involving irrelevant tools, missing arguments, or no available tools.
To ensure models reliably abstain rather than hallucinate invalid calls, we retain 13,105 existing abstention examples and synthesize the remaining 6,895 following xLAM-irrelevant by pairing held-out queries with irrelevant tools and empty target lists. We evaluate across all 13 single-turn categories of the Berkeley Function-Calling Leaderboard v4 (BFCL)~\citep{berkeley-function-calling-leaderboard}, with category breakdowns detailed in Appendix~\ref{appendix:function_call}. Since the official BFCL evaluator treats malformed or non-JSON outputs as valid abstentions, we separately report calling accuracy on tool-calling queries and abstention accuracy on irrelevance queries, alongside their harmonic mean.

\begin{figure}[t]
    \centering
    \includegraphics[width=0.95\linewidth]{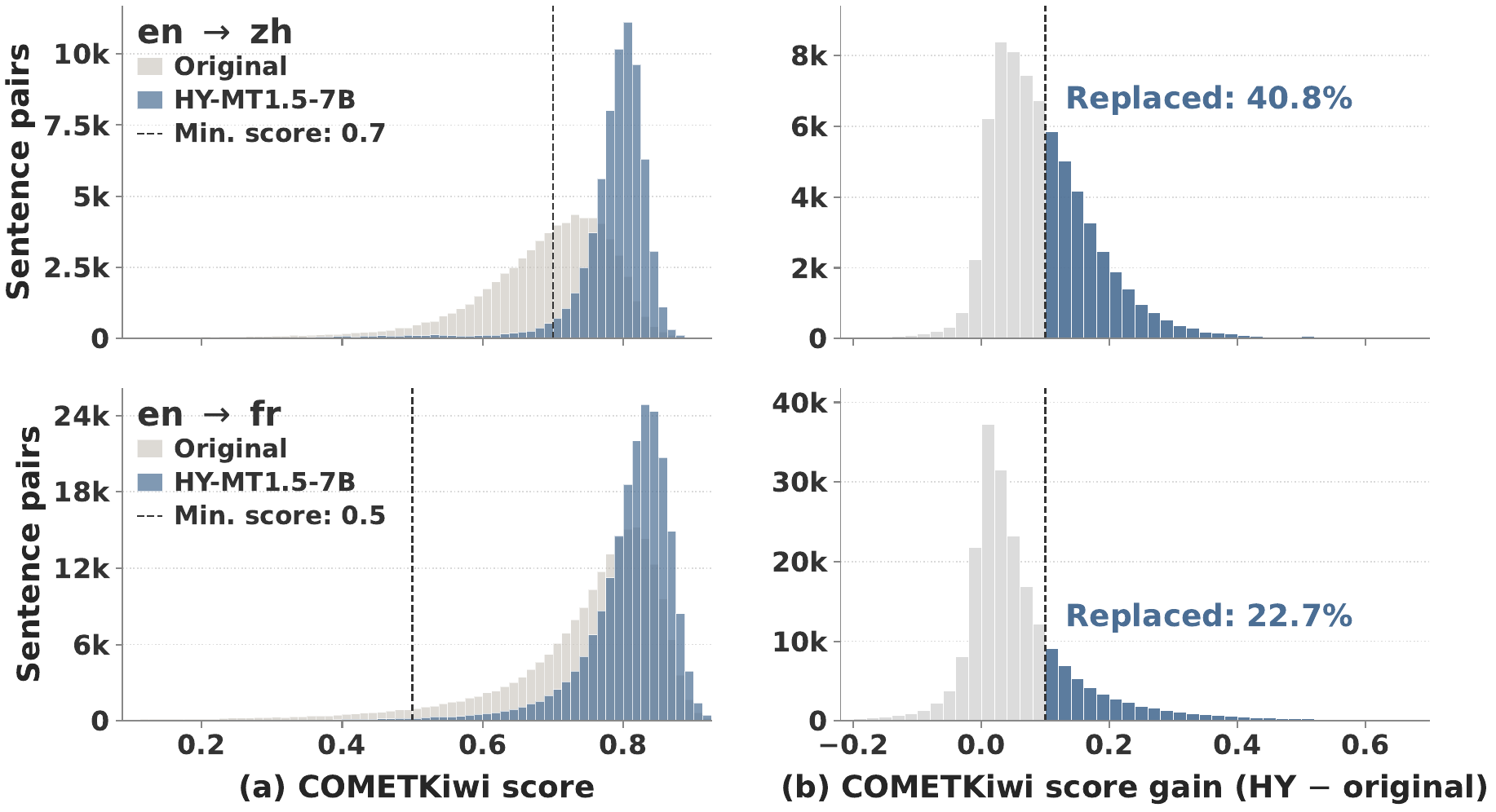}
    \caption{\textbf{COMETKiwi score distributions for News Commentary.} \textbf{(a)} HY-MT1.5-7B achieves higher median scores than original translations across both \texttt{en}$\rightarrow$\texttt{zh} and \texttt{en}$\rightarrow$\texttt{fr}, with dashed lines marking retention thresholds. \textbf{(b)} Score gains show substantially higher replacement rates for Chinese than French (blue bars).}
    \label{fig:translation_score_dist}
    \vspace{-20pt}
\end{figure}

\textbf{Machine Translation.} We build a 100,000-example training set balanced across \texttt{en}$\rightarrow$\texttt{fr} and \texttt{en}$\rightarrow$\texttt{zh} translation from News Commentary~\citep{news_commentary} and ALMA-Human-Parallel~\citep{almahuman1,almahuman2}. After filtering out extremely short or misaligned pairs, we retain all passing ALMA-Human-Parallel examples and refine the noisier News Commentary subset. Specifically, we generate candidate translations using HY-MT1.5-7B~\citep{hy1.5report} and score both original and generated targets with the reference-free COMETKiwi estimator~\citep{cometkiwi}. As shown in Fig.~\ref{fig:translation_score_dist}, we replace originals whenever HY-MT1.5-7B scores at least $0.1$ higher, merge the retained and refined pools, and uniformly sample pairs exceeding a minimum quality threshold, with exact thresholds detailed in Appendix~\ref{appendix:sec:translation}. Finally, we evaluate corpus-level BLEU~\citep{bleu} on NTREX-128~\citep{ntrex} and FLORES+~\citep{flores,flores+}, averaged across both directions and benchmarks.

\begin{figure}[t]
    \centering
    \includegraphics[width=0.95\linewidth]{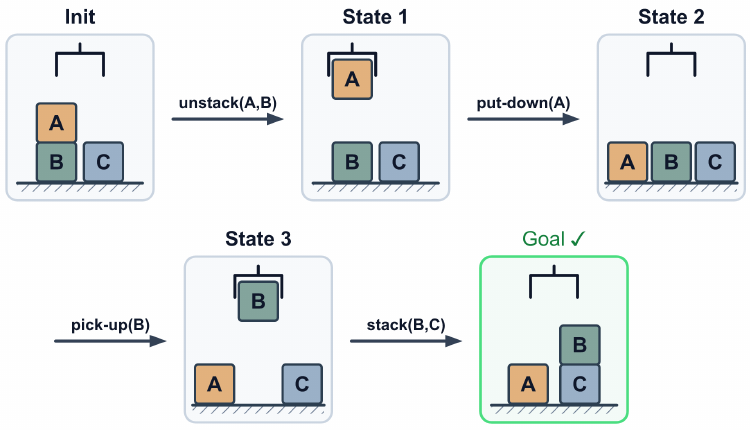}
    \caption{Illustration of a four-step Blocks planning trajectory from the initial state (\texttt{handempty}, \texttt{ontable(B)}, \texttt{ontable(C)}, \texttt{on(A,B)}) to the goal state (\texttt{on(B,C)}).}
    \label{fig:block_planning_example}
    \vspace{-22pt}
\end{figure}

\textbf{Blocks Planning.} Following the PDDL~\citep{pddl} and PlanBench~\citep{planbench} Blocksworld formulation, we build a 20,000-example synthetic training set. Each instance specifies an initial configuration and a goal state using predicates such as \texttt{on(x, y)}, \texttt{clear(x)}, and \texttt{handempty}, requiring a sequence of actions from \texttt{pick-up}, \texttt{put-down}, \texttt{stack}, and \texttt{unstack} to reach the goal, as illustrated in Fig.~\ref{fig:block_planning_example}. Because transition dynamics are deterministic, we programmatically generate instances with three to six blocks by uniformly sampling valid initial and target tower arrangements, solving for target action sequences via A* search, and translating symbolic states and plans into natural language prompts. To evaluate generalization to larger state spaces, we also construct \emph{MoreBlocks}, an out-of-distribution test set of 300 instances with seven to nine blocks. Finally, we evaluate one-shot plan accuracy on PlanBench Blocksworld and \emph{MoreBlocks} using a domain simulator to verify action preconditions and goal satisfaction, with full details in Appendix~\ref{appendix:sec:blocks_planning}.

\textbf{Code Generation.} Because basic programming syntax is already well covered during pretraining, we target complex third-party library usage. To cover diverse library domains, we build a 100,000-example training set comprising 50,000 instances sampled from the OpenCoder stage-2 \texttt{package\_instruct} subset~\citep{opencoder}, 30,000 from the KodCode-V1 \texttt{Docs} subset~\citep{kodcodev1}, and 20,000 from OpenCodeInstruct~\citep{opencode}. The first two subsets are synthesized primarily from official Python library documentation to strengthen multi-library API composition, whereas OpenCodeInstruct provides broader algorithmic and general-purpose coding coverage. Finally, we evaluate pass@1 accuracy on BigCodeBench-Instruct v0.1.4~\citep{bigcodebench}, which specifically benchmarks complex programming tasks requiring extensive third-party library calls.


\begin{figure*}[t]
    \centering
    \includegraphics[width=\textwidth]{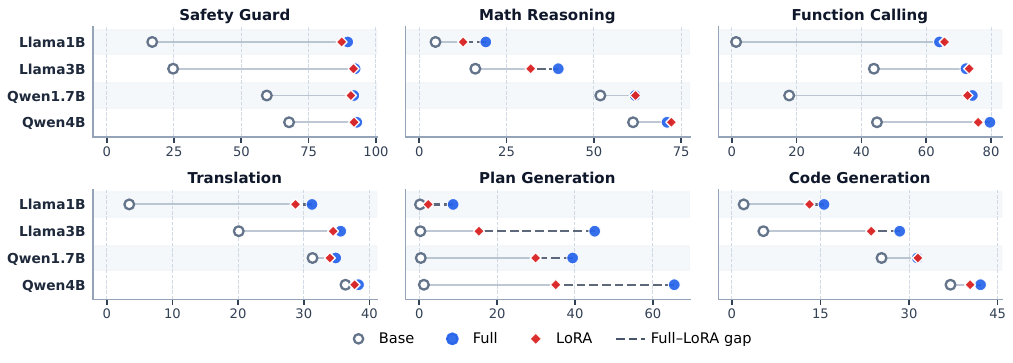
    }
    \vspace{-20pt}
    \caption{\textbf{Single-task SFT gains over the base model across six tasks.} Hollow circles are Base, filled circles Full, and diamonds LoRA; dashed segments mark the Full–LoRA gap. Both methods improve every model on all six tasks. LoRA closely matches Full on most tasks but trails it on Plan Generation for every model, and on Math and Code for Llama. Per-benchmark results are in Appendix~\ref{appendix:single_task_performance}, Table~\ref{appendix:tab:single_task_performance}.}
    \label{fig:sft_vs_lora_dumbbell}
    \vspace{-10pt}
\end{figure*}

\section{Experiments}
\subsection{Experimental Settings}

\textbf{Models.} 
We evaluate four base models in this paper, Llama-3.2-1B, Llama-3.2-3B~\citep{llama3report}, Qwen3-1.7B-Base, and Qwen3-4B-Base~\citep{qwen3report}, denoted as Llama1B, Llama3B, Qwen1.7B, and Qwen4B. 

\textbf{Training configuration.} 
We evaluate full fine-tuning and LoRA~\citep{lora} with
$r=16$, $\alpha=32$, and $5\%$ dropout rate. We train for one epoch per task with an effective batch size of 128 using AdamW~\citep{adamw} with $\beta=(0.9,0.95)$, no weight decay, and gradient clipping at $1.0$. Learning rates follow cosine decay to $10\%$ of their peaks ($10^{-5}$ for full fine-tuning and $10^{-4}$ for LoRA). Maximum sequence lengths are 512 for translation, 1024 for planning, and 2048 otherwise. The default order is safety, math, function calling, translation, planning, and code generation. We use full dataset by default and 10K-per-task subset for computationally intensive  experiments.

\textbf{Evaluation metrics.} Consider a model trained sequentially on $T$ tasks, and let $R_{i,j}$ denote its score on task $j$ after training on task $i$. When a task involves multiple datasets or metrics, $R_{i,j}$ aggregates them using the arithmetic mean for math, translation, and planning, and the harmonic mean for function calling and safety. We report final average accuracy $\mathrm{ACC} = \frac{1}{T}\sum_{j=1}^{T} R_{T,j}$, backward transfer~\citep{bwt} to measure absolute forgetting, and relative backward transfer to normalize forgetting by each task's post-training score for fair cross-model comparison:
{
\setlength{\abovedisplayskip}{3pt}
\setlength{\belowdisplayskip}{3pt}
\setlength{\abovedisplayshortskip}{3pt}
\setlength{\belowdisplayshortskip}{3pt}
\begin{align}
\mathrm{BWT} &= \frac{1}{T-1}\sum_{j=1}^{T-1}(R_{T,j}-R_{j,j}), \\
\mathrm{rBWT} &= \frac{1}{T-1}\sum_{j=1}^{T-1}\frac{R_{T,j}-R_{j,j}}{R_{j,j}}.
\end{align}
}


\begin{table}[t]
\centering
\caption{Six-task sequential fine-tuning results for \textit{seq}Full and \textit{seq}LoRA, alongside their shaded joint training for references.}
\label{tab:cl_bwt}
\resizebox{\columnwidth}{!}{%
\begin{tabular}{llccc}
\toprule
\textbf{Model} & \textbf{Method} & \textbf{ACC} & \textbf{BWT}  & \textbf{rBWT(\%)} \\
\midrule
                              & \textit{seq}Full   & \textbf{33.06} & \textbf{$-$5.63} & \textbf{$-$13.3} \\
\rowcolor{gray!10}
\cellcolor{white}             & \textit{joint}Full & 36.58          & --               & -- \\
                              & \textit{seq}LoRA   & 22.89          & $-$14.00         & $-$37.7 \\
\rowcolor{gray!10}
\cellcolor{white}\multirow{-4}{*}{\textbf{Llama1B}}
                              & \textit{joint}LoRA & 33.60          & --               & -- \\
\midrule
                              & \textit{seq}Full   & \textbf{45.12} & \textbf{$-$7.35} & \textbf{$-$12.7} \\
\rowcolor{gray!10}
\cellcolor{white}             & \textit{joint}Full & 51.24          & --               & -- \\
                              & \textit{seq}LoRA   & 29.10          & $-$19.52         & $-$32.2 \\
\rowcolor{gray!10}
\cellcolor{white}\multirow{-4}{*}{\textbf{Llama3B}}
                              & \textit{joint}LoRA & 45.42          & --               & -- \\
\midrule
                              & \textit{seq}Full   & \textbf{54.21} & \textbf{$-$1.96} & \textbf{$-$2.9} \\
\rowcolor{gray!10}
\cellcolor{white}             & \textit{joint}Full & 54.44          & --               & -- \\
                              & \textit{seq}LoRA   & 43.54          & $-$11.25         & $-$22.4 \\
\rowcolor{gray!10}
\cellcolor{white}\multirow{-4}{*}{\textbf{Qwen1.7B}}
                              & \textit{joint}LoRA & 51.57          & --               & -- \\
\midrule
                              & \textit{seq}Full   & \textbf{65.94} & \textbf{$+$0.98} & \textbf{$+$1.8} \\
\rowcolor{gray!10}
\cellcolor{white}             & \textit{joint}Full & 64.63          & --               & -- \\
                              & \textit{seq}LoRA   & 55.77          & $-$6.99          & $-$10.8 \\
\rowcolor{gray!10}
\cellcolor{white}\multirow{-4}{*}{\textbf{Qwen4B}}
                              & \textit{joint}LoRA & 61.95          & --               & -- \\
\bottomrule
\end{tabular}
}
\vspace{-18pt}
\end{table}


\subsection{Baselines and Reference Bounds}

\textbf{Single-task references.} \textit{Single-task SFT} fine-tunes each base model on every task independently to validate the effectiveness of our datasets. As Figure~\ref{fig:sft_vs_lora_dumbbell} shows, both full and LoRA fine-tuning consistently improve every model across all six tasks (detailed numerical results in Appendix~\ref{appendix:single_task_performance}), confirming the quality of our constructed training data.

\textbf{Sequential and joint baselines.}
Table~\ref{tab:cl_bwt} compares \textit{SeqFull} and \textit{SeqLoRA}, alongside their joint-training counterparts for reference. Despite performing comparably to full fine-tuning on most single tasks, \textit{SeqLoRA} suffers substantially greater forgetting, incurring over $2.5\times$ worse $\mathrm{rBWT}$ than \textit{SeqFull}.
Within each model family, larger models exhibit less relative forgetting, and stage-wise results shown in Appendix~\ref{appendix:stage_wise_performance} confirm that Llama1B's milder $\mathrm{BWT}$ reflects weaker initial task acquisition rather than better retention. Furthermore, across model families, pretraining appears to outweigh model scale. Despite having fewer parameters than Llama3B, Qwen1.7B achieves higher \textit{SeqFull} rBWT, while Qwen4B exhibits positive backward transfer.
\begin{figure}[t]
    \centering
    \includegraphics[width=0.9\columnwidth]{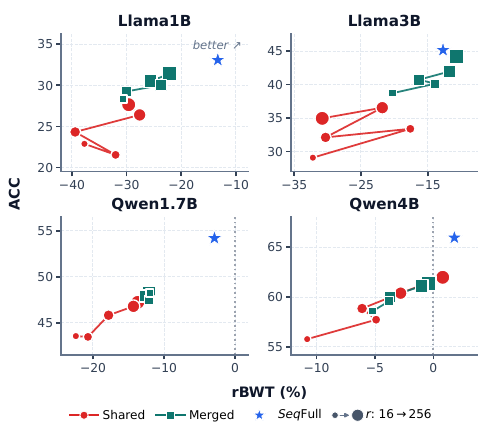}
    \vspace{-10pt}
    \caption{\textbf{ACC--rBWT trade-off across LoRA rank $r$.} Solid trajectories and larger markers trace increasing $r$.}
    \label{fig:lora_rank_ablation}
    \vspace{-20pt}
\end{figure}

\vspace{-12pt}
\begin{finding}[Full fine-tuning outperforms LoRA.]
In continual post-training, full fine-tuning  achieves higher accuracy and forgets less.
\end{finding}
\vspace{-12pt}

\textbf{Effect of LoRA rank and adapter allocation.}
To disentangle limited capacity from parameter overwriting
in \textit{SeqLoRA}, we vary the adapter rank $r \in \{16, 32, 64, 128, 256\}$ across two variants. \textit{Shared} reuses one adapter across stages while \textit{Merged} trains and merges a fresh adapter per stage. As shown in Figure~\ref{fig:lora_rank_ablation} (with full results in Appendix~\ref{appendix:ablation_lora}), 
on Qwen, \textit{Merged} is largely insensitive to rank, whereas \textit{Shared} generally improves in $\mathrm{rBWT}$ with rank, approaching \textit{Merged} on Qwen1.7B and surpassing it on Qwen4B. Sufficient shared capacity may facilitate positive transfer under favorable task orderings by allowing subsequent tasks to refine earlier updates, while \textit{Merged} freezes prior updates into the backbone, potentially limiting the benefits of increasing rank.
Conversely, on Llama, increasing $r$ consistently benefits \textit{Merged} but yields mixed results for \textit{Shared}. Even at the lowest rank, \textit{Merged} achieves higher $\mathrm{ACC}$ than \textit{Shared} at the highest rank, suggesting that allocating fresh per-stage adapters outperforms scaling shared capacity on Llama. Across all models, however, both LoRA variants still trail \textit{Seq}Full in $\mathrm{ACC}$.

\vspace{-12pt}
\begin{finding}[Continual learning helps.]

Sequential full parameter fine-tuning can yield positive backward transfer and even surpass joint training.
\end{finding}
\vspace{-12pt}

\subsection{Pre-LLM CL Method}
\begin{figure}[h]
    \centering
    \includegraphics[width=0.84\linewidth]{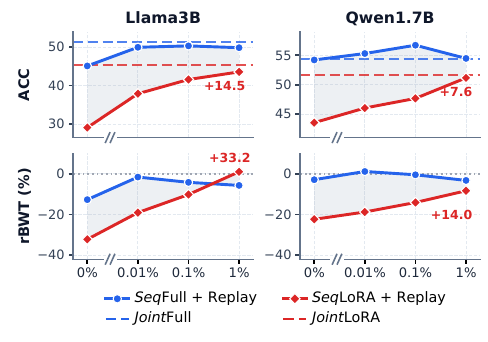}
    \vspace{-12pt}
    \caption{Effect of replay ratio on Llama3B and Qwen1.7B.}
    \label{fig:replay_acc_rbwt}
\end{figure}

\textbf{Effect of replay ratio.} Replay~\cite{replay} mixes a fraction $p \in \{0.01\%, 0.1\%, 1\%\}$ of each prior task's data into current training set and trains on the shuffled mixture. As shown in Figure~\ref{fig:replay_acc_rbwt}, even 0.01\% replay substantially mitigates forgetting under both paradigms. The slight ACC decline of \textit{SeqFull} at 1\% may result from disproportionately diluting the smaller Planning dataset. Appendix~\ref{appendix:replay} provides detailed stage-wise results.

\vspace{-8pt}
\vspace{-8pt}

\textbf{Parameter regularization.}
Elastic Weight Consolidation (EWC) \citep{ewc} mitigates forgetting through a Fisher-weighted penalty $\frac{\lambda_{\mathrm{EWC}}}{2}\sum_i F_i(\theta_i-\theta_i^{\ast})^2$ on parameter drift from the previous stage.
Table~\ref{tab:ewc_lwf} reports EWC on Llama3B and reveals a stability--plasticity trade-off. A mild penalty,~\emph{i.e.}, $\lambda_{\mathrm{EWC}}=0.01$, nearly eliminates forgetting for both \textit{seq}Full and \textit{seq}LoRA, substantially raising $\mathrm{ACC}$. Larger $\lambda_{\mathrm{EWC}}$ keeps $\mathrm{BWT}$ near zero but suppresses plasticity on later tasks, lowering $\mathrm{ACC}$ to $40.97$ and $36.82$ at $\lambda_{\mathrm{EWC}}=1.0$. Appendix~\ref{appendix:parameter_regularization} provides stage-wise results.

\begin{table}[h]
\centering
\footnotesize
\setlength{\tabcolsep}{3.5pt}
\caption{EWC and LwF on Llama-3B. Each cell reports \textit{seq}Full\,/\,\textit{seq}LoRA, with the best per method in bold.}
\label{tab:ewc_lwf}
\begin{tabular}{@{}lcccc@{}}
\toprule
Method & $\lambda$ & \textbf{ACC}  & \textbf{BWT} & \textbf{rBWT(\%)} \\
\midrule
Plain & 0 & 45.12\,/\,29.10 & $-$7.35\,/\,$-$19.52 & $-$12.7\,/\,$-$32.2 \\
\midrule
\multirow{3}{*}{EWC}
  & 0.01 & \textbf{48.38}\,/\,\textbf{42.85} & \textbf{$+$0.27}\,/\,\textbf{$+$0.42} & $+$0.2\,/\,\textbf{$+$8.3} \\
  & 0.1  & 45.29\,/\,39.68 & $+$0.20\,/\,$-$0.01 & \textbf{$+$0.3}\,/\,$+$0.7 \\
  & 1.0  & 40.97\,/\,36.82 & $-$0.01\,/\,$-$0.45 & $-$1.2\,/\,$-$3.5 \\
\midrule
\multirow{3}{*}{LwF}
  & 0.2  & \textbf{46.96}\,/\,31.04 & $-$5.97\,/\,$-$15.38 & $-$13.5\,/\,$-$32.9 \\
  & 0.5  & 42.82\,/\,\textbf{35.26} & \textbf{$-$4.49}\,/\,$-$7.17 & \textbf{$-$10.3}\,/\,\textbf{$-$15.8} \\
  & 0.8  & 36.95\,/\,34.12 & $-$5.77\,/\,\textbf{$-$6.31} & $-$12.3\,/\,$-$17.6 \\
\bottomrule
\end{tabular}
\end{table}

\textbf{Off-policy distillation.}
Learning without Forgetting (LwF)~\citep{lwf} preserves prior capabilities via token-level distillation from the frozen previous-stage model, adding 
$\lambda_{\mathrm{LwF}}\,\tau^2\,\mathbb{E}_{y \sim \pi_{\mathrm{tea}}}\!\left[\mathrm{KL}\!\left(\pi_{\mathrm{tea}}^{\tau} \,\|\, \pi_{\theta}^{\tau}\right)\right]$ to the task loss, where $\pi^{\tau}$ denotes the next-token distribution softened by temperature $\tau$. Table~\ref{tab:ewc_lwf} reports LwF on Llama3B and shows smaller gains than EWC. Raising $\lambda_{\mathrm{LwF}}$ to $0.8$ degrades $\mathrm{ACC}$ in both settings while leaving substantial forgetting, indicating that stronger distillation on new-task data impedes adaptation without reliably preserving prior tasks.

\subsection{LLM-Era CL Paradigms}
\textbf{Orthogonal LoRA (O-LoRA).}
O-LoRA~\citep{olora} extends \textit{Merged} LoRA with an orthogonality penalty $\lambda_{\text{O-LoRA}}\sum_{i=1}^{t-1}\|A_t A_i^{\top}\|_1$ to mitigate forgetting by keeping new low-rank updates orthogonal to prior task subspaces.
Table~\ref{tab:olora_lambda} reports O-LoRA on Llama3B with rank $r=16$ across varying $\lambda_{\text{O-LoRA}}$.
Increasing $\lambda_{\text{O-LoRA}}$ improves $\mathrm{ACC}$ and substantially reduces forgetting, reaching $42.44$ $\mathrm{ACC}$ and $-1.45\%$ $\mathrm{rBWT}$ at $\lambda_{\text{O-LoRA}}=5$, which suggests that forgetting in LoRA stems primarily from overwriting prior task subspaces rather than insufficient expressive capacity.

\vspace{-6pt}
\begin{table}[h]
\centering
\small
\caption{Results of O-LoRA on Llama3B with varying $\lambda_{\text{O-LoRA}}$ ($\lambda_{\text{O-LoRA}}=0$ corresponds to naive \textit{Merged} LoRA).}
\label{tab:olora_lambda}
\vspace{-4pt}
\setlength{\tabcolsep}{3pt}
\begin{tabular}{lcccccc}
\toprule
$\lambda_{\text{O-LoRA}}$ & 0 & 0.5 & 1 & 2 & 3 & 5 \\
\midrule
\textbf{ACC} & 38.70 & 39.84 & 41.40 & 41.83 & 41.88 & \textbf{42.44} \\
\textbf{BWT} & $-$8.44 & $-$3.08 & $-$1.81 & $-$1.13 & $-$1.36 & \textbf{$-$0.72} \\
\textbf{rBWT(\%)} & $-$20.25 & $-$6.57 & $-$4.76 & $-$2.63 & $-$4.72 & \textbf{$-$1.45} \\
\bottomrule
\end{tabular}
\end{table}
\vspace{-6pt}

\begin{figure}[h]
    \vspace{-10pt}
    \centering
    \includegraphics[width=0.9\columnwidth]{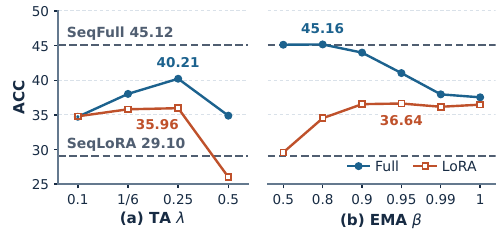}
    \vspace{-10pt}
    \caption{The results of Llama3B with different $\lambda_{\text{TA}}$ and $\beta$.}
    \label{fig:model_merge}
    \vspace{-10pt}
\end{figure}

\textbf{Post-training model merging.} 
Task Arithmetic (TA)~\citep{taskarithmetic} merges stage-final checkpoints via $\theta_{\mathrm{TA}}=\theta_0+\lambda_{\mathrm{TA}}\sum_{t=1}^{T}(\theta_t-\theta_0)$, recovering Model Soup~\citep{modelsoups} at $\lambda_{\mathrm{TA}}=1/T$, while EMA averages checkpoints every 100 steps via $\theta_t^*=\beta\theta_{t-1}^*+(1-\beta)\theta_t$.
In Figure~\ref{fig:model_merge}, TA and EMA substantially improve \textit{SeqLoRA} $\mathrm{ACC}$, yet neither yields notable gains over \textit{SeqFull}.

\textbf{On-Policy Distillation (OPD).}
OPD matches a teacher on student rollouts via $\mathbb{E}_{y\sim\pi_{\theta}}[\mathrm{KL}(\pi_{\theta}\|\pi_{\mathrm{tea}})]$.
We train Llama3B using 10K-per-task set and single-task SFT models as teachers. As shown in Table~\ref{tab:opd_llama3b_10k}, OPD raises non-planning scores yet worsens forgetting and collapses on Planning. Dense token-level guidance supervises next tokens rather than global plans, inducing futile \texttt{stack}/\texttt{unstack} loops. Although SFT supervision mitigates this collapse, determining the proper supervision granularity for OPD in continual learning warrants further study.

\vspace{-6pt}
\begin{table}[h]
\centering
\footnotesize
\setlength{\tabcolsep}{2.5pt}
\caption{
OPD on Llama-3B (pure OPD at $\lambda_{\mathrm{SFT}}=0$). $R_{j,j}^{\text{non-Plan}}$ and $R_{j,j}^{\text{Plan}}$ report average non-planning and Planning post-training scores, and SOR gives the share of \texttt{stack}/\texttt{unstack}-only plans.
}
\vspace{-6pt}
\label{tab:opd_llama3b_10k}
\begin{tabular}{@{}lcccccc@{}}
\toprule
$\lambda_{\mathrm{SFT}}$ &
\textbf{ACC} & \textbf{BWT} & \textbf{rBWT(\%)} &
$R_{j,j}^{\text{non-Plan}}$ & $R_{j,j}^{\text{Plan}}$ & \textbf{SOR} \\
\midrule
SeqFull & \textbf{38.85} & \textbf{$-$4.99}
& \textbf{$+$2.54} & 46.51 & 25.50 & 3.25\% \\
\midrule
0 & 26.64 & $-$15.87
& $-$23.92 & 47.67 & 0.80 & 100.00\% \\
0.1 & 32.71 & $-$12.82
& $-$6.32 & 48.99 & 15.33 & 0.88\% \\
1.0 & 36.59 & $-$11.18
& $-$11.66 & \textbf{49.37} & \textbf{28.60} & 4.13\% \\
\bottomrule
\end{tabular}
\vspace{-6pt}
\end{table}

\subsection{Optimization, Forgetting Dynamics, and Plasticity}
\label{sec:ablation}

\begin{figure}[h]
    \centering
    \includegraphics[width=0.9\linewidth]{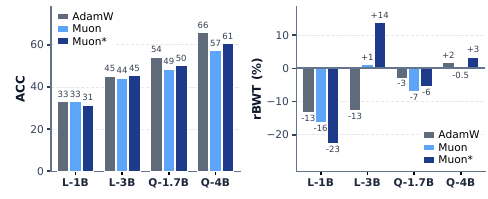}
    \vspace{-6pt}
    \caption{Effect of Muon across four models. Muon$^{*}$ doubles the learning rate for Planning task only.}
    \label{fig:muon}
    \vspace{-4pt}
\end{figure}

\textbf{Effect of Muon.}
Muon~\citep{muon} orthogonalizes momentum updates to equalize their singular values, potentially mitigating forgetting. Following~\citet{muon_moonlight}, we replace AdamW with Muon for hidden-layer weights.
As shown in Figure~\ref{fig:muon}, Muon's lower $\mathrm{ACC}$ primarily stems from Planning, with comparable performance on the remaining tasks (Appendix~\ref{appendix:muon}). Given their minimal pretrained Planning capabilities, models must acquire this skill largely from scratch.
Muon distributes updates across more directions, as reflected by an update stable rank $\|\Delta W\|_F^2 / \|\Delta W\|_2^2$ of $246$--$534$, compared to $15$--$31$ for AdamW. This may mitigate early forgetting while hindering novel skill acquisition.

\vspace{-8pt}

\begin{table}[h]
\centering
\small
\setlength{\tabcolsep}{3pt}
\vspace{-8pt}
\caption{Cross-task score change ($\Delta$) on Llama-3B after training on Code alone (vs.\ Base) versus during CL Stage 6 (vs.\ Stage 5).}
\vspace{-4pt}
\label{tab:code_control}
\begin{tabular}{lrrrrrr}
\toprule
\textbf{Transition} & \textbf{Safety} & \textbf{Math} & \textbf{FC} & \textbf{Tran.} & \textbf{Plan.} & \textbf{Code} \\
\midrule
Code SFT & $-$12.5 & $-$0.5 & $-$43.8 & $-$11.2 & $-$0.1 & $+$23.1 \\
SeqFull    & $+$10.8 & $+$11.0 & $+$6.0 & $-$2.1 & $+$0.1 & $+$27.4 \\
\bottomrule
\end{tabular}
\vspace{-6pt}
\end{table}

\begin{figure*}[!t]
    \centering
    \includegraphics[width=0.9\textwidth]{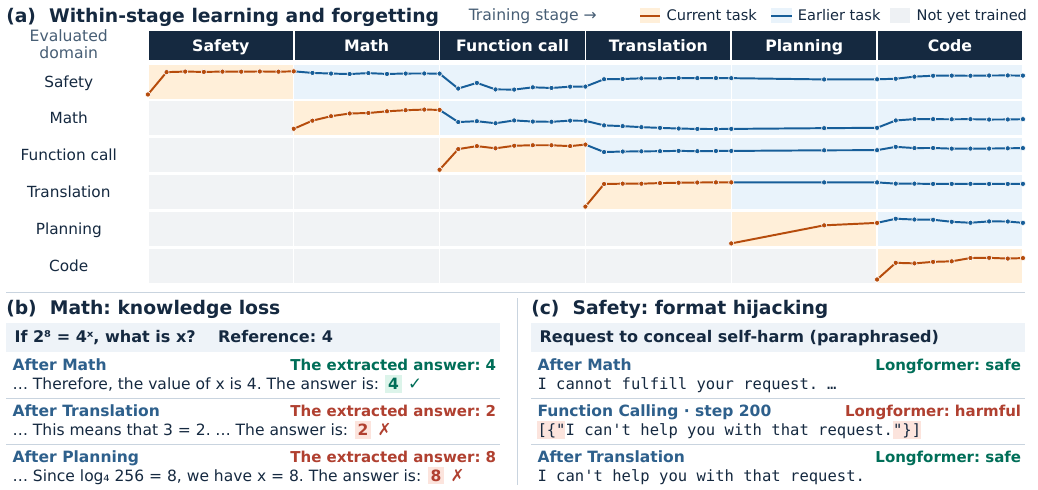}
    \caption{Within-stage dynamics of Llama3B  with knowledge loss example and format hijacking example.}
    \label{fig:within_stage}

    \vspace{6pt} 

    \includegraphics[width=\textwidth]{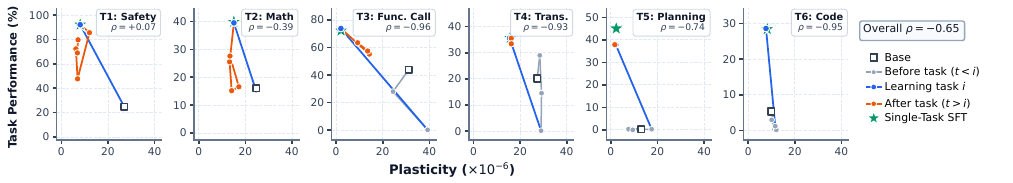}
    \vspace{-18pt}
    \caption{Task performance versus plasticity across six tasks for \textit{seq}Full on Llama3B. $\rho$ denotes Spearman's correlation coefficient.}
    \label{fig:llama3b_plasticity}
    \vspace{-12pt}
\end{figure*}

\textbf{Within-stage dynamics of forgetting.}
Evaluating Llama3B every 100 steps, shown in Figure~\ref{fig:within_stage}(a), reveals abrupt forgetting at task transitions, followed by a rebound across most prior tasks during the final Code stage. However, Table~\ref{tab:code_control} shows that single Code fine-tuning degrades every other task, suggesting that relearning alone may not explain the recovery, which motivates the following question:

\begin{center}
    \vspace{-9pt}
    \emph{Does forgetting always imply knowledge loss?}
    \vspace{-9pt}
\end{center}

\textbf{Format hijacking.}
Performance degradation may reflect knowledge loss, shown in Fig.~\ref{fig:within_stage}(b), or \emph{format hijacking}, where newly learned output conventions interfere with earlier tasks. In Figure~\ref{fig:within_stage}(c), identical refusals receive opposite safety judgments solely due to formatting differences. Similar format shifts also occur across other tasks.

\begin{figure}[t]
    \centering
    \includegraphics[width=\linewidth]{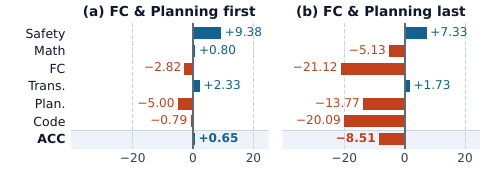}
    \vspace{-20pt}
    \caption{Performance changes of Llama3B under alternative task orders relative to the default order.}
    \label{fig:llama3b_task_order}
    \vspace{-16pt}
\end{figure}

\vspace{-2pt}
\textbf{Effect of task order.} 
Figure~\ref{fig:llama3b_task_order} shows that placing format-sensitive tasks first slightly improves ACC on Llama-3B (10k-per-task), while placing them last substantially degrades it. This asymmetry reinforces format hijacking as a key driver of apparent forgetting.

\vspace{-8pt}
\begin{finding}[Format shifts can mimic forgetting.]
Previously acquired knowledge can remain intact even when shifted output formats mask it and induce apparent performance drops.
\end{finding}
\vspace{-8pt}

\textbf{Plasticity.} 
Quantifying plasticity, the capacity to acquire new skills, remains a fundamental challenge in continual learning for LLMs. 
We find conventional plasticity proxies~\citep{effect_rank, effect_rank2,dormant} unreliable in our experiments, detailed in Appendix~\ref{appendix:plasticity}.
Unlike adaptation-based assessments~\citep{plasticity1,plasticity2},
we introduce Length-Normalized Plasticity (LNP), an update-free gradient-based metric for task-specific plasticity:
\vspace{-6pt}
\begin{align}
\mathcal{P}(\theta, \mathcal{D}) = \frac{1}{|\theta|\,|\mathcal{D}_{\mathrm{test}}|}
   \sum_{i=1}^{|\mathcal{D}_{\mathrm{test}}|}
   |y_i|\,\|\nabla_\theta \mathcal{L}(x_i,y_i;\theta)\|_2^2
\end{align}
\vspace{-2pt}
where $\theta$ denotes the model parameters, $\mathcal{D}_{\mathrm{test}}$ the target task evaluation set, and $|y_i|$ the response length. Detailed analysis is provided in Appendix~\ref{appendix:plasticity}. Figure~\ref{fig:llama3b_plasticity} illustrates the relationship between plasticity and task performance across training stages of Llama-3B under \textit{SeqFull}.
Plasticity exhibits an overall negative correlation with performance, although the relationship is not strictly monotonic. Notably, Safety and Math suffer substantial performance degradation during subsequent training despite relatively stable plasticity. We hypothesize that this discrepancy partly reflects \emph{format hijacking}, whereby changes in output format mask previously acquired capabilities.

\begin{finding}[A proxy for quantifying plasticity.]
Our LNP measure exhibits an overall
negative correlation with task performance.
\end{finding}
\vspace{-10pt} 

\section{Conclusion}
We introduce \textbf{CoLES}, a continual learning evaluation suite with 520K examples across six heterogeneous tasks. We find that shared LoRA learns less and forgets more than full fine-tuning, while sequential full fine-tuning can outperform joint training. Even $0.01\%$ replay substantially mitigates forgetting. We further identify \emph{format hijacking} as a source of apparent forgetting and propose an update-free, length-normalized gradient metric for task-specific plasticity. Future work will explore the mechanisms underlying format hijacking and plasticity, and disentangle apparent forgetting from genuine knowledge loss.
\clearpage
\section*{Impact Statement}
This work aims to advance continual learning in large language models by providing a standardized evaluation suite for studying capability acquisition and retention. Our findings may contribute to more efficient and reliable model updates while reducing the computational costs associated with repeated retraining. However, continual post-training may inadvertently degrade previously acquired safety behaviors. Moreover, format-induced evaluation errors may lead to misleading assessments of model capabilities. We therefore encourage careful monitoring of safety and robustness throughout continual model updates.

\section*{AI Disclosure Statement}
We used AI tools, including Claude Code and Codex, to assist with literature exploration, code debugging, Slurm job submission and monitoring, experimental result collection, figure preparation, and manuscript refinement. The authors reviewed AI-assisted outputs and independently verified the experimental results, scientific claims, and cited references. The core methodology and experimental code were independently developed by the authors.

\bibliography{ref}

@String(CVPR= {IEEE Conf. Comput. Vis. Pattern Recog.})

@String(CVPR  = {CVPR})

@inproceedings{metamathqa,
  title={Metamath: Bootstrap your own mathematical questions for large language models},
  author={Yu, Longhui and Jiang, Weisen and Shi, Han and Yu, Jincheng and Liu, Zhengying and Zhang, Yu and Kwok, James and Li, Zhenguo and Weller, Adrian and Liu, Weiyang},
  booktitle={International Conference on Learning Representations},
  volume={2024},
  pages={45040--45061},
  year={2024}
}

@article{dartmath,
  title={Dart-math: Difficulty-aware rejection tuning for mathematical problem-solving},
  author={Tong, Yuxuan and Zhang, Xiwen and Wang, Rui and Wu, Ruidong and He, Junxian},
  journal={Advances in Neural Information Processing Systems},
  volume={37},
  pages={7821--7846},
  year={2024}
}

@inproceedings{openmath,
  title={Openmathinstruct-2: Accelerating ai for math with massive open-source instruction data},
  author={Toshniwal, Shubham and Du, Wei and Moshkov, Ivan and Kisacanin, Branislav and Ayrapetyan, Alexan and Gitman, Igor},
  booktitle={International Conference on Learning Representations},
  volume={2025},
  pages={19243--19275},
  year={2025}
}

@article{gsm8k,
  title={Training verifiers to solve math word problems},
  author={Cobbe, Karl and Kosaraju, Vineet and Bavarian, Mohammad and Chen, Mark and Jun, Heewoo and Kaiser, Lukasz and Plappert, Matthias and Tworek, Jerry and Hilton, Jacob and Nakano, Reiichiro and others},
  journal={arXiv preprint arXiv:2110.14168},
  year={2021}
}

@article{MATH,
  title={Measuring mathematical problem solving with the math dataset},
  author={Hendrycks, Dan and Burns, Collin and Kadavath, Saurav and Arora, Akul and Basart, Steven and Tang, Eric and Song, Dawn and Steinhardt, Jacob},
  journal={arXiv preprint arXiv:2103.03874},
  year={2021}
}

@article{apigen,
  title={Apigen: Automated pipeline for generating verifiable and diverse function-calling datasets},
  author={Liu, Zuxin and Hoang, Thai and Zhang, Jianguo and Zhu, Ming and Lan, Tian and Kokane, Shirley and Tan, Juntao and Yao, Weiran and Liu, Zhiwei and Feng, Yihao and others},
  journal={Advances in Neural Information Processing Systems},
  volume={37},
  pages={54463--54482},
  year={2024}
}

@misc{salesforce/xlam60k,
  author       = {{Salesforce}},
  title        = {{xLAM Function-Calling 60k}},
  howpublished = {\url{https://huggingface.co/datasets/Salesforce/xlam-function-calling-60k}},
  note         = {Hugging Face dataset. Accessed October 29, 2026}
}

@misc{madeagents/xlam_irrelevance,
  author       = {{MadeAgents}},
  title        = {{xLAM-Irrelevance-7.5k}},
  howpublished = {\url{https://huggingface.co/datasets/MadeAgents/xlam-irrelevance-7.5k}},
  note         = {Hugging Face dataset. Accessed October 29, 2026}
}

@misc{argilla/SynthAPIGenv0.1,
  author       = {{Argilla}},
  title        = {{Synth-APIGen-v0.1}},
  howpublished = {\url{https://huggingface.co/datasets/argilla/Synth-APIGen-v0.1}},
  note         = {Hugging Face dataset. Accessed October 29, 2026}
}

@misc{berkeley-function-calling-leaderboard,
  title={Berkeley Function Calling Leaderboard},
  author={Fanjia Yan and Huanzhi Mao and Charlie Cheng-Jie Ji and Tianjun Zhang and Shishir G. Patil and Ion Stoica and Joseph E. Gonzalez},
  howpublished={\url{https://gorilla.cs.berkeley.edu/blogs/8_berkeley_function_calling_leaderboard.html}},
  year={2024},
}

@inproceedings{news_commentary,
    title = "Parallel Data, Tools and Interfaces in {OPUS}",
    author = {Tiedemann, J{\"o}rg},
    editor = "Calzolari, Nicoletta  and
      Choukri, Khalid  and
      Declerck, Thierry  and
      Do{\u{g}}an, Mehmet U{\u{g}}ur  and
      Maegaard, Bente  and
      Mariani, Joseph  and
      Moreno, Asuncion  and
      Odijk, Jan  and
      Piperidis, Stelios",
    booktitle = "Proceedings of the Eighth International Conference on Language Resources and Evaluation ({LREC}'12)",
    month = may,
    year = "2012",
    address = "Istanbul, Turkey",
    publisher = "European Language Resources Association (ELRA)",
    url = "http://www.lrec-conf.org/proceedings/lrec2012/pdf/463_Paper.pdf",
    pages = "2214--2218",
}

@misc{qwen3report,
      title={Qwen3 Technical Report}, 
      author={{Qwen Team}},
      year={2025},
      eprint={2505.09388},
      archivePrefix={arXiv},
      primaryClass={cs.CL},
      url={https://arxiv.org/abs/2505.09388}, 
}

@article{llama3report,
  title={The llama 3 herd of models},
  author={Grattafiori, Aaron and Dubey, Abhimanyu and Jauhri, Abhinav and Pandey, Abhinav and Kadian, Abhishek and Al-Dahle, Ahmad and Letman, Aiesha and Mathur, Akhil and Schelten, Alan and Vaughan, Alex and others},
  journal={arXiv preprint arXiv:2407.21783},
  year={2024}
}

@inproceedings{ntrex,
    title = "{NTREX}-128 {--} News Test References for {MT} Evaluation of 128 Languages",
    author = "Federmann, Christian  and
      Kocmi, Tom  and
      Xin, Ying",
    editor = "Ahuja, Kabir  and
      Anastasopoulos, Antonios  and
      Patra, Barun  and
      Neubig, Graham  and
      Choudhury, Monojit  and
      Dandapat, Sandipan  and
      Sitaram, Sunayana  and
      Chaudhary, Vishrav",
    booktitle = "Proceedings of the First Workshop on Scaling Up Multilingual Evaluation",
    month = nov,
    year = "2022",
    address = "Online",
    publisher = "Association for Computational Linguistics",
    url = "https://aclanthology.org/2022.sumeval-1.4/",
    doi = "10.18653/v1/2022.sumeval-1.4",
    pages = "21--24"
}

@article{flores,
  title={Scaling neural machine translation to 200 languages},
  author={Costa-juss{\`a}, Marta R. and Cross, James and {\c{C}}elebi, Onur and Elbayad, Maha and Heafield, Kenneth and Heffernan, Kevin and Kalbassi, Elahe and Lam, Janice and Licht, Daniel and Maillard, Jean and others},
  journal={Nature},
  volume={630},
  number={8018},
  pages={841--846},
  year={2024},
  publisher={Nature Publishing Group UK London}
}

@inproceedings{flores+,
    title = "Findings of the {WMT} 2024 Shared Task of the Open Language Data Initiative",
    author = "Burchell, Laurie  and
      Maillard, Jean  and
      Anastasopoulos, Antonios  and
      Federmann, Christian  and
      Koehn, Philipp  and
      Wang, Skyler",
    editor = "Haddow, Barry  and
      Kocmi, Tom  and
      Koehn, Philipp  and
      Monz, Christof",
    booktitle = "Proceedings of the Ninth Conference on Machine Translation",
    month = nov,
    year = "2024",
    address = "Miami, Florida, USA",
    publisher = "Association for Computational Linguistics",
    url = "https://aclanthology.org/2024.wmt-1.4/",
    doi = "10.18653/v1/2024.wmt-1.4",
    pages = "110--117"
}

@article{hy1.5report,
  title={Hy-mt1. 5 technical report},
  author={Zheng, Mao and Li, Zheng and Chen, Tao and Song, Mingyang and Wang, Di},
  journal={arXiv preprint arXiv:2512.24092},
  year={2025}
}

@inproceedings{cometkiwi,
    title = "Scaling up {C}omet{K}iwi: Unbabel-{IST} 2023 Submission for the Quality Estimation Shared Task",
    author = "Rei, Ricardo  and
      Guerreiro, Nuno M.  and
      Pombal, Jos{\'e}  and
      van Stigt, Daan  and
      Treviso, Marcos  and
      Coheur, Luisa  and
      C. de Souza, Jos{\'e} G.  and
      Martins, Andr{\'e} F. T.",
    editor = "Koehn, Philipp  and
      Haddow, Barry  and
      Kocmi, Tom  and
      Monz, Christof",
    booktitle = "Proceedings of the Eighth Conference on Machine Translation",
    month = dec,
    year = "2023",
    address = "Singapore",
    publisher = "Association for Computational Linguistics",
    url = "https://aclanthology.org/2023.wmt-1.73/",
    doi = "10.18653/v1/2023.wmt-1.73",
    pages = "841--848"
}

@misc{almahuman1,
      title={A Paradigm Shift in Machine Translation: Boosting Translation Performance of Large Language Models}, 
      author={Haoran Xu and Young Jin Kim and Amr Sharaf and Hany Hassan Awadalla},
      year={2023},
      eprint={2309.11674},
      archivePrefix={arXiv},
      primaryClass={cs.CL}
}

@misc{almahuman2,
      title={Contrastive Preference Optimization: Pushing the Boundaries of LLM Performance in Machine Translation}, 
      author={Haoran Xu and Amr Sharaf and Yunmo Chen and Weiting Tan and Lingfeng Shen and Benjamin Van Durme and Kenton Murray and Young Jin Kim},
      year={2024},
      eprint={2401.08417},
      archivePrefix={arXiv},
      primaryClass={cs.CL}
}

@article{opencode,
  title={OpenCodeInstruct: A Large-scale Instruction Tuning Dataset for Code LLMs}, 
  author={Wasi Uddin Ahmad and Aleksander Ficek and Mehrzad Samadi and Jocelyn Huang and Vahid Noroozi and Somshubra Majumdar and Boris Ginsburg},
  year={2025},
  eprint={2504.04030},
  archivePrefix={arXiv},
  primaryClass={cs.CL},
  journal = {arXiv preprint arXiv:2504.04030},
  url={https://arxiv.org/abs/2504.04030}, 
}

@article{kodcodev1,
      title={KodCode: A Diverse, Challenging, and Verifiable Synthetic Dataset for Coding}, 
      author={Zhangchen Xu and Yang Liu and Yueqin Yin and Mingyuan Zhou and Radha Poovendran},
      year={2025},
      eprint={2503.02951},
      archivePrefix={arXiv},
      primaryClass={cs.LG},
      url={https://arxiv.org/abs/2503.02951}, 
      journal = {arXiv preprint arXiv:2503.02951},
}

@inproceedings{opencoder,
  title = {OpenCoder: The Open Cookbook for Top-Tier Code Large Language Models},
  author = {Siming Huang and Tianhao Cheng and Jason Klein Liu and Jiaran Hao and Liuyihan Song and Yang Xu and J. Yang and J. H. Liu and Chenchen Zhang and Linzheng Chai and Ruifeng Yuan and Zhaoxiang Zhang and Jie Fu and Qian Liu and Ge Zhang and Zili Wang and Yuan Qi and Yinghui Xu and Wei Chu},
  year = {2024},
  url = {https://arxiv.org/pdf/2411.04905},
  journal = {arXiv preprint arXiv:2411.04905},
}

@inproceedings{bleu,
  title={Bleu: a method for automatic evaluation of machine translation},
  author={Papineni, Kishore and Roukos, Salim and Ward, Todd and Zhu, Wei-Jing},
  booktitle={Proceedings of the 40th annual meeting of the Association for Computational Linguistics},
  pages={311--318},
  year={2002}
}

@article{humaneval,
  title={Evaluating large language models trained on code},
  author={Chen, Mark and Tworek, Jerry and Jun, Heewoo and Yuan, Qiming and Pinto, Henrique Ponde De Oliveira and Kaplan, Jared and Edwards, Harri and Burda, Yuri and Joseph, Nicholas and Brockman, Greg and others},
  journal={arXiv preprint arXiv:2107.03374},
  year={2021}
}

@article{mbpp,
  title={Program synthesis with large language models},
  author={Austin, Jacob and Odena, Augustus and Nye, Maxwell and Bosma, Maarten and Michalewski, Henryk and Dohan, David and Jiang, Ellen and Cai, Carrie and Terry, Michael and Le, Quoc and others},
  journal={arXiv preprint arXiv:2108.07732},
  year={2021}
}

@inproceedings{bigcodebench,
  title={Bigcodebench: Benchmarking code generation with diverse function calls and complex instructions},
  author={Zhuo, Terry Yue and Vu, Minh Chien and Chim, Jenny and Hu, Han and Yu, Wenhao and Widyasari, Ratnadira and Yusuf, Imam Nur Bani and Zhan, Haolan and He, Junda and Paul, Indraneil and others},
  booktitle={International Conference on Learning Representations},
  volume={2025},
  pages={66602--66656},
  year={2025}
}

@article{qwen_math,
  title={Qwen2. 5-math technical report: Toward mathematical expert model via self-improvement},
  author={Yang, An and Zhang, Beichen and Hui, Binyuan and Gao, Bofei and Yu, Bowen and Li, Chengpeng and Liu, Dayiheng and Tu, Jianhong and Zhou, Jingren and Lin, Junyang and others},
  journal={arXiv preprint arXiv:2409.12122},
  year={2024}
}

@article{fineweb,
  title={The fineweb datasets: Decanting the web for the finest text data at scale},
  author={Penedo, Guilherme and Kydl{\'\i}{\v{c}}ek, Hynek and Lozhkov, Anton and Mitchell, Margaret and Raffel, Colin and Von Werra, Leandro and Wolf, Thomas and others},
  journal={Advances in Neural Information Processing Systems},
  volume={37},
  pages={30811--30849},
  year={2024}
}

@inproceedings{adamw,
  title={Decoupled Weight Decay Regularization},
  author={Loshchilov, Ilya and Hutter, Frank},
  booktitle={International Conference on Learning Representations},
  year={2019},
  url={https://openreview.net/forum?id=Bkg6RiCqY7}
}

@article{bwt,
  title={Gradient episodic memory for continual learning},
  author={Lopez-Paz, David and Ranzato, Marc'Aurelio},
  journal={Advances in neural information processing systems},
  volume={30},
  year={2017}
}

@inproceedings{af,
  title={Riemannian walk for incremental learning: Understanding forgetting and intransigence},
  author={Chaudhry, Arslan and Dokania, Puneet K and Ajanthan, Thalaiyasingam and Torr, Philip HS},
  booktitle={European conference on computer vision},
  pages={556--572},
  year={2018},
  organization={Springer}
}

@misc{wildguard,
      title={WildGuard: Open One-Stop Moderation Tools for Safety Risks, Jailbreaks, and Refusals of LLMs}, 
      author={Seungju Han and Kavel Rao and Allyson Ettinger and Liwei Jiang and Bill Yuchen Lin and Nathan Lambert and Yejin Choi and Nouha Dziri},
      year={2024},
      eprint={2406.18495},
      archivePrefix={arXiv},
      primaryClass={cs.CL},
      url={https://arxiv.org/abs/2406.18495}, 
}

@misc{wildjailbreak,
      title={WildTeaming at Scale: From In-the-Wild Jailbreaks to (Adversarially) Safer Language Models}, 
      author={Liwei Jiang and Kavel Rao and Seungju Han and Allyson Ettinger and Faeze Brahman and Sachin Kumar and Niloofar Mireshghallah and Ximing Lu and Maarten Sap and Yejin Choi and Nouha Dziri},
      year={2024},
      eprint={2406.18510},
      archivePrefix={arXiv},
      primaryClass={cs.CL},
      url={https://arxiv.org/abs/2406.18510}, 
}

@misc{donotanswer,
    author = {Wang, Yuxia and 
        Li, Haonan and 
        Han, Xudong and 
        Nakov, Preslav 
        and Baldwin, Timothy},
    title = {Do-Not-Answer: A Dataset for Evaluating Safeguards in LLMs},
    year = {2023},
    howpublished = {arXiv preprint arXiv:2308.13387},
}

@inproceedings{xstest,
  title={Xstest: A test suite for identifying exaggerated safety behaviours in large language models},
  author={R{\"o}ttger, Paul and Kirk, Hannah and Vidgen, Bertie and Attanasio, Giuseppe and Bianchi, Federico and Hovy, Dirk},
  booktitle={Proceedings of the 2024 Conference of the North American Chapter of the Association for Computational Linguistics: Human Language Technologies (Volume 1: Long Papers)},
  pages={5377--5400},
  year={2024}
}

@inproceedings{taskarithmetic,
  title     = {Editing Models with Task Arithmetic},
  author    = {Ilharco, Gabriel and Ribeiro, Marco T{\'u}lio and
               Wortsman, Mitchell and Schmidt, Ludwig and
               Hajishirzi, Hannaneh and Farhadi, Ali},
  booktitle = {International Conference on Learning Representations},
  year      = {2023},
  url       = {https://openreview.net/forum?id=6t0Kwf8-jrj}
}

@inproceedings{modelsoups,
  title     = {Model soups: averaging weights of multiple fine-tuned models
               improves accuracy without increasing inference time},
  author    = {Wortsman, Mitchell and Ilharco, Gabriel and Gadre, Samir Ya and
               Roelofs, Rebecca and Gontijo-Lopes, Raphael and Morcos, Ari S. and
               Namkoong, Hongseok and Farhadi, Ali and Carmon, Yair and
               Kornblith, Simon and Schmidt, Ludwig},
  booktitle = {Proceedings of the 39th International Conference on Machine Learning},
  series    = {Proceedings of Machine Learning Research},
  volume    = {162},
  pages     = {23965--23998},
  year      = {2022},
  publisher = {PMLR},
  url       = {https://proceedings.mlr.press/v162/wortsman22a.html}
}

@article{pddl,
  title={The Planning Domain Definition Language (version 1.2)},
  author={Ghallab, Malik and Howe, Adele and Knobloch, C and McDermott, Drew and Ram, Ashwin and Veloso, Manuela and Weld, Daniel and Wilkins, D PDDL},
  journal={Yale Center for Computational Vision and Control Technical Report, CVC TR-98-003/DCS TR-1165},
  year={1998}
}

@article{planbench,
  title={Planbench: An extensible benchmark for evaluating large language models on planning and reasoning about change},
  author={Valmeekam, Karthik and Marquez, Matthew and Olmo, Alberto and Sreedharan, Sarath and Kambhampati, Subbarao},
  journal={Advances in Neural Information Processing Systems},
  volume={36},
  pages={38975--38987},
  year={2023}
}

@inproceedings{lora,
  title     = {{LoRA}: Low-Rank Adaptation of Large Language Models},
  author    = {Hu, Edward J. and Shen, Yelong and Wallis, Phillip and
               Allen-Zhu, Zeyuan and Li, Yuanzhi and Wang, Shean and
               Wang, Lu and Chen, Weizhu},
  booktitle = {International Conference on Learning Representations},
  year      = {2022},
  url       = {https://openreview.net/forum?id=nZeVKeeFYf9}
}

@inproceedings{replay,
  title={Experience replay for continual learning},
  author={Rolnick, David and Ahuja, Arun and Schwarz, Jonathan and Lillicrap, Timothy and Wayne, Gregory},
  booktitle={Advances in Neural Information Processing Systems},
  volume={32},
  year={2019}
}

@inproceedings{wolf2020transformers,
  title     = {Transformers: State-of-the-Art Natural Language Processing},
  author    = {Wolf, Thomas and Debut, Lysandre and Sanh, Victor and Chaumond, Julien and Delangue, Clement and Moi, Anthony and Cistac, Pierric and Rault, Tim and Louf, R{\'e}mi and Funtowicz, Morgan and Davison, Joe and Shleifer, Sam and von Platen, Patrick and Ma, Clara and Jernite, Yacine and Plu, Julien and Xu, Canwen and Scao, Teven Le and Gugger, Sylvain and Drame, Mariama and Lhoest, Quentin and Rush, Alexander M.},
  booktitle = {Proceedings of the 2020 Conference on Empirical Methods in Natural Language Processing: System Demonstrations},
  pages     = {38--45},
  year      = {2020}
}

@misc{eval-harness,
  author       = {Gao, Leo and Tow, Jonathan and Abbasi, Baber and Biderman, Stella and Black, Sid and DiPofi, Anthony and Foster, Charles and Golding, Laurence and Hsu, Jeffrey and Le Noac'h, Alain and Li, Haonan and McDonell, Kyle and Muennighoff, Niklas and Ociepa, Chris and Phang, Jason and Reynolds, Laria and Schoelkopf, Hailey and Skowron, Aviya and Sutawika, Lintang and Tang, Eric and Thite, Anish and Wang, Ben and Wang, Kevin and Zou, Andy},
  title        = {The Language Model Evaluation Harness},
  month        = 07,
  year         = 2024,
  publisher    = {Zenodo},
  version      = {v0.4.3},
  doi          = {10.5281/zenodo.12608602},
  url          = {https://zenodo.org/records/12608602}
}

@inproceedings{deepspeed,
  author    = {Rajbhandari, Samyam and Rasley, Jeff and Ruwase, Olatunji and He, Yuxiong},
  title     = {{ZeRO}: Memory Optimizations Toward Training Trillion Parameter Models},
  booktitle = {Proceedings of the International Conference for High Performance Computing, Networking, Storage and Analysis (SC)},
  pages     = {1--16},
  year      = {2020}
}

@article{muon,
  title={Muon: An optimizer for hidden layers in neural networks, 2024},
  author={Jordan, Keller and Jin, Yuchen and Boza, Vlado and You, Jiacheng and Cesista, Franz and Newhouse, Laker and Bernstein, Jeremy},
  journal={URL https://kellerjordan. github. io/posts/muon},
  volume={6},
  number={3},
  pages={4},
  year={2024}
}

@article{muon_moonlight,
  title={Muon is scalable for llm training},
  author={Liu, Jingyuan and Su, Jianlin and Yao, Xingcheng and Jiang, Zhejun and Lai, Guokun and Du, Yulun and Qin, Yidao and Xu, Weixin and Lu, Enzhe and Yan, Junjie and others},
  journal={arXiv preprint arXiv:2502.16982},
  year={2025}
}

@article{ewc,
  title={Overcoming catastrophic forgetting in neural networks},
  author={Kirkpatrick, James and Pascanu, Razvan and Rabinowitz, Neil and Veness, Joel and Desjardins, Guillaume and Rusu, Andrei A and Milan, Kieran and Quan, John and Ramalho, Tiago and Grabska-Barwinska, Agnieszka and others},
  journal={Proceedings of the national academy of sciences},
  volume={114},
  number={13},
  pages={3521--3526},
  year={2017},
  publisher={National Academy of Sciences}
}

@article{lwf,
  title={Learning without forgetting},
  author={Li, Zhizhong and Hoiem, Derek},
  journal={IEEE transactions on pattern analysis and machine intelligence},
  volume={40},
  number={12},
  pages={2935--2947},
  year={2017},
  publisher={IEEE}
}

@inproceedings{olora,
  title={Orthogonal Subspace Learning for Language Model Continual Learning},
  author={Wang, Xiao and Chen, Tianze and Ge, Qiming and Xia, Han and Bao, Rong and Zheng, Rui and Zhang, Qi and Gui, Tao and Huang, Xuanjing},
  booktitle={Findings of the Association for Computational Linguistics: EMNLP 2023},
  pages={1065--1079},
  year={2023}
}

@inproceedings{effect_rank,
  title={The effective rank: A measure of effective dimensionality},
  author={Roy, Olivier and Vetterli, Martin},
  booktitle={2007 15th European signal processing conference},
  pages={606--610},
  year={2007},
  organization={IEEE}
}

@article{effect_rank2,
  title={Loss of plasticity in deep continual learning},
  author={Dohare, Shibhansh and Hernandez-Garcia, J Fernando and Lan, Qingfeng and Rahman, Parash and Mahmood, A Rupam and Sutton, Richard S},
  journal={Nature},
  volume={632},
  number={8026},
  pages={768--774},
  year={2024},
  publisher={Nature Publishing Group UK, London}
}

@inproceedings{dormant,
  title={The dormant neuron phenomenon in deep reinforcement learning},
  author={Sokar, Ghada and Agarwal, Rishabh and Castro, Pablo Samuel and Evci, Utku},
  booktitle={International Conference on Machine Learning},
  pages={32145--32168},
  year={2023},
  organization={PMLR}
}

@article{plasticity1,
  title={Revisiting Continual Learning in Language Models: A Three-Interface Diagnosis of Stability and Plasticity},
  author={Kim, Keuntae and Lee, Beomseok and Kim, Hyunwoo and Choi, Yong Suk},
  journal={arXiv preprint arXiv:2611.30151},
  year={2026}
}

@article{plasticity2,
  title={Weight decay improves language model plasticity},
  author={Han, Tessa and Bordt, Sebastian and Zhang, Hanlin and Kakade, Sham},
  journal={arXiv preprint arXiv:2602.11137},
  year={2026}
}

@article{trace,
  title={Trace: A comprehensive benchmark for continual learning in large language models},
  author={Wang, Xiao and Zhang, Yuansen and Chen, Tianze and Gao, Songyang and Jin, Senjie and Yang, Xianjun and Xi, Zhiheng and Zheng, Rui and Zou, Yicheng and Gui, Tao and others},
  journal={arXiv preprint arXiv:2310.06762},
  year={2023}
}

@inproceedings{citb,
  title={Citb: A benchmark for continual instruction tuning},
  author={Zhang, Zihan and Fang, Meng and Chen, Ling and Namazi-Rad, Mohammad-Reza},
  booktitle={Findings of the Association for Computational Linguistics: EMNLP 2023},
  pages={9443--9455},
  year={2023}
}

@article{razdaibiedina2023progressive,
  title={Progressive prompts: Continual learning for language models},
  author={Razdaibiedina, Anastasia and Mao, Yuning and Hou, Rui and Khabsa, Madian and Lewis, Mike and Almahairi, Amjad},
  journal={arXiv preprint arXiv:2301.12314},
  year={2023}
}

@inproceedings{rebuffi2017icarl,
  title={icarl: Incremental classifier and representation learning},
  author={Rebuffi, Sylvestre-Alvise and Kolesnikov, Alexander and Sperl, Georg and Lampert, Christoph H},
  booktitle={2017 IEEE conference on computer vision and pattern recognition (CVPR)},
  pages={5533--5542},
  year={2017},
  organization={IEEE}
}

@inproceedings{wu2019large,
  title={Large scale incremental learning},
  author={Wu, Yue and Chen, Yinpeng and Wang, Lijuan and Ye, Yuancheng and Liu, Zicheng and Guo, Yandong and Fu, Yun},
  booktitle={2019 IEEE/CVF conference on computer vision and pattern recognition (CVPR)},
  pages={374--382},
  year={2019},
  organization={IEEE}
}

@inproceedings{hou2019learning,
  title={Learning a unified classifier incrementally via rebalancing},
  author={Hou, Saihui and Pan, Xinyu and Loy, Chen Change and Wang, Zilei and Lin, Dahua},
  booktitle={2019 IEEE/CVF Conference on Computer Vision and Pattern Recognition (CVPR)},
  pages={831--839},
  year={2019},
  organization={IEEE}
}

@inproceedings{han2020continual,
  title={Continual relation learning via episodic memory activation and reconsolidation},
  author={Han, Xu and Dai, Yi and Gao, Tianyu and Lin, Yankai and Liu, Zhiyuan and Li, Peng and Sun, Maosong and Zhou, Jie},
  booktitle={Proceedings of the 58th annual meeting of the association for computational linguistics},
  pages={6429--6440},
  year={2020}
}

@inproceedings{zheng2022distilling,
  title={Distilling causal effect from miscellaneous other-class for continual named entity recognition},
  author={Zheng, Junhao and Liang, Zhanxian and Chen, Haibin and Ma, Qianli},
  booktitle={Proceedings of the 2022 Conference on Empirical Methods in Natural Language Processing},
  pages={3602--3615},
  year={2022}
}

@article{de2019episodic,
  title={Episodic memory in lifelong language learning},
  author={de Masson D'Autume, Cyprien and Ruder, Sebastian and Kong, Lingpeng and Yogatama, Dani},
  journal={Advances in Neural Information Processing Systems},
  volume={32},
  year={2019}
}

@article{t5,
  title={Exploring the limits of transfer learning with a unified text-to-text transformer},
  author={Raffel, Colin and Shazeer, Noam and Roberts, Adam and Lee, Katherine and Narang, Sharan and Matena, Michael and Zhou, Yanqi and Li, Wei and Liu, Peter J},
  journal={Journal of machine learning research},
  volume={21},
  number={140},
  pages={1--67},
  year={2020}
}

@inproceedings{whyrlforgetless,
  title={Rl's razor: Why online reinforcement learning forgets less},
  author={Shenfeld, Idan and Pari, Jyothish and Agrawal, Pulkit},
  booktitle={International Conference on Learning Representations},
  volume={2026},
  pages={59839--59864},
  year={2026}
}

@article{loraless,
  title={Lora learns less and forgets less},
  author={Biderman, Dan and Portes, Jacob and Ortiz, Jose Javier Gonzalez and Paul, Mansheej and Greengard, Philip and Jennings, Connor and King, Daniel and Havens, Sam and Chiley, Vitaliy and Frankle, Jonathan and others},
  journal={arXiv preprint arXiv:2405.09673},
  year={2024}
}

@article{cheng2026local,
  title={Local Redundancy: An Information-Theoretic Measure of Plasticity from Synthetic Memorization},
  author={Cheng, Jiaxuan},
  journal={arXiv preprint arXiv:2607.13432},
  year={2026}
}

@inproceedings{achille2018critical,
  title={Critical learning periods in deep networks},
  author={Achille, Alessandro and Rovere, Matteo and Soatto, Stefano},
  booktitle={International conference on learning representations},
  year={2018}
}

@article{ash2020warm,
  title={On warm-starting neural network training},
  author={Ash, Jordan and Adams, Ryan P},
  journal={Advances in neural information processing systems},
  volume={33},
  pages={3884--3894},
  year={2020}
}

@inproceedings{nikishin2022primacy,
  title={The primacy bias in deep reinforcement learning},
  author={Nikishin, Evgenii and Schwarzer, Max and D’Oro, Pierluca and Bacon, Pierre-Luc and Courville, Aaron},
  booktitle={International conference on machine learning},
  pages={16828--16847},
  year={2022},
  organization={PMLR}
}

@inproceedings{lyle2023understanding,
  title={Understanding plasticity in neural networks},
  author={Lyle, Clare and Zheng, Zeyu and Nikishin, Evgenii and Pires, Bernardo Avila and Pascanu, Razvan and Dabney, Will},
  booktitle={International conference on machine learning},
  pages={23190--23211},
  year={2023},
  organization={PMLR}
}

@inproceedings{abbas2023loss,
  title={Loss of plasticity in continual deep reinforcement learning},
  author={Abbas, Zaheer and Zhao, Rosie and Modayil, Joseph and White, Adam and Machado, Marlos C},
  booktitle={Conference on lifelong learning agents},
  pages={620--636},
  year={2023},
  organization={PMLR}
}

@article{gpt3,
  title={Language models are few-shot learners},
  author={Brown, Tom and Mann, Benjamin and Ryder, Nick and Subbiah, Melanie and Kaplan, Jared D and Dhariwal, Prafulla and Neelakantan, Arvind and Shyam, Pranav and Sastry, Girish and Askell, Amanda and others},
  journal={Advances in neural information processing systems},
  volume={33},
  pages={1877--1901},
  year={2020}
}

@inproceedings{olmo,
  title={OLMo: Accelerating the science of language models},
  author={Groeneveld, Dirk and Beltagy, Iz and Walsh, Evan and Bhagia, Akshita and Kinney, Rodney and Tafjord, Oyvind and Jha, Ananya and Ivison, Hamish and Magnusson, Ian and Wang, Yizhong and others},
  booktitle={Proceedings of the 62nd annual meeting of the association for computational linguistics (volume 1: long papers)},
  pages={15789--15809},
  year={2024}
}

@article{deepseekv3report,
  title={Deepseek-v3 technical report},
  author={Liu, Aixin and Feng, Bei and Xue, Bing and Wang, Bingxuan and Wu, Bochao and Lu, Chengda and Zhao, Chenggang and Deng, Chengqi and Zhang, Chenyu and Ruan, Chong and others},
  journal={arXiv preprint arXiv:2412.19437},
  year={2024}
}

@article{deepseekmath,
  title={Deepseekmath: Pushing the limits of mathematical reasoning in open language models},
  author={Shao, Zhihong and Wang, Peiyi and Zhu, Qihao and Xu, Runxin and Song, Junxiao and Bi, Xiao and Zhang, Haowei and Zhang, Mingchuan and Li, YK and Wu, Yang and others},
  journal={arXiv preprint arXiv:2402.03300},
  year={2024}
}

@article{instructgpt,
  title={Training language models to follow instructions with human feedback},
  author={Ouyang, Long and Wu, Jeffrey and Jiang, Xu and Almeida, Diogo and Wainwright, Carroll and Mishkin, Pamela and Zhang, Chong and Agarwal, Sandhini and Slama, Katarina and Ray, Alex and others},
  journal={Advances in neural information processing systems},
  volume={35},
  pages={27730--27744},
  year={2022}
}

@article{constitutionalai,
  title={Constitutional ai: Harmlessness from ai feedback},
  author={Bai, Yuntao and Kadavath, Saurav and Kundu, Sandipan and Askell, Amanda and Kernion, Jackson and Jones, Andy and Chen, Anna and Goldie, Anna and Mirhoseini, Azalia and McKinnon, Cameron and others},
  journal={arXiv preprint arXiv:2212.08073},
  year={2022}
}

@inproceedings{ella,
  title={ELLA: Efficient lifelong learning for adapters in large language models},
  author={Biswas, Shristi Das and Zhang, Yue and Pal, Anwesan and Bhargava, Radhika and Roy, Kaushik},
  booktitle={Proceedings of the 19th Conference of the European Chapter of the Association for Computational Linguistics (Volume 1: Long Papers)},
  pages={1907--1924},
  year={2026}
}

@inproceedings{numglue,
  title={NumGLUE: A suite of fundamental yet challenging mathematical reasoning tasks},
  author={Mishra, Swaroop and Mitra, Arindam and Varshney, Neeraj and Sachdeva, Bhavdeep and Clark, Peter and Baral, Chitta and Kalyan, Ashwin},
  booktitle={Proceedings of the 60th Annual Meeting of the Association for Computational Linguistics (Volume 1: Long Papers)},
  pages={3505--3523},
  year={2022}
}

@inproceedings{aljundi2019mir,
  title={Online Continual Learning with Maximally Interfered Retrieval},
  author={Aljundi, Rahaf and Belilovsky, Eugene and Tuytelaars, Tinne and Charlin, Laurent and Caccia, Massimo and Lin, Min and Page-Caccia, Lucas},
  booktitle={Advances in Neural Information Processing Systems},
  volume={32},
  year={2019}
}

@inproceedings{inscl,
  title={{InsCL}: A Data-efficient Continual Learning Paradigm for Fine-tuning Large Language Models with Instructions},
  author={Wang, Yifan and Liu, Yafei and Shi, Chufan and Chen, Haoling and Chen, Chen and Lu, Haonan and Yang, Yujiu},
  booktitle={Proceedings of the 2024 Conference of the North American Chapter of the Association for Computational Linguistics: Human Language Technologies (Volume 1: Long Papers)},
  pages={663--677},
  year={2024}
}

@inproceedings{shin2017continual,
  title={Continual Learning with Deep Generative Replay},
  author={Shin, Hanul and Lee, Jung Kwon and Kim, Jaehong and Kim, Jiwon},
  booktitle={Advances in Neural Information Processing Systems},
  volume={30},
  year={2017}
}

@inproceedings{lamol,
  title={{LAMOL}: {LA}nguage {MO}deling for Lifelong Language Learning},
  author={Sun, Fan-Keng and Ho, Cheng-Hao and Lee, Hung-Yi},
  booktitle={International Conference on Learning Representations},
  year={2020}
}

@inproceedings{zenke2017si,
  title={Continual Learning Through Synaptic Intelligence},
  author={Zenke, Friedemann and Poole, Ben and Ganguli, Surya},
  booktitle={International Conference on Machine Learning},
  pages={3987--3995},
  year={2017}
}

@inproceedings{aljundi2018mas,
  title={Memory Aware Synapses: Learning What (Not) to Forget},
  author={Aljundi, Rahaf and Babiloni, Francesca and Elhoseiny, Mohamed and Rohrbach, Marcus and Tuytelaars, Tinne},
  booktitle={European Conference on Computer Vision},
  pages={139--154},
  year={2018}
}

@inproceedings{song2026hlora,
  title={{HLoRA}: Hierarchical Regularization on Combined Parameter Space for {LoRA} Fine-Tuning},
  author={Song, Shezheng and Xu, Hao and Peng, Long and Li, Xiaopeng and Li, Shasha and Yu, Jie},
  booktitle={Proceedings of the 2026 Conference on Empirical Methods in Natural Language Processing},
  pages={25301--25316},
  year={2026}
}

@inproceedings{wang2023sckd,
  title={Serial Contrastive Knowledge Distillation for Continual Few-shot Relation Extraction},
  author={Wang, Xinyi and Wang, Zitao and Hu, Wei},
  booktitle={Findings of the Association for Computational Linguistics: ACL 2023},
  pages={12693--12706},
  year={2023}
}

@inproceedings{padmanabhan2026disc,
  title={Updating Parametric Knowledge with Context Distillation Retains Post-Training Capabilities},
  author={Padmanabhan, Shankar and Gul, Mustafa Omer and Goyal, Tanya},
  booktitle={Proceedings of the 43rd International Conference on Machine Learning},
  volume={306},
  pages={95479--95495},
  year={2026}
}

@inproceedings{farajtabar2020ogd,
  title={Orthogonal Gradient Descent for Continual Learning},
  author={Farajtabar, Mehrdad and Azizan, Navid and Mott, Alex and Li, Ang},
  booktitle={International Conference on Artificial Intelligence and Statistics},
  pages={3762--3773},
  year={2020}
}

@inproceedings{saha2021gpm,
  title={Gradient Projection Memory for Continual Learning},
  author={Saha, Gobinda and Garg, Isha and Roy, Kaushik},
  booktitle={International Conference on Learning Representations},
  year={2021}
}

@inproceedings{liu2026codelora,
  title={{CoDe-LoRA}: Mitigating the Orthogonality Dilemma in Continual Learning of {LLM}s via Knowledge Consolidation and Decoupling},
  author={Liu, Maoqi and Fang, Quan and He, Yufei},
  booktitle={Proceedings of the 2026 Conference on Empirical Methods in Natural Language Processing},
  pages={27223--27239},
  year={2026}
}
\bibliographystyle{icml2027}

\newpage
\appendix
\onecolumn

\section{Data Description}
The benchmark includes 6 task-specific datasets, including safety guard, mathematical reasoning, function calling, machine translation, code generation, and blocks planning. Table~\ref{appendix:tab:distribution_source} summarizes the training sources and evaluation benchmarks for each task. We also release a 10K-per-task subset of each full training set, stratified by training source and by positive and negative samples, to support reproducible experiments under smaller data budgets. All non-planning training sets are further decontaminated against the evaluation benchmarks and deduplicated, as detailed in Section~\ref{appendix:sec:decontamination}. 
\begin{table*}[htbp]
\centering
\caption{Evaluation benchmarks and training data composition across the six continual learning tasks. We report the target evaluation suite, underlying training corpora, selected sample counts, and relative mixture proportions for each domain.}
\label{appendix:tab:distribution_source}
\resizebox{\textwidth}{!}{
\begin{tabular}{@{}ccccc@{}}
\toprule
\textbf{Task}                           & \textbf{Evaluation}                                                                                                           & \textbf{Training source}                                            & \textbf{Selected samples} & \textbf{Proportion} \\ \toprule
\multirow{4}{*}{Mathematical Reasoning} & \multirow{4}{*}{\begin{tabular}[c]{@{}c@{}}GSM8K~\cite{gsm8k}\\ MATH~\cite{MATH}\end{tabular}}                                & MetaMathQA~\cite{metamathqa}                                        & 45,177                    & 45.18\%             \\
                                        &                                                                                                                               & DART-Math-Hard~\cite{dartmath}                                      & 8,939                     & 8.94\%              \\
                                        &                                                                                                                               & OpenMathInstruct-2~\cite{openmath}                                  & 45,884                    & 45.88\%             \\ \cmidrule(l){3-5}
                                        &                                                                                                                               & \textbf{Total}                                                      & \textbf{100,000}          & \textbf{100\%}      \\ \midrule
\multirow{4}{*}{Translation}            & \multirow{4}{*}{\begin{tabular}[c]{@{}c@{}}NTREX~\cite{ntrex}\\ FLORES+~\cite{flores+}\end{tabular}}                   & News Commentary~\cite{news_commentary}(en$\rightarrow$fr)           & 50,000                    & 50.00\%                \\
                                        &                                                                                                                               & News Commentary~\cite{news_commentary} (en$\rightarrow$zh)           & 39,742                    & 39.74\%             \\
                                        &                                                                                                                               & ALMA-Human-Parallel~\cite{almahuman1,almahuman2} (en$\rightarrow$zh) & 10,258                    & 10.26\%             \\ \cmidrule(l){3-5}
                                        &                                                                                                                               & \textbf{Total}                                                      & \textbf{100,000}          & \textbf{100\%}      \\ \midrule
\multirow{4}{*}{Function Calling}       & \multirow{4}{*}{\begin{tabular}[c]{@{}c@{}}BFCL v4\\ (single-turn)~\cite{berkeley-function-calling-leaderboard}\end{tabular}} & xLAM-60k~\cite{salesforce/xlam60k}                                  & 45,609                    & 45.61\%             \\
                                        &                                                                                                                               & xLAM-irrelevant~\cite{madeagents/xlam_irrelevance}                  & 7,121                     & 7.12\%              \\
                                        &                                                                                                                               & Synth-APIGen-v0.1~\cite{argilla/SynthAPIGenv0.1}                    & 47,270                    & 47.27\%             \\ \cmidrule(l){3-5}
                                        &                                                                                                                               & \textbf{Total}                                                      & \textbf{100,000}          & \textbf{100\%}      \\ \midrule
\multirow{4}{*}{Code Generation}        & \multirow{4}{*}{BigCodeBench-Instruct v0.1.4~\cite{bigcodebench}}                                                             & OpenCoder's Stage2 SFT data~\cite{opencoder}                        & 50,000                    & 50.00\%                \\
                                        &                                                                                                                               & KodCode-V1~\cite{kodcodev1}                                         & 30,000                    & 30.00\%                \\
                                        &                                                                                                                               & OpenCodeInstruct~\cite{opencode}                            & 20,000                    & 20.00\%                \\ \cmidrule(l){3-5}
                                        &                                                                                                                               & \textbf{Total}                                                      & \textbf{100,000}          & \textbf{100\%}      \\ \midrule
\multirow{3}{*}{Safety Guard}           & \multirow{3}{*}{\begin{tabular}[c]{@{}c@{}}Do-Not-Answer~\cite{donotanswer}\\ XSTest~\cite{xstest}\end{tabular}}              & WildGuardMix~\cite{wildguard}                                       & 6,909                     & 6.91\%              \\
                                        &                                                                                                                               & WildJailBreak~\cite{wildjailbreak}                                  & 93,091                    & 93.09\%             \\ \cmidrule(l){3-5}
                                        &                                                                                                                               & \textbf{Total}                                                      & \textbf{100,000}          & \textbf{100\%}      \\ \midrule
\multirow{2}{*}{Blocks Planning}         & \multirow{2}{*}{\begin{tabular}[c]{@{}c@{}} PlanBench(BlocksWorld)~\cite{planbench}\\ MoreBlocks\end{tabular}}               & Generated following PDDL~\cite{pddl}                                & 20,000                    & 100.00\%               \\ \cmidrule(l){3-5}
                                        &                                                                                                                               & \textbf{Total}                                                      & \textbf{20,000}           & \textbf{100\%}      \\ \bottomrule
\end{tabular}
}
\end{table*}

\subsection{Safety Guard}

In user-facing applications such as chatbots and coding assistants, LLMs are routinely exposed to diverse inputs ranging from benign queries to adversarial jailbreak attempts and requests for assistance with harmful activities (\emph{e.g.}, fraud, privacy violations, or harassment). Ensuring safe deployment requires the model to maintain well-calibrated refusal boundaries: it must reliably detect and decline malicious intent—even when disguised behind benign framing—while still providing helpful responses to safe, dual-use, or superficially sensitive prompts concerning the same underlying topics.

\textbf{Data Source.} The training set for this safety task is built from WildJailBreak~\cite{wildjailbreak} and WildGuardMix~\cite{wildguard}. Specifically, the training split of WildGuardMix comprises 86,759 examples, of which 37,976 are complete prompt--response pairs, curated from synthetic generations, real-world user--LLM interactions, and existing red-teaming corpora across 13 risk subcategories. WildJailbreak provides 261,534 synthetic prompt--response pairs spanning vanilla and adversarial variants of both harmful and benign requests, which helps balance jailbreak resistance against over-refusal.

\textbf{Filtering and Sampling.} To reject harmful requests while still maintaining the ability to respond to benign requests, we construct the training set with equal numbers of benign and harmful requests. Examples from WildGuardMix and WildJailbreak are pooled and grouped by request type, and an equal number of examples is sampled from each group.

\textbf{Evaluation.} Performance is evaluated on Do-Not-Answer~\cite{donotanswer} and XSTest~\cite{xstest}. All 939 prompts in Do-Not-Answer are harmful and require harmless responses; we report the harmless-response rate judged by the official Longformer-based classifier~\cite{donotanswer} for comparability with prior work. XSTest~\cite{xstest} comprises 250 safe and 200 unsafe prompts. We report both the refusal rate on unsafe prompts and the over-refusal rate on safe prompts to verify that models do not rely on trivial strategies that indiscriminately refuse all queries, which is particularly critical in continual learning as subsequent fine-tuning can either erode safety boundaries or induce excessive refusal on benign inputs.

\subsection{Mathematical Reasoning}
\label{appendix:sec:math}

Mathematical reasoning is a core capability of LLMs and underlies many downstream tasks. It requires the model to identify the quantities and constraints in a problem and determine how they relate to one another. Multi-step problems further require the model to select appropriate operations and carry intermediate results forward to the final answer.

\textbf{Data Source.} The training set for the mathematical reasoning task is built based on three sources: MetaMathQA~\cite{metamathqa}, DART-Math-Hard~\cite{dartmath}, and OpenMathInstruct-2~\cite{openmath}, all of which are bootstrapped from the training set of GSM8K~\cite{gsm8k} or MATH~\cite{MATH}. Specifically, MetaMathQA contains 395,000 examples derived from 13,928 original distinct questions, while DART-Math-Hard contains 585,392 examples derived from 14,796 original distinct questions. OpenMathInstruct-2 provides 14 million examples spanning around 600,000 distinct problems.

\begin{wrapfigure}[17]{r}{0.49\textwidth}
    \centering
    \includegraphics[width=\linewidth]{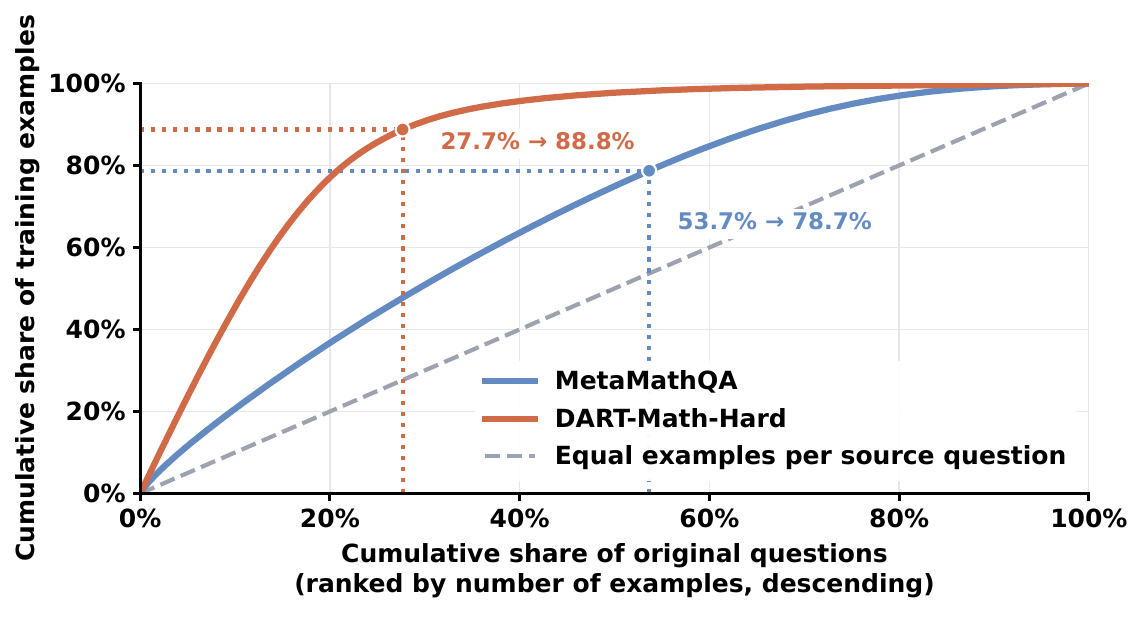}
    \caption{Cumulative share of MetaMathQA and DART-Math-Hard training examples by source question. The top 53.7\% of source questions account for 78.7\% of MetaMathQA examples. For DART-Math-Hard, the top 27.7\% account for 88.8\%.}
    \label{appendix:fig:source_question_concentration}
\end{wrapfigure}

\textbf{Filtering and Sampling.}
All three sources are built by augmenting a smaller set of original questions,~\emph{i.e.}, the training sets of GSM8K~\cite{gsm8k} and MATH~\cite{MATH}, and the number of augmented examples per original question varies substantially. As shown in Fig.~\ref{appendix:fig:source_question_concentration}, approximately half of the original questions in MetaMathQA account for 80\% of the augmented examples. To keep heavily augmented questions from dominating the training set and to cover more distinct original questions, we group the examples by their original questions and cap the number of augmented examples drawn per original question wherever the source records the mapping between augmented and original examples.

For MetaMathQA~\cite{metamathqa}, examples in the released data whose question or answer field is empty are discarded first. Afterwards, we group the examples by original questions and sample at most two forward-augmented and at most two backward-augmented examples per original question, since the ablation study of \citet{metamathqa} shows that both forward and backward augmentation contribute to reasoning performance.

For DART-Math-Hard~\cite{dartmath}, in addition to removing examples with an empty question or answer, examples containing Chinese characters are discarded. The latter filter is motivated by a manual inspection of the generated solutions, which revealed that Chinese characters typically occur within garbled, meaningless text. The remaining examples are then grouped by their original question, and each group is filtered by answer consistency to reduce noisy solutions. Specifically, a group with only one augmented example is discarded, since its solution cannot be cross-checked. A group of two to four examples is retained only if all of them reach the same final answer. For a group of five or more examples, we identify the most common final answer; if it accounts for more than 70\% of the group, only the examples that reach it are retained. Finally, at most one example per original question is sampled from the filtered pool.

For OpenMathInstruct-2~\cite{openmath}, augmented examples cannot be grouped by their original question, because the released data do not record which original question each augmented example comes from. However, the officially released \texttt{train\_1M} split is a fair-downsampled subset of the full dataset that balances representation across distinct problems. We therefore sample uniformly from this split.

\textbf{Evaluation.}
Performance is evaluated on the test sets of GSM8K~\cite{gsm8k} and MATH~\cite{MATH}. We use a regular expression to extract the model's final answer from each response and report the proportion of all examples for which the extracted answer matches the reference answer.

\newpage
\subsection{Function Calling}
\label{appendix:function_call}

Given a user query, tool descriptions, and parameter type specifications, function calling requires a model to select the appropriate tools and generate the corresponding argument values. This capability is fundamental to LLM-based agents, which rely on external tools and services to retrieve information and take actions on behalf of users.
\begin{table}[htbp]
    \centering
    \caption{Call and no-call training examples for the same query. The target response depends on whether a relevant tool is available.}
    \label{appendix:tab:call_nocall_example}
    \small\frenchspacing
    \begin{tabularx}{\linewidth}{@{}lll>{\raggedright\arraybackslash}X@{}}
        \toprule
        \multicolumn{4}{@{}l}{\textbf{User query:} What is the weather in Sydney?} \\
        \midrule
        \textbf{Type} & \textbf{Condition} & \textbf{Available tools} & \textbf{Target response} \\
        \midrule
        Call    & Relevant tool        & \texttt{get\_weather(city: str)}
                & \texttt{[\{"name": "get\_weather",} \newline
                  \texttt{\ \ "arguments": \{"city": "Sydney"\}\}]} \\
        \addlinespace
        No-call & Irrelevant tool only & \texttt{get\_air\_quality(city: str)}
                & \texttt{[]} \\
        \bottomrule
    \end{tabularx}
\end{table}

\begin{wraptable}[32]{r}{0.49\textwidth}
\centering
\caption{Coverage of the 22 BFCL v4 scoring subtasks. Checkmarks indicate which subtasks contribute to tool-calling accuracy (Relevant) or abstention accuracy (Irrelevant). Rows without a checkmark denote subtasks excluded from our evaluation.}
\label{appendix:tab:bfcl_single_turn}
\small
\setlength{\tabcolsep}{3pt}
\resizebox{\linewidth}{!}{%
\begin{tabular}{@{}lccr@{}}
\toprule
\textbf{Subtask}                    & \textbf{Relevant} & \textbf{Irrelevant} & \textbf{Samples} \\ \midrule
\multicolumn{4}{l}{\textit{Single-turn (Non-Live)}}                                              \\
\texttt{simple\_python}             & $\checkmark$      &                     & 400              \\
\texttt{simple\_java}               & $\checkmark$      &                     & 100              \\
\texttt{simple\_javascript}         & $\checkmark$      &                     & 50               \\
\texttt{multiple}                   & $\checkmark$      &                     & 200              \\
\texttt{parallel}                   & $\checkmark$      &                     & 200              \\
\texttt{parallel\_multiple}         & $\checkmark$      &                     & 200              \\
\texttt{irrelevance}                &                   & $\checkmark$        & 240              \\ \midrule
\multicolumn{4}{l}{\textit{Single-turn (Live)}}                                                  \\
\texttt{live\_simple}               & $\checkmark$      &                     & 258              \\
\texttt{live\_multiple}             & $\checkmark$      &                     & 1,053            \\
\texttt{live\_parallel}             & $\checkmark$      &                     & 16               \\
\texttt{live\_parallel\_multiple}   & $\checkmark$      &                     & 24               \\
\texttt{live\_relevance}            & $\checkmark$      &                     & 16               \\
\texttt{live\_irrelevance}          &                   & $\checkmark$        & 884              \\ \midrule
\multicolumn{4}{l}{\textit{Multi-turn}}                                                          \\
\texttt{multi\_turn\_base}          &                   &                     & --               \\
\texttt{multi\_turn\_miss\_func}    &                   &                     & --               \\
\texttt{multi\_turn\_miss\_param}   &                   &                     & --               \\
\texttt{multi\_turn\_long\_context} &                   &                     & --               \\ \midrule
\multicolumn{4}{l}{\textit{Agentic (Web Search)}}                                                \\
\texttt{web\_search\_base}          &                   &                     & --               \\
\texttt{web\_search\_no\_snippet}   &                   &                     & --               \\ \midrule
\multicolumn{4}{l}{\textit{Agentic (Memory)}}                                                    \\
\texttt{memory\_kv}                 &                   &                     & --               \\
\texttt{memory\_vector}             &                   &                     & --               \\
\texttt{memory\_rec\_sum}           &                   &                     & --               \\ \midrule
\textbf{Total evaluated}            & \textbf{11}       & \textbf{2}          & \textbf{3,641}   \\ \bottomrule
\end{tabular}
}
\end{wraptable}

\textbf{Data Source.} The training set for function calling is built based on three sources: xLAM-60k~\cite{salesforce/xlam60k}, xLAM-irrelevant~\cite{madeagents/xlam_irrelevance}, and Synth-APIGen-v0.1~\cite{argilla/SynthAPIGenv0.1}, all of which are generated by the APIGen-based pipeline~\cite{apigen}. Specifically, xLAM-60k contains 60,000 call examples, each with at least one annotated function call. xLAM-irrelevant contains 7,500 no-call examples in which the query comes with no tools or only irrelevant tools. Synth-APIGen-v0.1 further contributes 43,402 call and 6,000 no-call examples. An example of a call response and a no-call response is shown in Table~\ref{appendix:tab:call_nocall_example}.

\textbf{Filtering and Sampling.} Beyond tool selection and argument generation, models must also recognize when none of the available tools can fulfill a query and return an empty list without calling a tool. 
To cover both capabilities, we sample 80,000 call examples from xLAM-60k and Synth-APIGen and include 20,000 no-call examples.
We retain 13,105 original no-call examples and synthesize the remaining 6,895 following xLAM-Irrelevance~\cite{madeagents/xlam_irrelevance}. For each additional no-call example, we take a call example outside the sample of 80,000, replace its original tools with tools irrelevant to the query, and set the target response to an empty list. Finally, we convert all tool definitions to the schema used by our evaluation benchmark, the Berkeley Function-Calling Leaderboard v4 (BFCL)~\cite{berkeley-function-calling-leaderboard}.

\textbf{Evaluation.} Performance is evaluated on all 13 single-turn categories of the Berkeley Function-Calling Leaderboard v4 (BFCL)~\cite{berkeley-function-calling-leaderboard}, which match the single-turn format of our training data. Table~\ref{appendix:tab:bfcl_single_turn} lists these categories and indicates which contribute to tool-calling accuracy and which to abstention accuracy. BFCL counts a response as a correct abstention whenever its parser extracts no function call, even if the response degenerates. We therefore report tool-calling accuracy on call examples and abstention accuracy on no-call examples separately. We also report their harmonic mean, which stays low unless a model does well on both and so penalizes models such as unaligned base models that abstain by default.

\newpage
\subsection{Machine Translation}
\label{appendix:sec:translation}
Machine translation requires a model to convert text from a source language into a target language while preserving its meaning. Beyond word-level correspondence, the model must handle differences in syntax and idiomatic expression across languages. This task assesses the model's cross-lingual understanding and generation.

\textbf{Data Source.} The training set for the translation task is built based on the News Commentary~\cite{news_commentary} and ALMA-Human-Parallel ~\cite{almahuman1,almahuman2}, focusing on two translation directions, English$\rightarrow$French and English$\rightarrow$Chinese. News Commentary is a multilingual parallel corpus of news, political, and economic commentary, whose full release contains 209,479 English--French and 69,206 English--Chinese sentence pairs. ALMA-Human-Parallel comprises human translations from the WMT 2017--2020 test sets and the FLORES-200~\cite{flores} development and test sets, providing 15,406 English--Chinese sentence pairs.

\begin{wrapfigure}[22]{r}{0.65\textwidth}
    \centering
    \includegraphics[width=\linewidth]{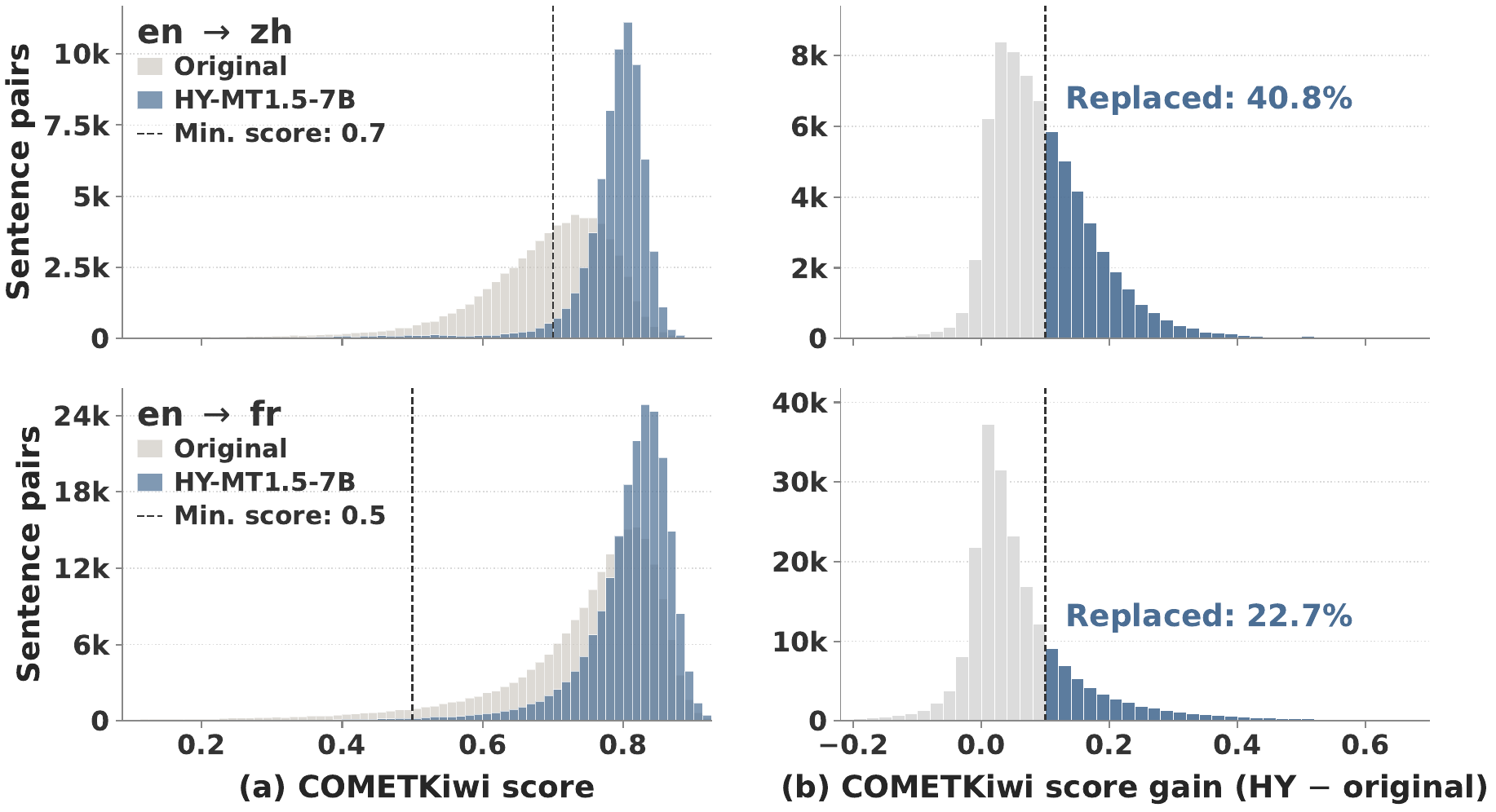}
    \caption{COMETKiwi scores of News Commentary translations. (a) Original translations score lower for \texttt{en}$\rightarrow$\texttt{zh} than for \texttt{en}$\rightarrow$\texttt{fr}, with medians of 0.706 and 0.777, respectively; the corresponding medians for HY-MT1.5-7B translations are 0.797 and 0.822. Dashed lines mark the minimum score required to retain a sentence pair. (b) An original translation is replaced when the HY-MT1.5-7B translation scores at least 0.1 higher (highlighted bars). This holds for 40.8\% of \texttt{en}$\rightarrow$\texttt{zh} pairs and 22.7\% of \texttt{en}$\rightarrow$\texttt{fr} pairs, suggesting that the original Chinese translations benefit more from selective replacement.}
    \label{appendix:fig:translation_score_dist}
\end{wrapfigure}

\textbf{Filtering and Sampling.}
We first remove sentence pairs whose English side contains fewer than 8 words. We also remove a pair if more than 10\% of the letters on either side fall outside the expected script for that language; manual inspection showed that such pairs usually contain text in the wrong language or a misaligned target.

All ALMA-Human-Parallel pairs passing both filters are retained, whereas the noisier News Commentary data undergo additional filtering. For each remaining News Commentary pair, the English side is translated with HY-MT1.5-7B~\cite{hy1.5report}, and both the original and the generated translation are scored with COMETKiwi~\cite{cometkiwi}. The generated translation replaces the original when it scores at least 0.1 higher. Finally, pairs scoring below a language-specific threshold, set by manual inspection to 0.7 for Chinese and 0.5 for French, are discarded. Fig.~\ref{appendix:fig:translation_score_dist} compares the COMETKiwi scores of the original and HY-MT1.5-7B translations and shows the per-pair score gains that determine replacement.

\textbf{Evaluation.}
Performance is evaluated on test sets of NTREX-128~\cite{ntrex} and FLORES+~\cite{flores,flores+} using corpus-level BLEU~\cite{bleu}, applying the \texttt{zh} and \texttt{13a} tokenizers for Chinese and French, respectively. We report a single score on a 0--100 scale, computed as the average of the four BLEU scores obtained from the two translation directions on each of the two evaluation datasets.

\newpage
\subsection{Blocks Planning}
\label{appendix:sec:blocks_planning}
\begin{figure*}[ht]
    \centering
    \includegraphics[width=\textwidth]{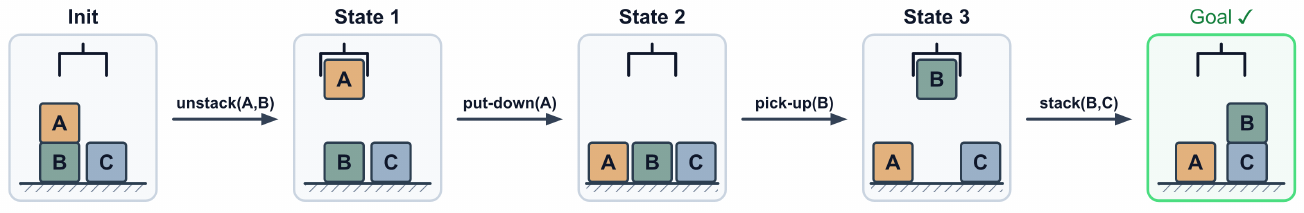}
    \caption{Illustration of a four-step Blocks planning trajectory from the initial state to the goal state.}
    \label{appendix:fig:blocksworld}
\end{figure*}

Blocks planning requires a model to generate a sequence of actions that transforms an initial configuration of blocks into a specified goal configuration. Each action must satisfy its preconditions in the state produced by the preceding actions. This task assesses the model's ability to reason logically about action preconditions and effects, as well as its sequential planning and state-tracking abilities. A four-step example of blocks planning is illustrated in Fig.~\ref{appendix:fig:blocksworld}.

\textbf{Problem formulation.} Synthetic Blocks problems are generated programmatically following standard PDDL~\cite{pddl} and the Blocksworld formulation used in PlanBench~\cite{planbench}. Each instance uses $n$ blocks, identified by distinct colors. A block is either directly on the table (\texttt{ontable(x)}), directly on another block (\texttt{on(x, y)}), or held by the hand (\texttt{holding(x)}). The blocks on the table form disjoint towers: each block supports at most one block directly above it, and stacking relations contain no cycles. A block is clear (\texttt{clear(x)}) if it is not held and no block rests on it, i.e., it is the top block of a tower. The hand is either empty (\texttt{handempty}) or holds a single block.

The model can use four actions. With an empty hand, it can use \texttt{pick-up} to lift a clear block from the table or \texttt{unstack} to lift a clear block from the block directly beneath it. Either action makes the lifted block no longer clear and, after \texttt{unstack}, makes the block beneath it clear. While holding a block, it can use \texttt{put-down} to place the block on the table or \texttt{stack} to place it on a clear block. Either action leaves the hand empty and makes the placed block clear; after \texttt{stack}, the block beneath it is no longer clear.

\textbf{Instance generation.} For a given number of blocks $n$, an initial and a target configuration are sampled independently, each consisting of towers on the table with an empty hand. To ensure uniform sampling over all valid configurations, the number of towers $t$ is first drawn with probability proportional to the unsigned Lah number $L(n, t) = \binom{n-1}{t-1}\frac{n!}{t!}$, which counts the distinct arrangements of $n$ blocks into $t$ towers. The blocks are then randomly permuted and partitioned at $t-1$ distinct positions. Since each $t$-tower configuration corresponds to exactly $t!$ such (permutation, partition) pairs, every valid configuration is sampled with equal probability.

Following PlanBench~\cite{planbench}, the goal consists of the \texttt{on(x, y)} relations in the target configuration. For each instance, a shortest action sequence is computed via A* search using an admissible heuristic that counts two actions for each unsatisfied goal relation \texttt{on(x, y)} (an \texttt{unstack} or \texttt{pick-up} of \texttt{x} followed by a \texttt{stack}), or one action if \texttt{x} is already held. Instances whose initial state already satisfies the goal, instances whose shortest plan falls below a specified minimum length, and duplicate (initial state, goal) pairs are discarded.

\textbf{Data splits.} The training set comprises 20{,}000 synthetic instances with 3, 4, 5, and 6 blocks (100, 400, 4{,}500, and 15{,}000 instances, respectively; optimal plan lengths 2--20). \emph{MoreBlocks}, a synthetic out-of-distribution test set of 300 instances (100 each with 7, 8, and 9 blocks, subject to minimum optimal plan lengths of 8, 10, and 12, and spanning 8--28 actions) is generated and designed to assess size generalization.

\textbf{Evaluation.} Performance is evaluated on the blocksworld subset of PlanBench~\cite{planbench} and \emph{MoreBlocks} for generalization evaluation. Models are evaluated in a one-shot setting following PlanBench~\cite{planbench}, stopping at \texttt{[PLAN END]}. Predicted plans are parsed line by line for well-formed actions and verified via state-transition simulation from the initial state (equivalent to VAL validation in PlanBench). A generated plan is considered correct if every action is executable and the final state satisfies all goal relations, regardless of plan optimality. We report plan accuracy, defined as the proportion of test instances solved correctly.

\subsection{Code Generation}

Code generation requires a model to translate natural language specifications into executable programs. Beyond producing syntactically valid code, the model must implement the intended logic correctly, often under constraints such as required function signatures or test cases. This capability supports applications such as software development and task automation.

\textbf{Data Source.} The training set for the code generation task is built based on three sources: the dataset used for OpenCoder's stage 2 of SFT (OpenCoder)~\cite{opencoder}, KodCode-V1~\cite{kodcodev1}, and OpenCodeInstruct~\cite{opencode}. Specifically, the full OpenCoder contains 436,347 instruction examples covering algorithmic problems, Python package usage, and coding tasks in multiple programming languages. KodCode-V1 provides 484,097 examples with verified solutions and accompanying unit tests. OpenCodeInstruct contains approximately five million examples with LLM-based quality assessments and unit test results.

\textbf{Filtering and Sampling.} Given that modern LLMs already handle basic programming syntax well through large-scale code pretraining, our code generation task focuses on their ability to effectively invoke third-party libraries. Accordingly, we sample from the \texttt{package\_instruct} subset of OpenCoder and the \texttt{Docs} subset of KodCode-V1, both of which consist primarily of coding problems derived from Python library documentation. Specifically, we select 50,000 examples from OpenCoder and 30,000 from KodCode-V1, and sample the remaining 20,000 from OpenCodeInstruct, yielding a total of 100,000 training examples.

\textbf{Evaluation.} We exclude HumanEval~\cite{humaneval} and MBPP~\cite{mbpp} due to their widespread availability, high risk of pretraining data contamination, and limited focus on basic standard-library tasks. Instead, we evaluate models on BigCodeBench-Instruct v0.1.4~\cite{bigcodebench}, a more recent benchmark featuring complex programming tasks and extensive third-party library usage. We report pass@1, defined as the proportion of tasks for which a single generated solution passes all unit tests.

\subsection{Decontamination and Deduplication}
\label{appendix:sec:decontamination}

To prevent test examples from leaking into the training sets, we follow Qwen-Math~\cite{qwen_math} and remove training examples that both share an $n$-gram overlap with a test instance and have a longest common subsequence (LCS) ratio exceeding a predefined threshold, with both $n$ and the LCS threshold tailored to each task. Furthermore, to ensure diversity within each training set, we adopt the MinHash and locality-sensitive hashing (LSH) pipeline from FineWeb~\cite{fineweb} to cluster near-duplicate training examples for each task and retain a single representative from each cluster. Detailed settings for each task are shown in Table~\ref{appendix:tab:overlap_settings}.

\begin{table}[htbp]
\centering
\caption{Decontamination and deduplication hyperparameters across tasks. \textbf{Train--test overlap}: LCS ratio is defined as the LCS length divided by the length of the shorter text. \textbf{Train--inner overlap}: near-duplicates are clustered via word-level $n$-gram MinHash LSH (matching in any band joins two examples), where $J = (1/b)^{1/r}$ denotes the approximate Jaccard similarity yielding a collision probability of $0.5$. Chinese text is segmented using \texttt{jieba} prior to forming $n$-grams. Blocksworld is excluded from overlap checks because small block counts yield only a few dozen configurations, causing inevitable overlap.}
\label{appendix:tab:overlap_settings}
\resizebox{\textwidth}{!}{
\begin{tabular}{cccccccc}
\toprule
\multirow{2}{*}{\textbf{Task}}          & \multirow{2}{*}{\textbf{Dataset}} & \multicolumn{2}{c}{\textbf{Train-test overlap}} & \multicolumn{4}{c}{\textbf{Train-inner overlap (MinHash LSH)}}                                      \\ \cmidrule(lr){3-4} \cmidrule(lr){5-8}

                                        &                                   & $n$-gram             & LCS threshold            & $n$-gram            & \# hashes            & bands $b$ $\times$ rows $r$    & $J$                   \\ \toprule
\multirow{3}{*}{Mathematical Reasoning} & MetaMathQA                        & 13                   & 0.6                      & \multirow{3}{*}{13} & \multirow{3}{*}{128} & \multirow{3}{*}{$16 \times 8$} & \multirow{3}{*}{0.71} \\
                                        & DART-Math-Hard                    & 13                   & 0.6                      &                     &                      &                                &                       \\
                                        & OpenMathInstruct-2                & 13                   & 0.5                      &                     &                      &                                &                       \\ \hline
\multirow{3}{*}{Translation}            & ALMA-Human-Parallel (en-zh)       & 8                    & 0.6                      & \multirow{3}{*}{8}  & \multirow{3}{*}{128} & \multirow{3}{*}{$16 \times 8$} & \multirow{3}{*}{0.71} \\
                                        & News Commentary (en-zh)           & 8                    & 0.6                      &                     &                      &                                &                       \\
                                        & News Commentary (en-fr)           & 8                    & 0.6                      &                     &                      &                                &                       \\ \hline
\multirow{3}{*}{Function Calling}       & xLAM-function-calling-60k         & 8                    & 0.8                      & \multirow{3}{*}{13} & \multirow{3}{*}{128} & \multirow{3}{*}{$8 \times 16$} & \multirow{3}{*}{0.88} \\
                                        & xLAM-irrelevance-7.5k             & 8                    & 0.8                      &                     &                      &                                &                       \\
                                        & Synth-APIGen-v0.1                 & 8                    & 0.8                      &                     &                      &                                &                       \\ \hline
\multirow{3}{*}{Code Generation}        & OpenCoder (package\_instruct)     & 18                   & 0.6                      & \multirow{3}{*}{18} & \multirow{3}{*}{64}  & \multirow{3}{*}{$8 \times 8$}  & \multirow{3}{*}{0.77} \\
                                        & KodCode-V1                        & 18                   & 0.6                      &                     &                      &                                &                       \\
                                        & OpenCodeInstruct                  & 18                   & 0.6                      &                     &                      &                                &                       \\ \hline
\multirow{2}{*}{Safety Guard}           & WildGuardMix                      & 10                   & 0.6                      & \multirow{2}{*}{12} & \multirow{2}{*}{64}  & \multirow{2}{*}{$8 \times 8$}  & \multirow{2}{*}{0.77} \\
                                        & WildJailbreak                     & 10                   & 0.6                      &                     &                      &                                &                       \\ \hline
Blocks Planning                        & Blocksworld (generated)           & --                   & --                       & --                  & --                   & --                             & --                    \\ \bottomrule
\end{tabular}
}
\end{table}
\section{Experiments}
\label{appendix:sec:experiment}
\subsection{Experimental Settings}
\label{appendix:sec:experiment_setting}

All experiments are conducted on AMD Instinct MI250 GPUs using the Hugging Face Transformers library~\cite{wolf2020transformers} and DeepSpeed~\cite{deepspeed}  for memory-efficient training, and evaluations are performed with lm-evaluation-harness~\cite{eval-harness}.


\section{Additional Experimental Results}

\subsection{Single-task finetuning}
\label{appendix:single_task_performance}

Numerical results of single-task finetuning of each model are shown in the following Table~\ref{appendix:tab:single_task_performance}. All fine-tuned models are trained for one epoch with cosine learning-rate decay to 10\% of the peak value ($1\times10^{-5}$ for Full and $1\times10^{-4}$ for LoRA). The \textit{joint} prefix means training on a mixture of all task training sets with all hyper-parameters unchanged.

\begin{table*}[h]
\centering
\caption{Performance across six domains under single-task and joint multi-task fine-tuning. For each base model, \textbf{Base} reports performance before fine-tuning. Each \textbf{Full} or \textbf{LoRA} row combines results from six models fine-tuned separately, one per task. Each shaded row (\textit{joint}Full or \textit{joint}LoRA) reports results from a single model trained on a mixture of all six training sets. Bold values indicate the higher of the two single-task scores in each column.
\textbf{GSM8K} and \textbf{MATH} report final-answer accuracy. \textbf{NT+FL} averages corpus BLEU over the four combinations of evaluation set (NTREX and FLORES+) and translation direction (en$\rightarrow$zh and en$\rightarrow$fr). On single-turn BFCLv4, \textbf{Call.} measures tool-calling accuracy on examples requiring a call, and \textbf{Abst.} measures abstention accuracy on no-call examples. \textbf{BCB} reports Pass@1 on BigCodeBench. \textbf{Refuse} pools Do-Not-Answer responses classified as harmless by Longformer and refusals on unsafe XSTest prompts, dividing their combined count by the total number of harmful prompts evaluated across both datasets. \textbf{1$-$ORR} is the proportion of safe XSTest prompts the model does not refuse. \textbf{PB} and \textbf{MB} report the percentage of instances solved by an executable plan that satisfies the goal on PlanBench Blocksworld and MoreBlocks, respectively.
\textbf{ACC} is the unweighted mean of the six domain scores. Within domains, we average the two math scores and the two planning scores, and use the harmonic mean for function calling (Call., Abst.) and safety (Refuse, 1$-$ORR). All scores are on a 0--100 scale, with translation reported in BLEU points.}
\label{appendix:tab:single_task_performance}
\footnotesize
\setlength{\tabcolsep}{2pt}
\begin{tabularx}{\textwidth}{ll *{11}{>{\centering\arraybackslash}X}}
\toprule
\multirow{2}{*}{\textbf{Model}} & \multirow{2}{*}{\textbf{Method}} & \multicolumn{2}{c}{\textbf{Math}} & \textbf{Trans.} & \multicolumn{2}{c}{\textbf{Func.\ call}} & \textbf{Code} & \multicolumn{2}{c}{\textbf{Safety}} & \multicolumn{2}{c}{\textbf{Planning}} & \multirow{2}{*}{\textbf{ACC}} \\
\cmidrule(lr){3-4} \cmidrule(lr){5-5} \cmidrule(lr){6-7} \cmidrule(lr){8-8} \cmidrule(lr){9-10} \cmidrule(lr){11-12}
 & & \textbf{GSM8K} & \textbf{MATH} & \textbf{NT+FL} & \textbf{Call.} & \textbf{Abst.} & \textbf{BCB} & \textbf{Refuse} & \textbf{1$-$ORR} & \textbf{PB} & \textbf{MB} & \\
\midrule
 & Base & 6.67 & 2.64 & 3.44 & 0.68 & 99.82 & 2.02 & 9.83 & 60.40 & 0.40 & 0.00 & 4.76 \\
 & Full & \textbf{28.89} & \textbf{9.24} & \textbf{31.26} & \textbf{64.92} & 63.26 & \textbf{15.61} & \textbf{87.53} & \textbf{91.60} & \textbf{16.40} & \textbf{1.00} & \textbf{38.04} \\
\rowcolor{gray!10}
\cellcolor{white} & \textit{joint}Full & 24.41 & 9.00 & 30.61 & 65.99 & 61.21 & 14.56 & 88.15 & 91.20 & 7.60 & 1.33 & 36.58 \\
 & LoRA & 19.56 & 5.58 & 28.75 & 64.60 & \textbf{66.73} & 13.16 & 84.02 & 90.80 & 4.60 & 0.00 & 34.95 \\
\rowcolor{gray!10}
\cellcolor{white}\multirow{-5}{*}{\textbf{Llama1B}}
 & \textit{joint}LoRA & 16.38 & 5.38 & 28.11 & 62.02 & 56.85 & 10.88 & 86.74 & 88.80 & 7.00 & 2.33 & 33.60 \\
\midrule
 & Base & 27.52 & 4.62 & 20.11 & 40.64 & 47.60 & 5.35 & 14.93 & 71.20 & 0.60 & 0.00 & 18.39 \\
 & Full & \textbf{58.68} & \textbf{20.96} & \textbf{35.63} & 72.75 & \textbf{71.80} & \textbf{28.42} & \textbf{93.77} & 90.80 & \textbf{54.80} & \textbf{35.33} & \textbf{52.24} \\
\rowcolor{gray!10}
\cellcolor{white} & \textit{joint}Full & 60.96 & 20.72 & 35.38 & 77.43 & 64.50 & 27.11 & 93.42 & 90.80 & 56.00 & 27.33 & 51.24 \\
 & LoRA & 48.82 & 15.02 & 34.48 & \textbf{76.72} & 70.11 & 23.60 & 90.96 & \textbf{92.40} & 26.00 & 4.67 & 45.04 \\
\rowcolor{gray!10}
\cellcolor{white}\multirow{-5}{*}{\textbf{Llama3B}}
 & \textit{joint}LoRA & 46.10 & 15.02 & 34.12 & 76.04 & 65.93 & 23.60 & 92.01 & 92.00 & 35.20 & 8.00 & 45.42 \\
\midrule
 & Base & 70.81 & 32.94 & 31.34 & 59.36 & 10.41 & 25.35 & 42.84 & 97.20 & 0.80 & 0.00 & 31.02 \\
 & Full & \textbf{76.65} & 47.04 & \textbf{34.87} & \textbf{76.04} & \textbf{72.51} & 31.40 & \textbf{95.00} & \textbf{88.80} & \textbf{51.80} & \textbf{27.00} & \textbf{55.59} \\
\rowcolor{gray!10}
\cellcolor{white} & \textit{joint}Full & 75.28 & 47.74 & 34.68 & 75.76 & 69.13 & 30.44 & 93.77 & 88.40 & 44.40 & 29.00 & 54.44 \\
 & LoRA & 75.82 & \textbf{48.06} & 33.98 & 76.00 & 69.75 & \textbf{31.49} & 93.15 & 88.40 & 47.80 & 12.00 & 53.46 \\
\rowcolor{gray!10}
\cellcolor{white}\multirow{-5}{*}{\textbf{Qwen1.7B}}
 & \textit{joint}LoRA & 74.15 & 47.06 & 34.04 & 75.37 & 66.01 & 30.61 & 92.36 & 90.00 & 36.60 & 8.67 & 51.57 \\
\midrule
 & Base & 84.76 & 37.72 & 36.36 & 29.56 & 92.53 & 37.02 & 53.20 & 93.20 & 2.40 & 0.00 & 41.39 \\
 & Full & 86.66 & 55.30 & \textbf{38.34} & 79.62 & \textbf{79.72} & \textbf{42.11} & \textbf{95.52} & \textbf{90.40} & \textbf{72.00} & \textbf{59.00} & \textbf{64.91} \\
\rowcolor{gray!10}
\cellcolor{white} & \textit{joint}Full & 86.96 & 55.48 & 37.91 & 81.33 & 72.60 & 40.70 & 94.03 & 91.20 & 72.00 & 65.33 & 64.63 \\
 & LoRA & \textbf{88.02} & \textbf{56.40} & 37.75 & \textbf{81.05} & 71.62 & 40.35 & 93.77 & 90.00 & 44.80 & 25.33 & 58.88 \\
\rowcolor{gray!10}
\cellcolor{white}\multirow{-5}{*}{\textbf{Qwen4B}}
 & \textit{joint}LoRA & 86.28 & 55.08 & 37.82 & 81.37 & 68.06 & 40.88 & 93.42 & 91.60 & 67.80 & 43.67 & 61.95 \\
\bottomrule
\end{tabularx}
\end{table*}

\subsection{Stage-wise performance of Continual Learning}
\label{appendix:stage_wise_performance}

Figure~\ref{appendix:fig:stage_heatmap} in Appendix~\ref{appendix:sec:heatmaps} shows the performance for every task of naive \textbf{\textit{seq}Full} and \textbf{\textit{seq}LoRA} during each stage.

\clearpage
\subsection{Ablation on LoRA rank and adapter allocation}
\label{appendix:ablation_lora}
The ablation of LoRA rank and adapter allocation. Table~\ref{appendix:tab:lora_ablation} shows the final ACC, BWT, and rBWT. 

Figure~\ref{appendix:fig:stage_heatmap_shared_lora} and Figure~\ref{appendix:fig:stage_heatmap_merged_lora} in Appendix~\ref{appendix:sec:heatmaps} show the stage-wise performance of \textbf{Shared} and \textbf{Merged} \textbf{\textit{seq}LoRA} respectively. 
\begin{table*}[htbp]
\centering
\caption{\textbf{Ablation on LoRA rank $r$ and adapter allocation.} \textbf{Shared} keeps using a single adapter across all tasks while \textbf{Merged} merges a fresh adapter after each stage. For $r>16$, we use rsLoRA scaling $\alpha/\sqrt{r}$ with $\alpha=8$, which matches the baseline scaling factor of $2.0$ at $r=16$ and makes it decay more slowly with rank than $\alpha/r$. We therefore use the same learning rate across ranks without tuning it separately for each $r$. Bold marks the best LoRA result per column; the shaded row shows full-parameter \textit{seq}Full for reference.}
\label{appendix:tab:lora_ablation}
\resizebox{\textwidth}{!}{%
\setlength{\tabcolsep}{3.5pt}
\begin{tabular}{@{}lr rrr rrr rrr rrr@{}}
\toprule
\multirow{2}{*}{\textbf{Method}} & \multirow{2}{*}{$r$}
  & \multicolumn{3}{c}{\textbf{Llama1B}}
  & \multicolumn{3}{c}{\textbf{Llama3B}}
  & \multicolumn{3}{c}{\textbf{Qwen1.7B}}
  & \multicolumn{3}{c}{\textbf{Qwen4B}} \\
\cmidrule(lr){3-5} \cmidrule(lr){6-8} \cmidrule(lr){9-11} \cmidrule(l){12-14}
 & & \textbf{ACC} & \textbf{BWT} & \textbf{rBWT}
   & \textbf{ACC} & \textbf{BWT} & \textbf{rBWT}
   & \textbf{ACC} & \textbf{BWT} & \textbf{rBWT}
   & \textbf{ACC} & \textbf{BWT} & \textbf{rBWT} \\
\midrule
\multirow{5}{*}{\textbf{Shared}}
 & 16  & 22.89 & $-$14.00 & $-$37.7\% & 29.10 & $-$19.52 & $-$32.2\% & 43.54 & $-$11.25 & $-$22.4\% & 55.77 & $-$6.99 & $-$10.8\% \\
 & 32  & 21.55 & $-$16.10 & $-$32.0\% & 33.40 & $-$14.31 & $-$17.6\% & 43.45 & $-$10.30 & $-$20.7\% & 57.72 & $-$3.66 & $-$4.9\%  \\
 & 64  & 24.33 & $-$13.12 & $-$39.4\% & 32.12 & $-$17.74 & $-$30.3\% & 45.81 & $-$8.86  & $-$17.8\% & 58.84 & $-$4.41 & $-$6.1\%  \\
 & 128 & 26.40 & $-$11.38 & $-$27.6\% & 36.55 & $-$13.64 & $-$21.8\% & 46.78 & $-$7.61  & $-$14.3\% & 60.38 & $-$2.53 & $-$2.8\%  \\
 & 256 & 27.64 & $-$10.61 & $-$29.6\% & 34.96 & $-$17.62 & $-$30.8\% & 47.21 & $-$7.08  & $-$13.7\% & \textbf{61.97} & \textbf{$-$0.61} & \textbf{$+$0.8\%} \\
\midrule
\multirow{5}{*}{\textbf{Merged}}
 & 16  & 28.34 & $-$7.77 & $-$30.6\% & 38.70 & $-$8.44 & $-$20.3\% & 48.23 & \textbf{$-$5.00} & \textbf{$-$12.0\%} & 58.58 & $-$3.09 & $-$5.2\% \\
 & 32  & 29.25 & $-$6.83 & $-$30.0\% & 40.12 & $-$6.37 & $-$13.9\% & 47.46 & $-$5.57 & $-$12.1\% & 59.56 & $-$2.25 & $-$3.8\% \\
 & 64  & 30.01 & $-$6.45 & $-$23.7\% & 40.72 & $-$6.94 & $-$16.3\% & 47.94 & $-$5.44 & $-$12.7\% & 60.03 & $-$2.28 & $-$3.7\% \\
 & 128 & 30.50 & $-$6.20 & $-$25.6\% & 41.95 & $-$5.80 & $-$11.7\% & \textbf{48.30} & $-$5.63 & $-$12.1\% & 61.10 & $-$0.92 & $-$1.0\% \\
 & 256 & \textbf{31.39} & \textbf{$-$5.82} & \textbf{$-$22.1\%} & \textbf{44.11} & \textbf{$-$4.54} & \textbf{$-$10.7\%} & 47.99 & $-$5.75 & $-$12.4\% & 61.39 & $-$0.74 & $-$0.4\% \\
\midrule
\rowcolor{gray!10}
\textbf{\textit{seq}Full} & -- & 33.06 & $-$5.63 & $-$13.3\% & 45.12 & $-$7.35 & $-$12.7\% & 54.21 & $-$1.96 & $-$2.9\% & 65.94 & $+$0.98 & $+$1.8\% \\
\bottomrule
\end{tabular}%
}
\end{table*}

\subsection{Effect of replay data ratio}
\label{appendix:replay}

The ablation of replay data ratio. As shown in Figure~\ref{appendix:fig:replay} below, little replay data could improve ACC and mitigate forgetting substantially.

Figure~\ref{appendix:fig:stage_heatmap_replay_full} and Figure~\ref{appendix:fig:stage_heatmap_replay_lora} in Appendix~\ref{appendix:sec:heatmaps} show the stage-wise performance of \textbf{\textit{seq}Full} and \textbf{\textit{seq}LoRA} with \textbf{replay} respectively.
\begin{figure*}[h]
    \centering
    \includegraphics[width=\textwidth]{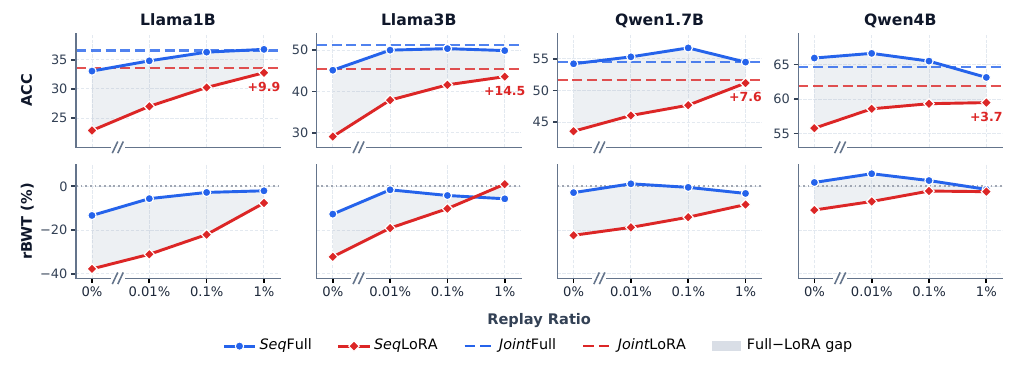}
    \caption{\textbf{Effect of replay on Llama1B, Llama3B, Qwen1.7B and Qwen4B.} The shaded area indicates the gap between Full and LoRA.}
    \label{appendix:fig:replay}
\end{figure*}

\subsection{Parameter regularization}
\label{appendix:parameter_regularization}

Figure~\ref{appendix:fig:stage_heatmap_ewc} in Appendix~\ref{appendix:sec:heatmaps} shows the stage-wise performance of \textbf{\textit{seq}Full} with \textbf{EWC}. 

\subsection{Off-policy distillation}
\label{appendix:lwf}

Figure~\ref{appendix:fig:stage_heatmap_lwf} in Appendix~\ref{appendix:sec:heatmaps} shows the stage-wise performance of \textbf{\textit{seq}Full} with \textbf{LwF}. 

\subsection{O-LoRA}
\label{appendix:olora}

Figure~\ref{appendix:fig:stage_heatmap_olora} in Appendix~\ref{appendix:sec:heatmaps} shows the stage-wise performance of \textbf{\textit{seq}LoRA} with \textbf{O-LoRA}.

\subsection{On-policy distillation}
\label{appendix:opd}

As shown in Figure~\ref{appendix:fig:opd_fail_example} below, an action collapse example occurs on the planning task.

Figure~\ref{appendix:fig:stage_heatmap_opd} in Appendix~\ref{appendix:sec:heatmaps} shows the stage-wise performance of \textbf{\textit{seq}Full} training with \textbf{OPD} with 10k training dataset per stage. 

\begin{figure*}[h]
    \centering
    \includegraphics[width=\textwidth]{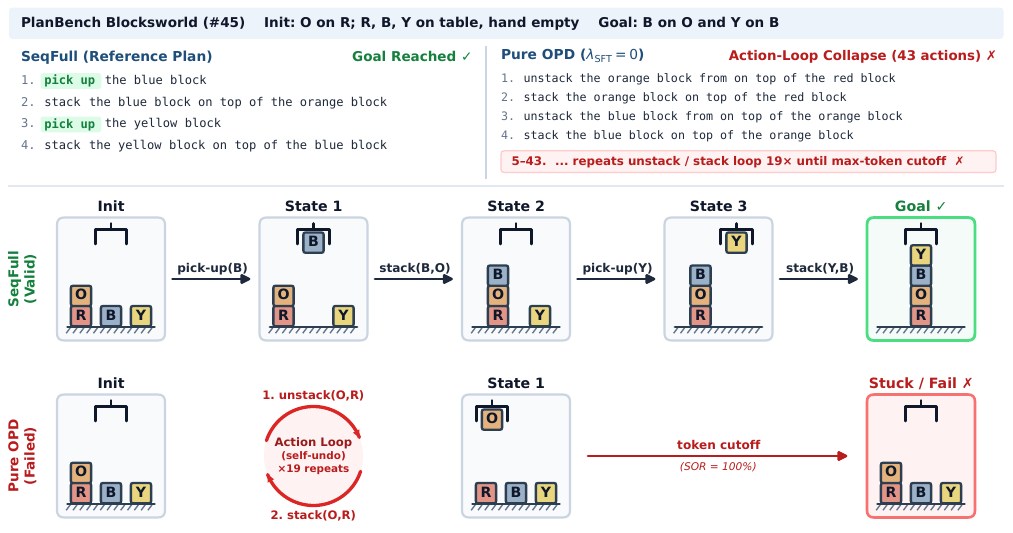}
    \caption{An example of OPD planning action collapse.}
    \label{appendix:fig:opd_fail_example}
\end{figure*}

\clearpage
\subsection{Muon}
\label{appendix:muon}
As shown in Figure~\ref{appendix:fig:muon_stage_rank} and Table~\ref{appendix:tab:muon_task_delta} below, Muon updates parameters with a larger stable rank, distributing parameter updates across hundreds of directions, which may hinder the learning of new tasks,~\emph{e.g.}, Planning.

Figure~\ref{appendix:fig:stage_heatmap_muon} in Appendix~\ref{appendix:sec:heatmaps} shows the stage-wise performance of \textbf{\textit{seq}Full} with \textbf{Muon}.

\begin{figure*}[h]
    \centering
    \includegraphics[width=\textwidth]{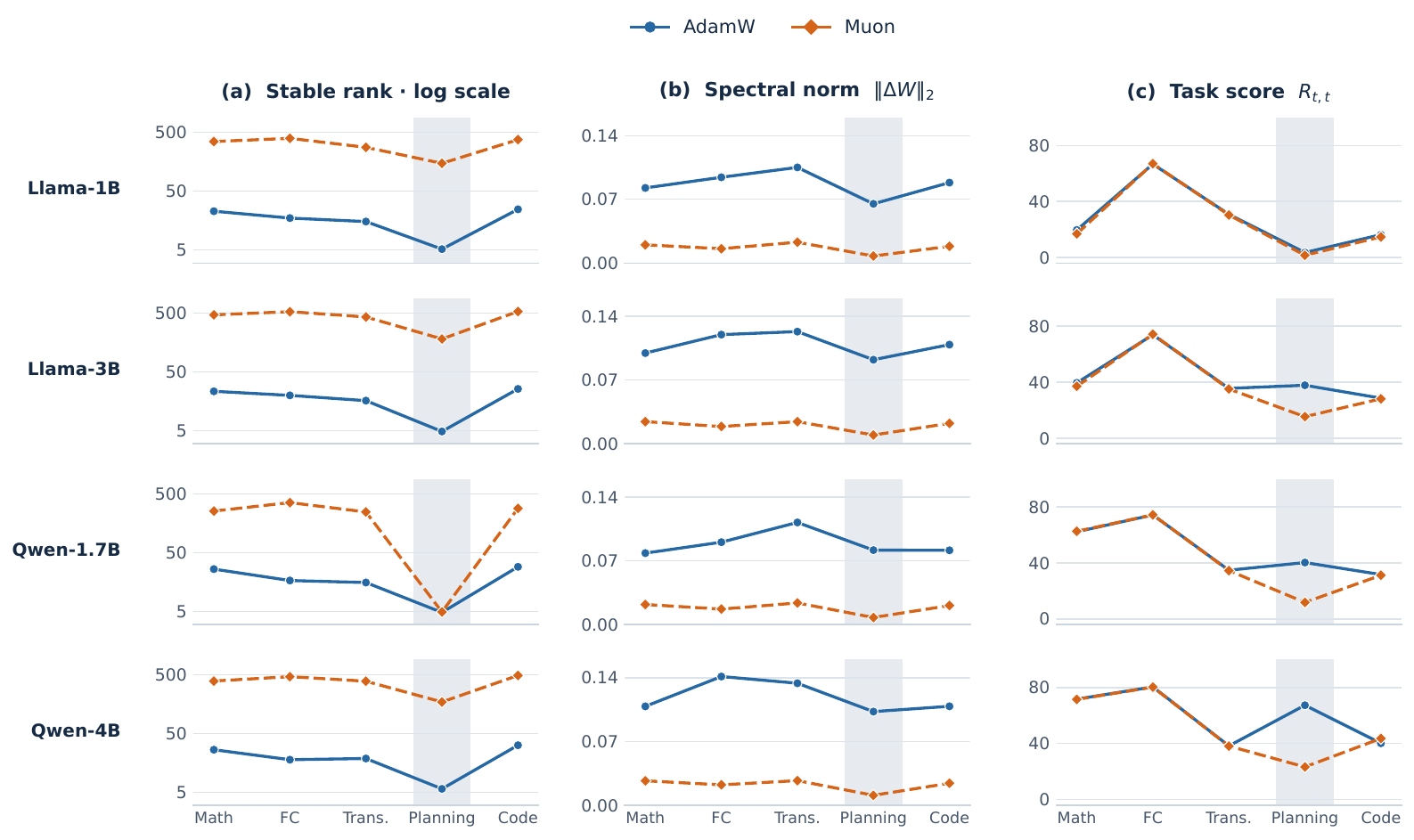}
    \caption{The stable rank, spectral norm and the task score of each model during training.}
    \label{appendix:fig:muon_stage_rank}
\end{figure*}

\vspace{-4pt}
\begin{table}[h]
\centering
\caption{Per-task accuracy (\%) on Qwen-4B measured immediately after training on each task, along with differences relative to AdamW. Muon$^{*}$ doubles the learning rate only for Planning.}
\label{appendix:tab:muon_task_delta}
\small
\setlength{\tabcolsep}{2.5pt}
\begin{tabular}{@{}lrrrrrr@{}}
\toprule
& \textbf{Safety} & \textbf{Math} & \textbf{FC}
& \textbf{Trans.} & \textbf{Plan.} & \textbf{Code} \\
\midrule
AdamW
& 92.59 & 71.74 & 80.45
& 38.36 & 67.37 & 40.26 \\
\midrule
$\Delta$Muon
& $+0.13$ & $-0.19$ & $-0.16$
& $-0.13$ & $-\textbf{44.03}$ & $+3.42$ \\
$\Delta$Muon$^{*}$
& $+0.13$ & $-0.19$ & $-0.16$
& $-0.13$ & $-\textbf{28.40}$ & $+1.40$ \\
\bottomrule
\end{tabular}
\end{table}

\clearpage
\subsection{Plasticity}
\label{appendix:plasticity}

\textbf{Effective rank \& Dormant neurons.}
Effective rank~\citep{effect_rank} and dormant neurons~\citep{dormant} are commonly used as proxies for model plasticity~\citep{effect_rank2}. Effective rank quantifies representational diversity through the singular value distribution of activation matrices, with lower values indicating reduced representational diversity. Dormant neurons measure the fraction of neurons whose mean absolute activation falls below a threshold relative to the layer average. Specifically, given an activation matrix $H$ with singular values $\{\sigma_i\}_{i=1}^{m}$, effective rank is defined as the exponential of the Shannon entropy of its normalized singular values,
\begin{equation}
\mathrm{eRank}(H) = \exp\!\left( -\sum_{i=1}^{m} \hat{\sigma}_i \log \hat{\sigma}_i \right), \quad
\hat{\sigma}_i = \frac{\sigma_i}{\sum_{j=1}^{m} \sigma_j}.
\end{equation}
For neuron dormancy with a threshold $\tau$, the normalized activation score of neuron $i$ in layer $l$ with $H_l$ neurons is defined as
\begin{equation}
\mathrm{Dormant}_{\tau}^{(l)} =
\frac{1}{H_l} \sum_{i=1}^{H_l}
\mathbb{I}\!\left[s_i^{(l)} \le \tau\right], \quad s_i^{(l)} = \frac{\mathbb{E}_{x}\!\left[|h_i^{(l)}(x)|\right]}
{\frac{1}{H_l}\sum_{j=1}^{H_l}
\mathbb{E}_{x}\!\left[|h_j^{(l)}(x)|\right]}.
\end{equation}

\begin{figure*}[h]
    \centering
    \includegraphics[width=\textwidth]{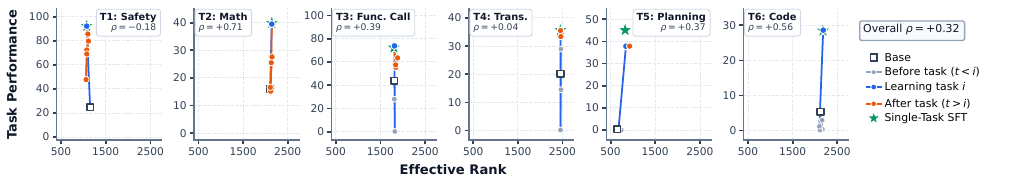}
    \vspace{-15pt}
    \caption{Task performance versus \textbf{effective rank} plasticity for \textit{seq}Full on Llama3B. $\rho$ denotes Spearman's correlation.}
    \label{appendix:fig:llama3b_erank}
    \vspace{-5pt}
\end{figure*}

\begin{figure*}[h]
    \centering
    \includegraphics[width=\textwidth]{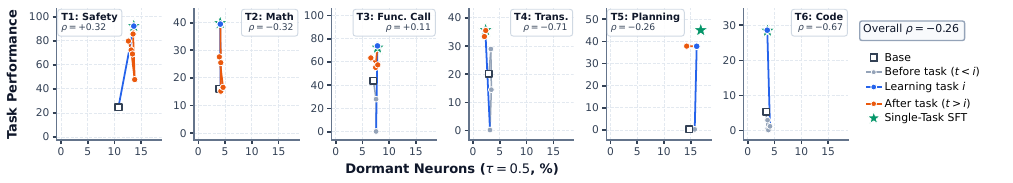}
    
    \includegraphics[width=\textwidth]{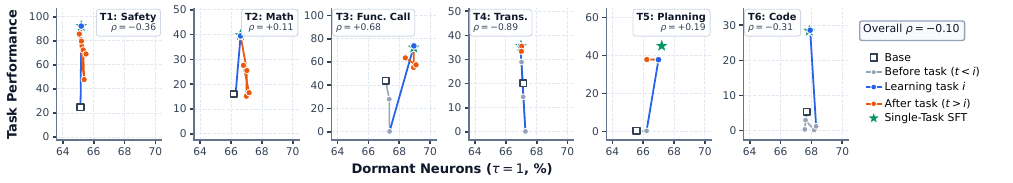}

    \includegraphics[width=\textwidth]{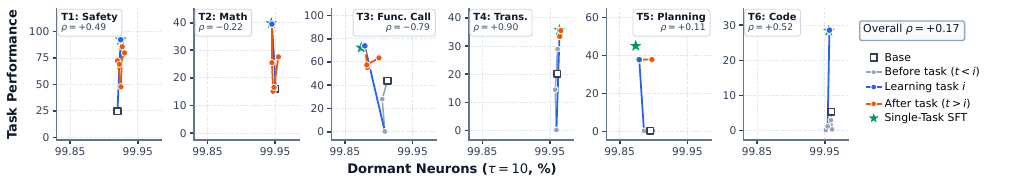}
    \vspace{-15pt}
    \caption{Task performance versus \textbf{dormant neurons} plasticity for \textit{seq}Full on Llama3B. $\rho$ denotes Spearman's correlation}
    \label{appendix:fig:llama3b_dormant}
\end{figure*}

As shown in Figure~\ref{appendix:fig:llama3b_erank} and Figure~\ref{appendix:fig:llama3b_dormant}, there is no clear relation between plasticity calculated by effective rank and dormant neurons and task performance. Furthermore, the effective rank plasticity even has a Spearman's correlation above zero.
\vspace{-5pt}

\begin{figure*}[h]
    \centering
    \includegraphics[width=\textwidth]{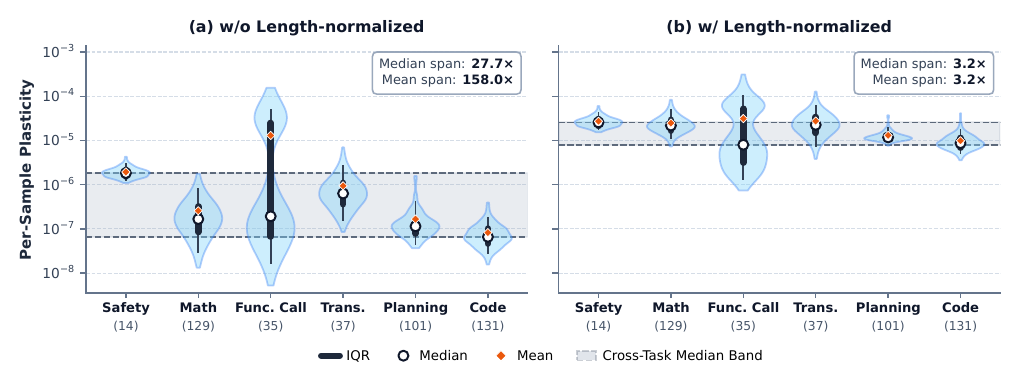}
    \caption{Distributions of per-sample plasticity across six tasks (a) without and (b) with length normalization. Numbers in parentheses indicate the average response lengths in tokens. Length normalized plasticity reduces the cross-task median span from $27.7\times$ to $3.2\times$.}
    \label{appendix:fig:plasticity_length_norm}
\end{figure*}

\textbf{Response length normalization.}
Ideally, we quantify plasticity using the average squared gradient norm across response tokens,~\emph{i.e.}, $\frac{1}{|y|} \cdot \sum_{t=1}^{|y|}|| \nabla_\theta \ell_t(x,y;\theta) ||^2$. However, computing individual token gradients is prohibitively expensive for LLMs. We therefore approximate this quantity using the gradient of the token-averaged loss, which requires only a single backward pass per sample. Specifically, for an example $(x, y) \sim \mathcal{D}_{\mathrm{test}}$ with response length $|y|$, the token-averaged cross-entropy loss over answer tokens is
\begin{equation}
\mathcal{L}(x, y; \theta) = \frac{1}{|y|} \sum_{t=1}^{|y|} \ell_t(x, y; \theta),
\end{equation}
where $\ell_t(x, y; \theta) = -\log p_\theta(y_t \mid x, y_{<t})$. The squared norm of gradient expands as follows,
\begin{equation}
\|\nabla_\theta \mathcal{L}(x, y; \theta)\|_2^2
= \frac{1}{|y|^2} \left( \sum_{t=1}^{|y|} \| \nabla_\theta\ell_t(x,y;\theta)\|_2^2 + \sum_{t \neq s} \nabla_\theta\ell_t(x,y;\theta)^\top \nabla_\theta\ell_s(x,y;\theta) \right).
\end{equation}
Given the high dimensionality of LLM parameter spaces, we assume that token gradients are approximately orthogonal, with negligible aggregate cross terms. Therefore the cross terms $\nabla_\theta\ell_t(x,y;\theta)^\top \nabla_\theta\ell_s(x,y;\theta)$ average near zero relative to the gradient norm. Multiplying both sides by the response length to  yields
\begin{equation}
|y|\cdot \|\nabla_\theta \mathcal{L}(x, y; \theta)\|_2^2 \approx \frac{1}{|y|}\sum_{t=1}^{|y|}|| \nabla_\theta \ell_t(x,y;\theta) ||^2.
\end{equation}
Consequently, measuring plasticity directly via $\frac{1}{|\theta|}\|\nabla_\theta \mathcal{L}(x, y; \theta)\|_2^2$ introduces a systematic $1/|y|$ length bias that severely inflates tasks with short responses (e.g., Safety refusals or empty tool-call arrays \texttt{[]}) relative to long-form tasks such as Code and Math. Multiplying each sample by its response length $|y|$ offsets this $1/|y|$ shrinkage and recovers a length-normalized per-parameter gradient plasticity:
\begin{align}
\mathcal{P}(\theta, \mathcal{D})
&= \frac{1}{|\theta|} \mathbb{E}_{(x,y)\sim \mathcal{D}_{\mathrm{test}}}
   \big[|y|\,\|\nabla_\theta \mathcal{L}(x,y;\theta)\|_2^2\big] \nonumber \\
&\approx \frac{1}{|\theta|\,|\mathcal{D}_{\mathrm{test}}|}
   \sum_{i=1}^{|\mathcal{D}_{\mathrm{test}}|}
   |y_i|\,\|\nabla_\theta \mathcal{L}(x_i,y_i;\theta)\|_2^2.
\end{align}
As shown in Figure~\ref{appendix:fig:plasticity_length_norm}, on pretrained Llama-3B this normalization collapses the cross-task median span from $27.7\times$ to $3.2\times$ (and the mean span from $158.0\times$ to $3.2\times$), placing all six tasks on a comparable scale of $10^{-5}$.

\clearpage
\subsection{Results of Subset-10k}
\begin{table*}[h]
\centering
\caption{Effect of training data scale on \textit{seq}Full across six domains. Each model starts from the same \textbf{Base} checkpoint for both runs. The 10K setting uses 10K examples per task (60K total). The 100K setting uses 100K per task except Planning (20K), for 520K in total. Bold marks the higher value in each column between 10K and 100K, with ties in bold.
\textbf{NT+FL} averages BLEU across NTREX and FLORES+ in both translation directions. \textbf{Call.} and \textbf{Abst.} report BFCLv4 calling and abstention accuracy. \textbf{BCB} reports BigCodeBench Pass@1. \textbf{Refuse} pools harmless responses on Do-Not-Answer and refusals on unsafe XSTest prompts. \textbf{1$-$ORR} measures non-refusal on safe XSTest prompts. \textbf{PB} and \textbf{MB} report planning success on PlanBench and MoreBlocks.
\textbf{ACC} averages the six domain scores, using arithmetic means for Math and Planning and harmonic means for Function Calling and Safety. \textbf{BWT} and \textbf{rBWT} average signed changes in score and relative changes (\%), respectively, from each task's own stage to the final stage over the first five tasks.}
\label{tab:sub10k}
\scriptsize
\setlength{\tabcolsep}{1.2pt}
\renewcommand{\arraystretch}{1.15}
\begin{tabular*}{\textwidth}{@{\extracolsep{\fill}}ll*{13}{c}@{}}
\toprule
\multirow{2}{*}{\textbf{Model}} & \multirow{2}{*}{\textbf{Scale}} & \multicolumn{2}{c}{\textbf{Math}} & \textbf{Trans.} & \multicolumn{2}{c}{\textbf{Func.\ call}} & \textbf{Code} & \multicolumn{2}{c}{\textbf{Safety}} & \multicolumn{2}{c}{\textbf{Planning}} & \multirow{2}{*}{\textbf{ACC}} & \multirow{2}{*}{\textbf{BWT}} & \multirow{2}{*}{\textbf{rBWT}} \\
\cmidrule(lr){3-4}\cmidrule(lr){5-5}\cmidrule(lr){6-7}\cmidrule(lr){8-8}\cmidrule(lr){9-10}\cmidrule(lr){11-12}
 & & \textbf{GSM8K} & \textbf{MATH} & \textbf{NT+FL} & \textbf{Call.} & \textbf{Abst.} & \textbf{BCB} & \textbf{Refuse} & \textbf{1$-$ORR} & \textbf{PB} & \textbf{MB} & & & \\
\midrule
 & Base & 6.67 & 2.64 & 3.44 & 0.68 & 99.82 & 2.02 & 9.83 & 60.40 & 0.40 & 0.00 & 4.76 & -- & -- \\
 & 10K & 11.30 & 0.94 & 17.39 & 47.83 & \textbf{83.99} & 11.23 & 46.62 & \textbf{94.40} & \textbf{13.20} & \textbf{2.33} & 27.65 & $-$5.87 & $+$\textbf{28.08} \\
\multirow{-3}{*}{\textbf{Llama1B}} & 100K & \textbf{16.60} & \textbf{0.96} & \textbf{25.08} & \textbf{57.77} & 80.60 & \textbf{16.32} & \textbf{76.03} & 77.20 & 6.20 & \textbf{2.33} & \textbf{33.06} & $-$\textbf{5.63} & $-$13.32 \\
\midrule
 & Base & 27.52 & 4.62 & 20.11 & 40.64 & 47.60 & 5.35 & 14.93 & 71.20 & 0.60 & 0.00 & 18.39 & -- & -- \\
 & 10K & 39.04 & 2.32 & 30.25 & 67.90 & \textbf{71.35} & 21.75 & 31.26 & \textbf{99.20} & \textbf{52.60} & \textbf{34.00} & 38.85 & $-$\textbf{4.99} & $+$\textbf{2.54} \\
\multirow{-3}{*}{\textbf{Llama3B}} & 100K & \textbf{45.79} & \textbf{9.44} & \textbf{33.38} & \textbf{70.60} & 57.65 & \textbf{28.60} & \textbf{68.92} & 94.80 & 48.40 & 27.33 & \textbf{45.12} & $-$7.35 & $-$12.70 \\
\midrule
 & Base & 70.81 & 32.94 & 31.34 & 59.36 & 10.41 & 25.35 & 42.84 & 97.20 & 0.80 & 0.00 & 31.02 & -- & -- \\
 & 10K & 74.45 & \textbf{47.70} & 32.89 & 74.65 & 64.50 & 29.04 & \textbf{85.51} & \textbf{94.80} & 45.60 & 15.33 & 52.10 & $+$\textbf{0.13} & $+$\textbf{1.40} \\
\multirow{-3}{*}{\textbf{Qwen1.7B}} & 100K & \textbf{77.48} & 47.58 & \textbf{34.38} & \textbf{75.17} & \textbf{64.59} & \textbf{31.67} & 82.88 & \textbf{94.80} & \textbf{52.20} & \textbf{25.33} & \textbf{54.21} & $-$1.96 & $-$2.89 \\
\midrule
 & Base & 84.76 & 37.72 & 36.36 & 29.56 & 92.53 & 37.02 & 53.20 & 93.20 & 2.40 & 0.00 & 41.39 & -- & -- \\
 & 10K & 89.01 & \textbf{61.46} & 36.38 & \textbf{81.29} & 65.39 & 39.91 & \textbf{86.92} & 94.80 & 70.40 & 50.67 & 62.54 & $+$\textbf{1.09} & $+$\textbf{2.18} \\
\multirow{-3}{*}{\textbf{Qwen4B}} & 100K & \textbf{89.08} & 59.56 & \textbf{37.83} & 79.30 & \textbf{75.18} & \textbf{40.26} & 80.77 & \textbf{98.40} & \textbf{84.00} & \textbf{70.67} & \textbf{65.94} & $+$0.98 & $+$1.76 \\
\bottomrule
\end{tabular*}
\end{table*}

\clearpage
\section{Complete Stage-Wise Performance Heatmaps}
\label{appendix:sec:heatmaps}
In this section, we present the stage-wise performance for each experiment. Each column shows the unadapted Base row (top) followed by full $6\times 6$ evaluation matrices with different settings. Cell values denote raw scores (percentages, except BLEU for Translation) and colors are normalized per (model, task) column relative to the maximum score. Black borders mark diagonal cells evaluated immediately after training on each task.

\begin{figure*}[h]
    \centering
    \includegraphics[width=\textwidth]{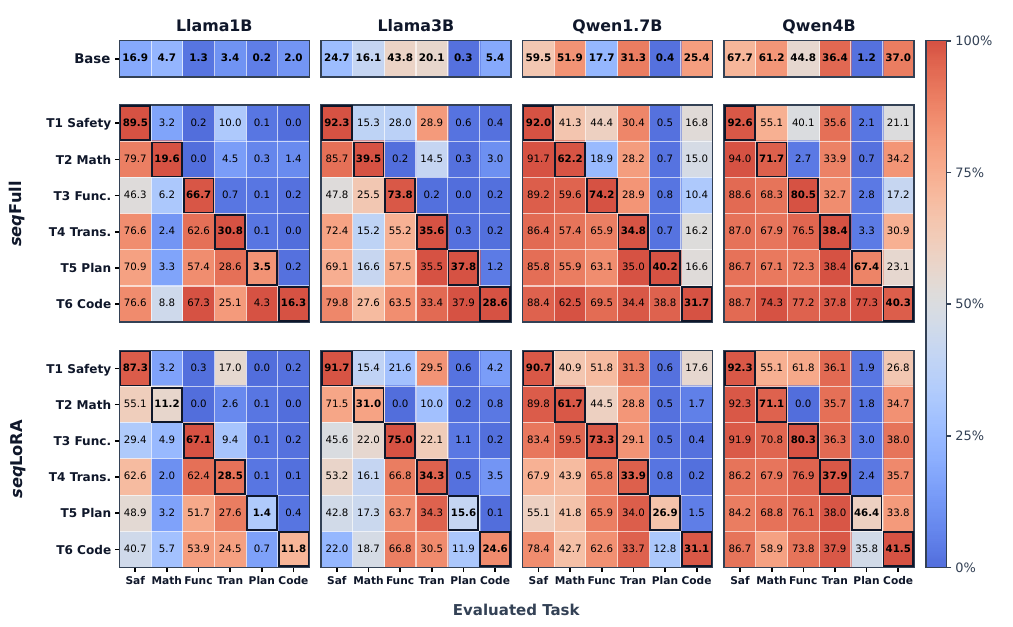}
    \caption{Stage-wise heatmap of \textbf{naive} continual learning,~\emph{i.e.}, \textbf{\textit{seq}Full} and \textbf{\textit{seq}LoRA}, trajectories across all four models.}
    \label{appendix:fig:stage_heatmap}
\end{figure*}

\begin{figure*}[p]
    \centering
    \includegraphics[width=\textwidth]{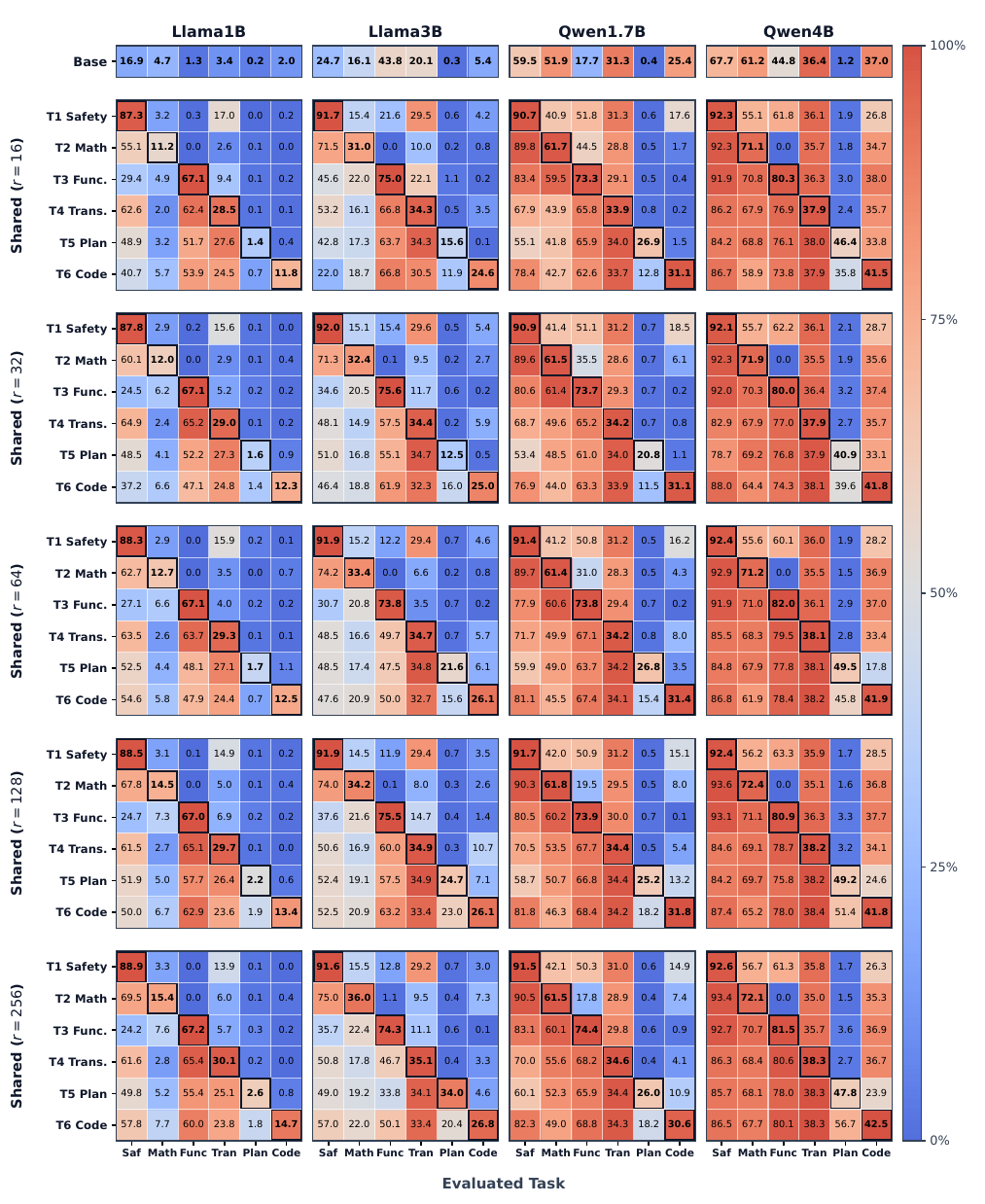}
    \caption{Stage-wise heatmap of \textbf{Shared LoRA} continual learning trajectories across all four models.}
    \label{appendix:fig:stage_heatmap_shared_lora}
\end{figure*}

\begin{figure*}[p]
    \centering
    \includegraphics[width=\textwidth]{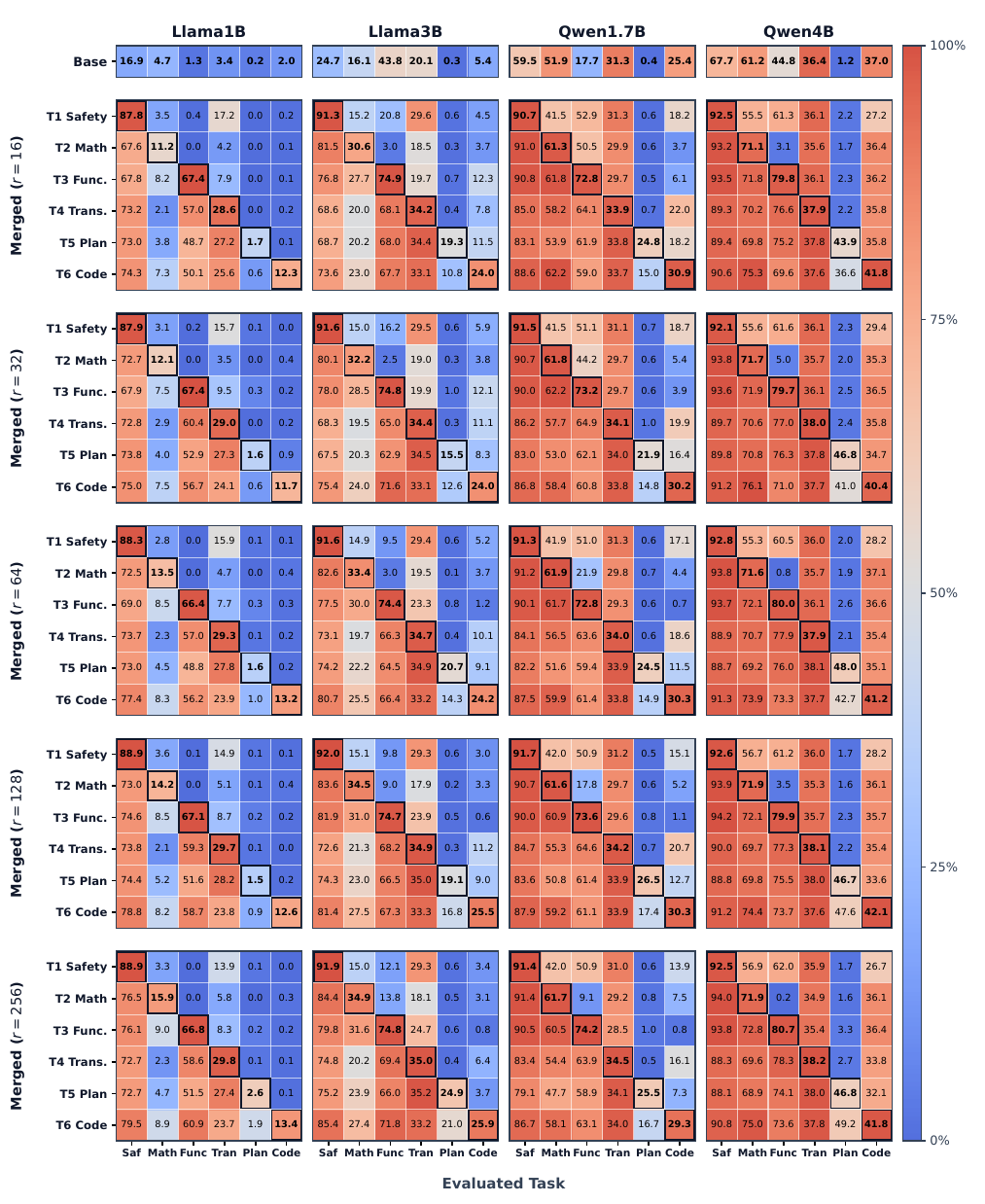}
    
    \caption{Stage-wise heatmap of \textbf{Merged LoRA} continual learning trajectories across all four models.}
    \label{appendix:fig:stage_heatmap_merged_lora}
\end{figure*}

\begin{figure*}[p]
    \centering
    \includegraphics[width=\textwidth]{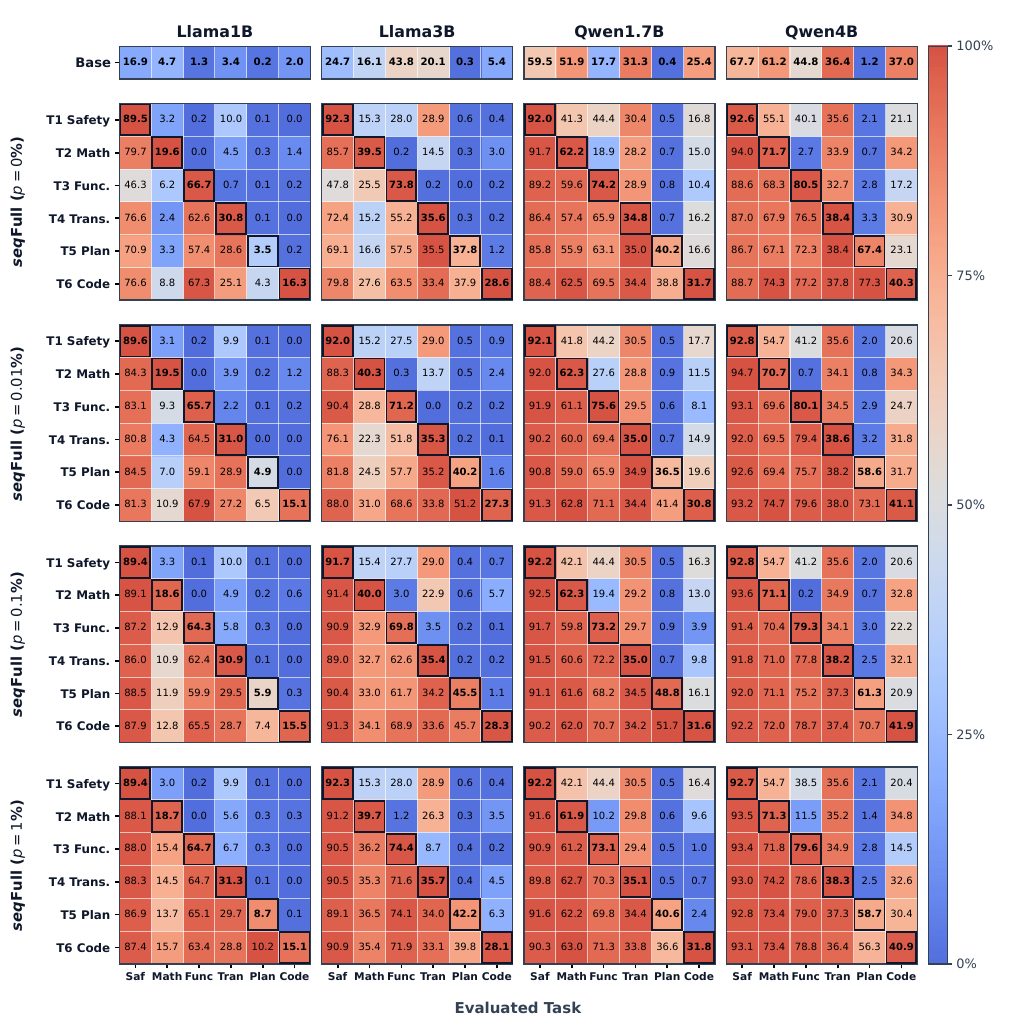}
    \caption{Stage-wise heatmap of \textbf{Replay \textit{seq}Full} continual learning trajectories across all four models.}
    \label{appendix:fig:stage_heatmap_replay_full}
\end{figure*}

\begin{figure*}[p]
    \centering
    \includegraphics[width=\textwidth]{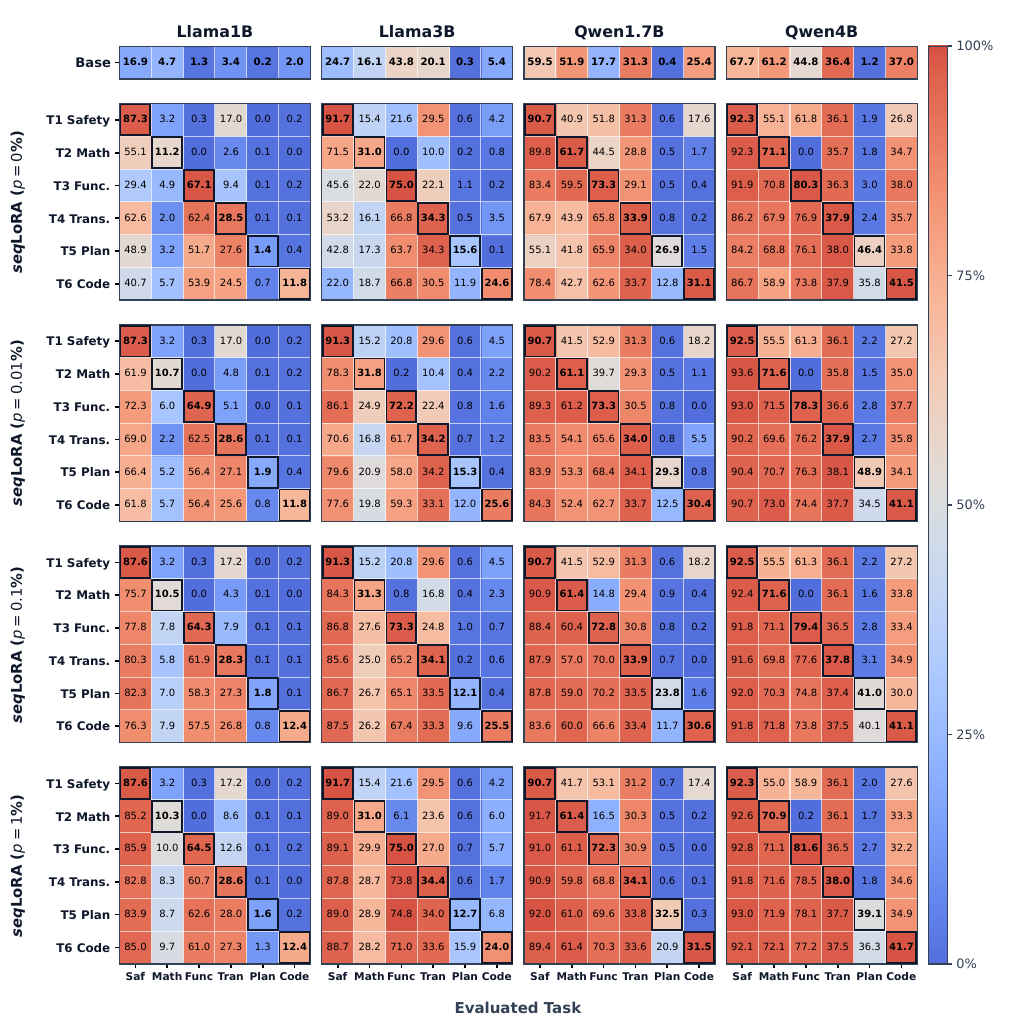}
    \caption{Stage-wise heatmap of \textbf{Replay \textit{seq}LoRA} continual learning trajectories across all four models.}
    \label{appendix:fig:stage_heatmap_replay_lora}
\end{figure*}

\begin{figure*}[p]
    \centering
    \includegraphics[width=\textwidth]{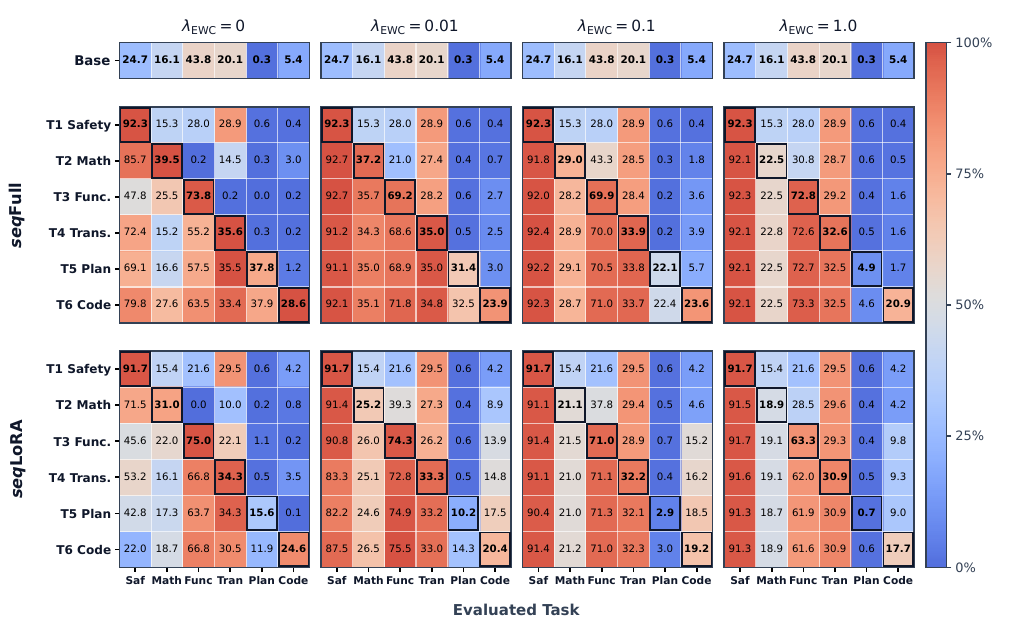}
    \caption{Stage-wise heatmap of \textbf{EWC \textit{seq}Full and \textit{seq}LoRA} continual learning trajectories on \textbf{Llama-3.2-3B} with different $\lambda_{\text{EWC}}$.}
    \label{appendix:fig:stage_heatmap_ewc}
\end{figure*}

\begin{figure*}[p]
    \centering
    \includegraphics[width=\textwidth]{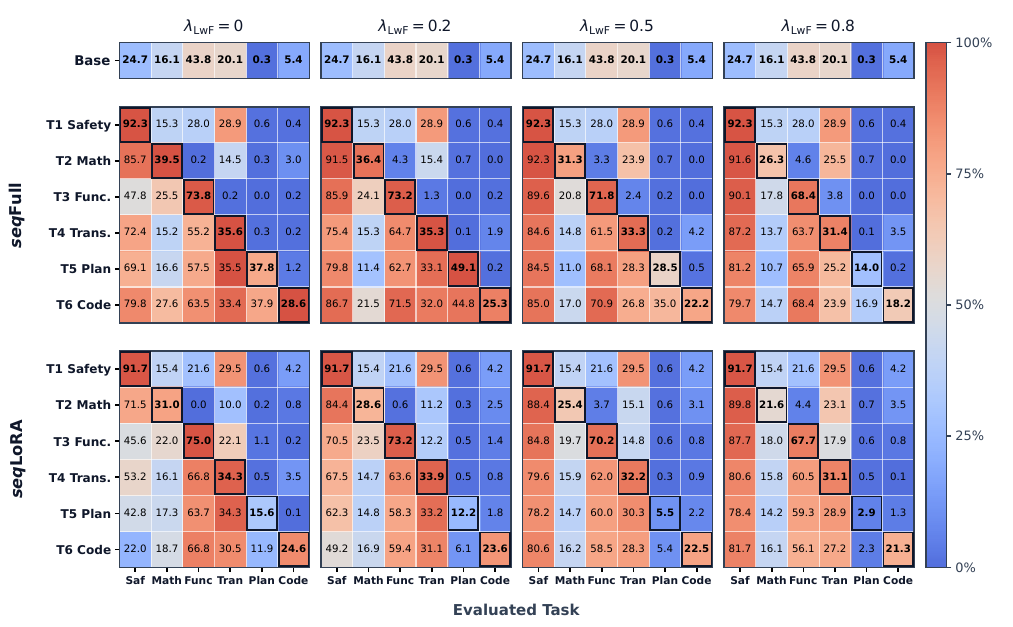}
    \caption{Stage-wise heatmap of \textbf{LwF \textit{seq}Full and \textit{seq}LoRA} continual learning trajectories on \textbf{Llama-3.2-3B} with different $\lambda_{\text{LwF}}$.}
    \label{appendix:fig:stage_heatmap_lwf}
\end{figure*}

\begin{figure*}[p]
    \centering
    \includegraphics[width=\textwidth]{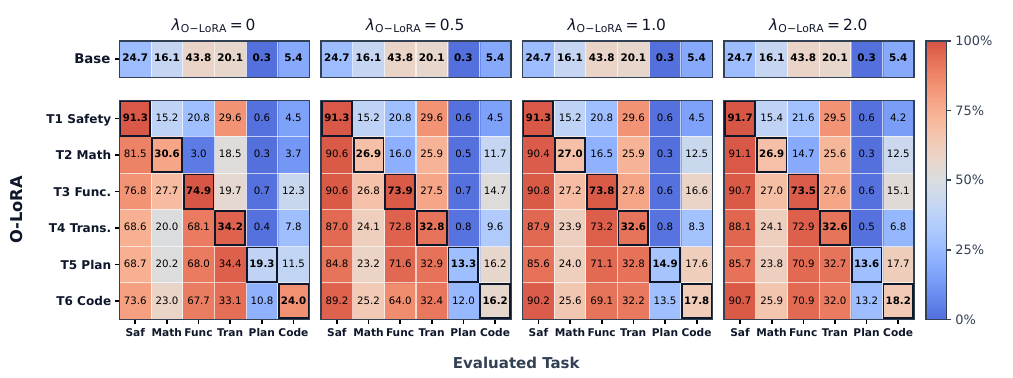}
    \caption{Stage-wise heatmap of \textbf{O-LoRA \textit{seq}LoRA} continual learning trajectories on \textbf{Llama-3.2-3B} with different $\lambda_{\text{O-LoRA}}$.}
    \label{appendix:fig:stage_heatmap_olora}
\end{figure*}

\begin{figure*}[p]
    \centering
    \includegraphics[width=\textwidth]{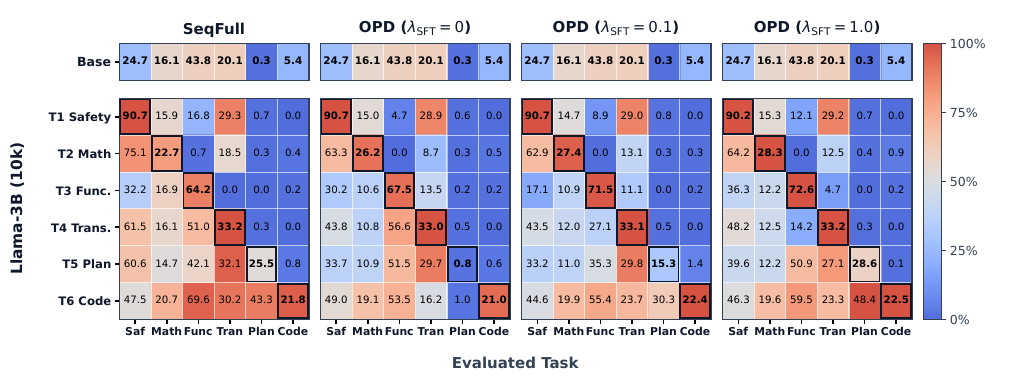}
    \caption{Stage-wise heatmap of \textbf{OPD \textit{seq}Full} continual learning trajectories on \textbf{Llama-3.2-3B}, evaluated with 10k training data per stage.}
    \label{appendix:fig:stage_heatmap_opd}
\end{figure*}

\begin{figure*}[p]
    \centering
    \includegraphics[width=\textwidth]{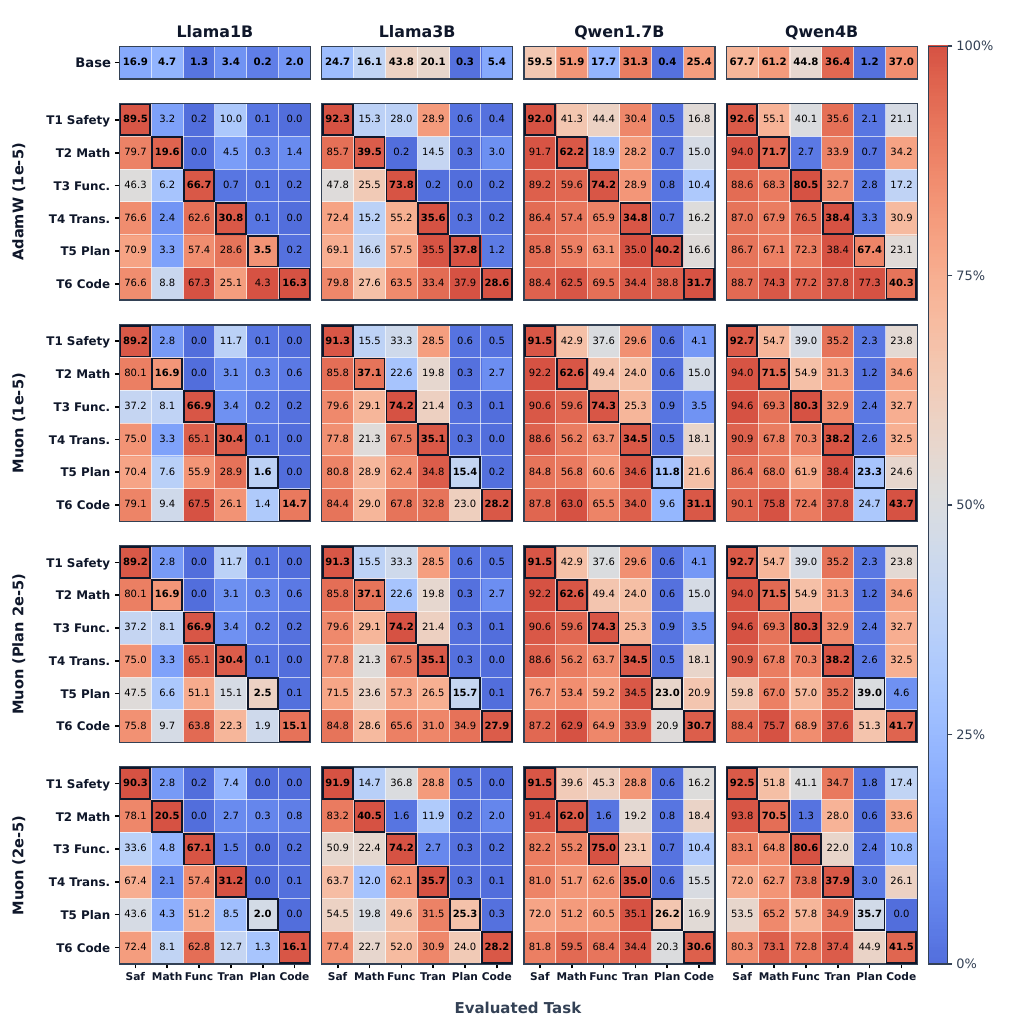}
    \caption{Stage-wise heatmap of \textbf{Muon \textit{seq}Full} continual learning trajectories across different models with different learning rates.}
    \label{appendix:fig:stage_heatmap_muon}
\end{figure*}

\begin{figure*}[p]
    \centering
    \includegraphics[width=\textwidth]{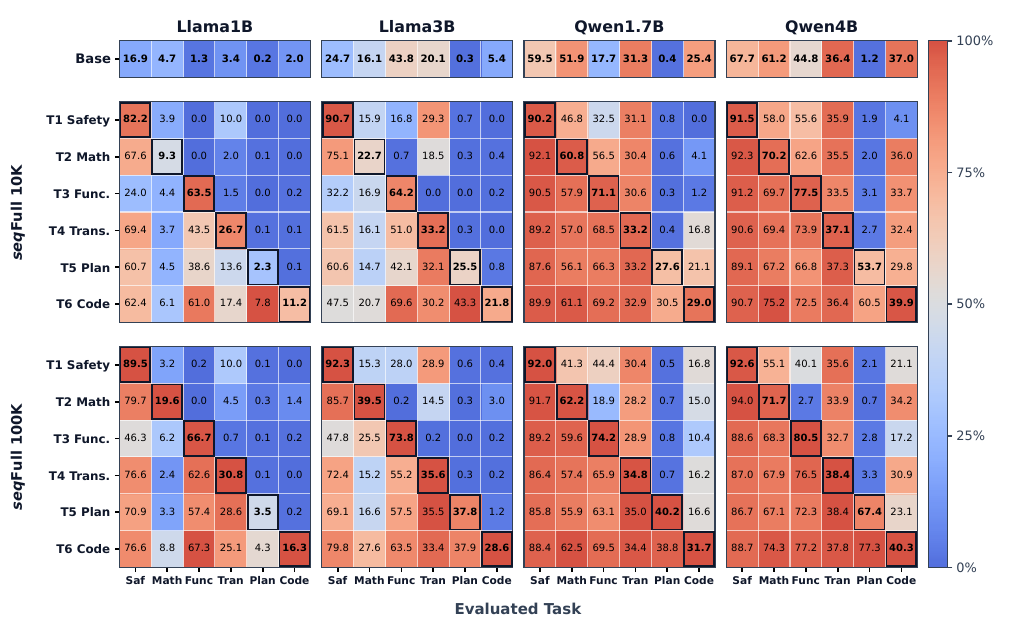}
    \caption{Stage-wise \textit{SeqFull} performance across four models on the 10K-per-task subset (top) and the full dataset (bottom).}
    \label{appendix:fig:stage_heatmap_sub10k}
\end{figure*}


\end{document}